\documentclass{article}
\usepackage{iclr2027_conference,times}

\usepackage{amsmath,amssymb,amsthm,mathtools}
\usepackage{booktabs}
\usepackage{array}
\usepackage{float}
\usepackage{microtype}
\usepackage{graphicx}
\usepackage{hyperref}
\usepackage{url}
\usepackage{xcolor}
\colorlet{revcolor}{black}
\newcommand{\rev}[1]{{\color{revcolor}#1}}
\hypersetup{hidelinks,bookmarksnumbered=true,
  pdftitle={3-WL in Depth: Universal Graph Identification via Iterated Line Graph Transformation},
  pdfauthor={Fan Yang},
  pdfkeywords={Weisfeiler-Leman, graph isomorphism, iterated line graphs, graph neural networks}}

\newtheorem{theorem}{Theorem}
\newtheorem{proposition}[theorem]{Proposition}
\newtheorem{corollary}[theorem]{Corollary}
\newtheorem{lemma}[theorem]{Lemma}
\newtheorem{definition}[theorem]{Definition}

\newcommand{\T}{S}
\newcommand{\Loss}{D}
\newcommand{\equivthreewl}{\equiv_{3\text{-WL}}}
\newcommand{\multiset}[1]{\left\{\!\left\{#1\right\}\!\right\}}
\newcommand{\hash}{\operatorname{HASH}}
\newcommand{\one}{\mathbf{1}}
\providecommand{\tightlist}{}

\title{3-WL in Depth: Universal Graph Identification\\via Iterated Line Graph Transformation}

\author{Fan Yang\\
\normalfont Independent Researcher\\
\normalfont\href{mailto:lukeyf.ubc@gmail.com}{lukeyf.ubc@gmail.com}}

\iclrfinalcopy
\begin{document}
\maketitle
\lhead{3-WL in Depth}
\rhead{Fan Yang}
\thispagestyle{plain}
\raggedbottom

\begin{abstract}
The expressive power of graph neural networks is commonly studied through
the Weisfeiler--Leman (WL) hierarchy, where higher dimensions distinguish
more graph pairs. Through an injective graph transformation, the same model
may also distinguish additional pairs while the original graph remains
recoverable up to isomorphism. We study iterated
line graph transformation and prove that every pair of non-isomorphic finite
simple graphs is distinguished by $3$-WL at some finite transformation
depth $r$. Each additional transformation can distinguish
pairs missed at all earlier depths, although no fixed depth suffices for
all graphs. Based on these results, we introduce a universal line graph adapter for
applying $3$-WL-equivalent model families such as PPGN++ and G$^2$N$^2$ to
iterated line graphs, and extend the implicit line graph neural network
(ILG-$3$-GNN) to arbitrary line depth.
On BREC, line graph transformation improves separation for all tested
$3$-WL-equivalent GNNs, with the best results matching $3$-WL on $L^r(G)$
for $r\le3$, which separates $399$ of the $400$ pairs.
Compared with $4$-WL on the original graphs, shallow transformations
can reduce time and memory per refinement round at lower edge densities,
while density and degree variation raise the cost of further steps.
\end{abstract}

\section{Introduction}
\label{sec:intro}

The expressive power of graph neural networks (GNNs) describes their ability
to distinguish non-isomorphic graphs. The Weisfeiler--Leman (WL) hierarchy
is commonly used to study this ability. If a GNN is no more expressive than
a WL test, it cannot distinguish graph pairs that the test fails to separate,
regardless of training \citep{xu2019gin,morris2019weisfeiler}.
Higher-order architectures improve expressivity by using
larger vertex tuples or aggregating over more vertices jointly
\rev{\citep{morris2020sparse,maron2019ppgn,puny2023polynomials,feng2023fwl}}.
\rev{Universal models exist, but they let the tensor order grow with the
graph \citep{maron2019universality} or use random node features
\citep{abboud2021surprising}.}

Graph transformation offers another way to learn from graphs without
designing a new GNN architecture. If a transformation preserves isomorphism
and is injective up to isomorphism, two original graphs are isomorphic
exactly when their transformed graphs are. We can therefore apply a GNN to
the transformed graphs and project any separation back to the root graphs
\citep{yang2024theoretical}.
The change in graph structure may make pairs easier or harder to distinguish,
depending on the transformation and the expressive power of the GNN.
\rev{Simplicial and cellular lifts follow a related idea. They add
higher-dimensional cells to the graph and pass messages on the resulting
complex \citep{bodnar2021cellular,bodnar2021topological}.}

The line graph $L(G)$ represents each edge of $G$ by a vertex and joins two
vertices when their edges share an endpoint. \rev{GNNs on line graphs
are used for community detection \citep{chen2019supervised}, link
prediction \citep{cai2022linegraph}, node and edge co-embedding
\citep{jiang2023coembedding} and materials property prediction
\citep{choudhary2021alignn}.} For connected graphs,
Whitney's theorem states that the line graph determines the original graph
up to isomorphism, except for the triangle--claw pair $K_3$ and $K_{1,3}$
\citep{whitney1932congruent}. On this class, \citet{yang2026implicit} proves
that $3$-WL on line graphs is strictly more expressive than $3$-WL on the
original graphs. This containment ensures that every pair distinguished
by $3$-WL remains distinguishable after transformation. The additional
separations suggest that repeating line graph transformation may make
$3$-WL increasingly expressive.

The effect of line transformation on regular graphs motivates the choice of $3$-WL.
With identical initial vertex colors, $1$-WL first distinguishes vertices
by degree. Since every vertex of a regular graph has the same degree, all
vertices receive the same color in every subsequent refinement round.
Line graph transformation preserves regularity \citep{ramane2005spectra}. Thus,
non-isomorphic regular graphs with the same order and degree remain
indistinguishable to $1$-WL at every line depth. In our implementation,
$3$-WL updates the color of each vertex pair $(u,v)$ using every vertex $w$
and can therefore count triangles. It can
distinguish regular graphs such as the triangular prism and $K_{3,3}$,
but cannot distinguish strongly regular pairs with equal parameters.
\citet{yang2024theoretical} show that
connected strongly regular graphs lose strong regularity after at most two
transformations, apart from $C_3,C_4,C_5$. Although losing strong regularity
does not guarantee separation, it suggests that $3$-WL may distinguish
the transformed graphs even though $1$-WL still fails on them.

\begin{figure}[t]
 \centering
 \includegraphics[width=\linewidth]{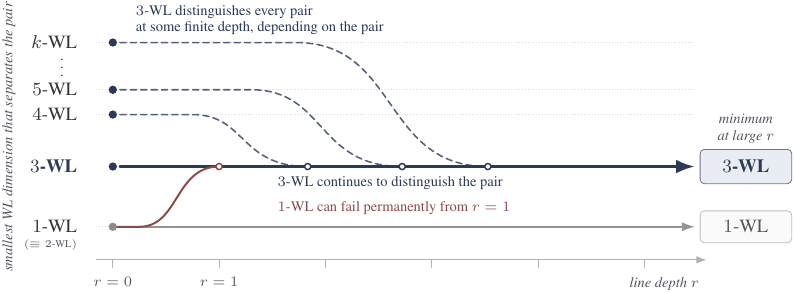}
 \caption{Line transformation can change the WL dimension needed to
 distinguish two connected graphs that are neither paths nor claws.
 Once $3$-WL distinguishes such a pair, it continues to do so at every
 later depth. Every
 pair that initially requires a higher dimension becomes distinguishable
 by $3$-WL at some finite depth. A $1$-WL separation can be lost at the first
 transformation, and further transformations cannot revert this loss.}
 \label{fig:expressivity-threshold}
\end{figure}

We therefore study whether iterated line graph transformation enables
$3$-WL to distinguish every pair of non-isomorphic graphs. We prove that
for every $G\not\cong H$, there is a finite
$r\ge0$ such that $3$-WL distinguishes $L^r(G)$ and $L^r(H)$. By comparison,
if $1$-WL cannot distinguish $G$ and $H$, it cannot distinguish their
iterated line graphs at any depth \citep{yang2026implicit}.
Figure~\ref{fig:expressivity-threshold} summarizes how transformation can
change the WL dimension needed to distinguish a pair.

These results also show how to improve the expressive power of existing
$3$-WL-equivalent GNNs. In its general form, our \emph{line graph adapter}
applies a model to the original graph and its final iterated line graph,
then concatenates the two outputs.
We prove that the resulting model family has the same distinguishing
power as applying the model to each of $G,L(G),\ldots,L^r(G)$ and
concatenating all outputs. For connected graphs,
the model output on the root graph can be replaced by its vertex count
without changing which pairs the resulting model family can distinguish.
The vertex count tells the triangle from the claw, which have the same
line graph, and tells apart short paths whose iterates have all become
empty.

The required number of transformations depends on the pair. For any fixed
depth, there are connected non-isomorphic $3$-regular graphs that $3$-WL cannot
distinguish at that depth or any earlier one. There is therefore no fixed
depth at which $3$-WL distinguishes every non-isomorphic graph pair.

We test whether GNNs of fixed width and number of layers can distinguish the additional
pairs predicted by the theory. On BREC, we compare PPGN++, G$^2$N$^2$ and
an extension of the native implicit line graph (ILG) neural network of
\citet{yang2026implicit} with exact WL tests. Each additional pair is evaluated
at the first depth where exact $3$-WL separates it, using only the model output
on $L^r(G)$. To evaluate large
iterated line graphs, we store one feature vector for each class of vertex
pairs whose features remain equal throughout the network. This reduces
memory use without changing the model's formulation.
\rev{We also compare with simplicial WL on clique complexes. At every
fixed depth, each test separates pairs that the other misses. On BREC,
every pair separated by simplicial WL is also separated with at most one
line step (Appendix~\ref{app:swl}).}

\paragraph{Contributions.}
\begin{enumerate}
\item We prove that $3$-WL distinguishes every pair of non-isomorphic finite
simple graphs after finitely many line graph transformations. Each
additional depth can distinguish pairs missed at all earlier
depths, but no fixed depth suffices for all pairs
(Section~\ref{sec:tower-theory}).
\item We construct an adapter that applies a GNN to the original and final
graphs. For a $3$-WL-equivalent model family, we prove that also encoding
the intermediate graphs adds no further distinguishing power
(Section~\ref{sec:adapters}).
\item We evaluate PPGN++ and G$^2$N$^2$ on iterated line graphs, and extend
ILG-$3$-GNN to repeated transformations (Section~\ref{sec:architecture}).
On BREC, we measure which additional graph pairs these models distinguish
(Section~\ref{sec:experiments}).
\item We compare the time and memory costs of increasing line depth with
those of increasing WL dimension (Section~\ref{sec:computation}).
\end{enumerate}

\section{Background and Notation}
\label{sec:preliminaries}
\label{sec:definition}

All graphs are finite, undirected and simple. Write $V(G),E(G)$ for their
vertex and edge sets, $n=|V(G)|$, $m=|E(G)|$, $d_G(v)$ for degree and $A_G$
for adjacency. $I,J$ are the identity and all-ones matrices on the indicated
set. Edges are unordered pairs. $P_n,C_n,K_n$ denote the path, cycle and
complete graph on $n$ vertices. $K_{p,q}$ denotes the complete bipartite
graph with parts of sizes $p$ and $q$; $K_{1,3}$ is the claw.

\begin{figure}[ht]
 \centering
 \includegraphics[width=\linewidth]{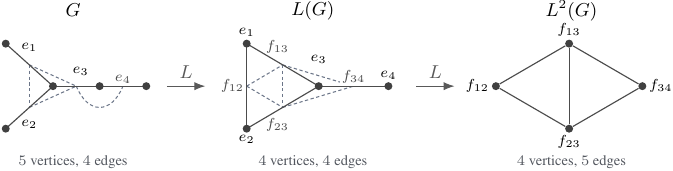}
 \caption{Edges become vertices, and incident edge pairs become adjacent
 vertices. Dashed lines connect the midpoints of edges that share a vertex
 in $G$ and $L(G)$. Each dashed line becomes a solid edge in the next
 panel. Labels show how edges become vertices.}
 \label{fig:line-graph-definition}
\end{figure}

\paragraph{Line graph transformation.}
The \emph{line graph} $L(G)$ has one vertex for each edge of $G$; two
vertices are adjacent exactly when their edges share an endpoint. Formally,
\[
 V(L(G))=E(G),\qquad
 E(L(G))=\bigl\{\{e,f\}:e,f\in E(G),\ e\ne f,\ e\cap f\ne\varnothing\bigr\}.
\]
Define the iterates by $L^0(G)=G$ and $L^{r+1}(G)=L(L^r(G))$.
We call $r$ the \emph{line depth}, distinct from WL refinement rounds or
neural layers. Figure~\ref{fig:line-graph-definition} illustrates two steps.

\paragraph{Weisfeiler--Leman refinement.}
The $k$-dimensional Weisfeiler--Leman ($k$-WL) test iteratively refines
colors on ordered $k$-tuples of vertices. Here, $1$-WL is ordinary vertex
color refinement. For $k\ge2$, we use the oblivious WL convention, which
aggregates replacement colors separately for each coordinate. At stabilization,
$k$-WL and $(k-1)$-dimensional folklore WL (FWL) distinguish the same
graph pairs for $k\ge3$
\citep{grohe2021logic}.
We therefore implement $3$-WL using $2$-FWL. The color $c_t(u,v)$ of an
ordered pair $(u,v)$ at round $t$ is updated by
\begin{equation}
 c_{t+1}(u,v)=\hash\!\left(c_t(u,v),
 \multiset{(c_t(u,w),c_t(w,v)):w\in V(G)}\right).
 \label{eq:pair-update}
\end{equation}
Initial colors record equality, adjacency and non-adjacency. $\hash$ is
injective, and the same encoding is used for both graphs; each replacement
vertex belongs to the graph being refined. Write $G\equivthreewl H$ when
the stable color histograms agree.

\paragraph{Implicit line-graph WL.}
Implicit line-graph WL (ILG-$k$-WL) evaluates $k$-WL on $L(G)$ by
representing its vertices as edges of $G$ and determining adjacency from
shared endpoints \citep{yang2026implicit}.
For $r\ge1$, ILG$^r$-$k$-WL applies ILG-$k$-WL to $L^{r-1}(G)$, and
ILG$^0$-$k$-WL is $k$-WL on $G$. It has the same distinguishing power as
$k$-WL on $L^r(G)$.
For $k=3$, let $S_r(G)$ be the stable signature of ILG$^r$-$3$-WL on $G$,
and write $S_{\le r}(G)=(S_0(G),\ldots,S_r(G))$.
For graph signatures, $S\preceq T$ means that $T$ distinguishes every pair
in the stated domain that $S$ distinguishes: $T(G)=T(H)$ implies
$S(G)=S(H)$. $S\prec T$ means that, in addition, $T$ distinguishes some
pair that $S$ does not.

For an invariant encoder family $\mathcal F$, write $G\equiv_{\mathcal F}H$
if $f(G)=f(H)$ for every $f\in\mathcal F$. A $3$-WL-equivalent family has
exactly the relation $\equivthreewl$. This means that every pair separated
by $3$-WL is separated by some model in the family, with a suitable number
of layers, width and parameters. It need not be separated by every such model.

\section{Line Graph Iteration and Universal Identification}
\label{sec:tower-theory}

One line transformation can distinguish graph pairs that $3$-WL misses
on the original graphs \citep{yang2026implicit}. We first show that further
transformations continue to increase expressivity. We then prove that
every non-isomorphic pair is eventually distinguished, explain why the
original graph must sometimes be retained, and show that no fixed number
of transformations suffices for all pairs.

\subsection{From one line step to a strict hierarchy}

On connected graphs outside $\{K_3,K_{1,3}\}$, the backward-transfer
theorem of \citet{yang2026implicit} gives
\[
 L(G)\equivthreewl L(H)\ \Longrightarrow\ G\equivthreewl H.
\]
Thus, if $3$-WL distinguishes $G$ and $H$, it also distinguishes $L(G)$
and $L(H)$. The converse fails. For example, $3$-WL cannot distinguish the Shrikhande
and $4\times4$ rook graphs, but distinguishes their line graphs
\citep{yang2026implicit}. Therefore ILG-$3$-WL is strictly more expressive
than $3$-WL on connected graphs outside the Whitney exception.

We can apply the same theorem to successive line graphs.
For a connected graph that is not a path, every iterate is nonempty and
connected \citep{vanrooij1965interchange}. Every positive iterate is also
claw-free \citep{beineke1970characterizations}. Thus no later
step can produce the triangle--claw exception. Consequently, for two
connected graphs that are not paths, once $3$-WL distinguishes their
iterates at some positive depth, it distinguishes them at every later depth. The next
result shows that every additional transformation also separates some
previously indistinguishable pairs.

\begin{theorem}[Strict depth hierarchy]
\label{thm:strict-hierarchy}
For every $r\ge1$, $S_r\prec S_{r+1}$ on connected graphs that are not
paths. If $K_{1,3}$ is also excluded, this holds for $r=0$.
The hierarchy remains strict even when restricted to connected regular
graphs of degree at least three. On all finite simple graphs,
$S_{\le r}\prec S_{\le r+1}$ for every $r\ge0$.
\end{theorem}

\begin{proof}[Proof idea]
The containment follows by applying one-step backward transfer
(Theorem~\ref{thm:backward}) to consecutive iterates. To prove strictness,
Theorem~\ref{thm:hard-prefix} gives a connected $3$-regular pair that remains
indistinguishable through depth $r$. By universal identification
(Theorem~\ref{thm:tower-rigidity}), it is first distinguished at some depth
$t>r$. Take its $(t-r-1)$st iterates as a new pair. This pair is
indistinguishable through depth $r$ and distinguishable at depth $r+1$.
Both graphs remain connected and regular, with degree at least three.
The same examples prove $S_{\le r}\prec S_{\le r+1}$
on all graphs (Appendix~\ref{app:hard-prefix}).
\end{proof}

Paths require separate treatment because they eventually become empty.
We return to paths after proving universal identification.

\paragraph{Why $3$-WL?}
Line transformation cannot make $1$-WL distinguish every graph pair.
For example, the triangular prism and $K_{3,3}$ have the same number of
vertices and the same degree, as do their corresponding iterates. Hence
$1$-WL cannot distinguish them at any depth. More generally, any pair that
is $1$-WL-indistinguishable remains so after transformation
\citep{yang2026implicit}. Under our convention, $2$-WL has the same
graph-distinguishing power as $1$-WL. The next theorem
shows that $3$-WL suffices, which makes it the smallest WL dimension with which
line transformation identifies all graphs.

\subsection{Does increasing line depth identify every graph?}

Strictly increasing expressivity does not by itself imply that every
non-isomorphic pair will be distinguished. We now prove this stronger
statement for iterated line graphs.

\begin{theorem}[Universal graph identification]
\label{thm:tower-rigidity}
For finite simple graphs $G,H$,
\[
 G\cong H\quad\Longleftrightarrow\quad
 L^r(G)\equivthreewl L^r(H)\ \text{for every }r\ge0.
\]
Thus every non-isomorphic pair is distinguished at a finite line depth.
\end{theorem}

\begin{proof}[Proof idea]
Suppose $3$-WL cannot distinguish $G,H$ at any depth. We show that they
are isomorphic. First consider connected graphs with minimum degree at
least five. A vertex of $L^2(G)$ represents two edges of $G$ with a common
endpoint. Stable $3$-WL identifies the classes of such vertices sharing
the same endpoint. At greater depths, we combine these classes to
represent a tuple listing all vertices of $G$, together with the equality
and adjacency relations between its entries. Matching stable colors in
the corresponding iterate of $H$ then gives a tuple of distinct vertices
with the same edges and nonedges. The two tuples define an isomorphism.

For a general connected graph, paths, cycles and the claw are identified
by their order and degrees. Every other connected graph reaches minimum
degree at least five after finitely many transformations
\citep{hartke2003minimum}. The preceding argument identifies those
iterates, and Whitney's theorem recovers the original graphs. For
disconnected graphs, we match connected components and apply the connected
case. Appendix~\ref{sec:proof} explains the construction; the complete
proof is in Appendix~\ref{app:graph-proofs}.
\end{proof}

For graph learning, the theorem means that a $3$-WL-equivalent GNN family
can distinguish every non-isomorphic pair by choosing a suitable
transformation depth and suitable model parameters. No higher WL dimension
is required. A particular finite network may still fail to distinguish a
pair, which we examine experimentally.

\subsection{Retaining the root makes the hierarchy general}

The theorem guarantees separation at \emph{some} depth, including zero,
but not at every later depth. For example,
$L(K_3)\cong L(K_{1,3})\cong K_3$, and a path component $P_j$ becomes empty after
$j$ steps. Removing isolated vertices from the original graph does not avoid this:
$P_2$ and $P_3$ are separated at depth two, where $L^2(P_2)=\varnothing$
and $L^2(P_3)\cong P_1$, but not at depth three, where both iterates
are empty. The same losses can occur inside disconnected graphs.

We can avoid this loss by retaining the signature of the original graph.
In fact, its signature and that of $L^r(G)$ determine the signatures at
all intermediate depths. To state the result, let $\kappa(G)$ count claw
components and $p_j(G)$ count $P_j$
components. Set $D_r(G)=(\kappa(G),p_1(G),\ldots,p_r(G))$ for $r\ge1$.

\begin{theorem}[First and last depths suffice]
\label{thm:endpoint-sufficiency}
For finite simple graphs $G,H$ and $r\ge1$,
\begin{align*}
 S_{\le r}(G)=S_{\le r}(H)
 &\ \Longleftrightarrow\ (S_0(G),S_r(G))=(S_0(H),S_r(H))\\
 &\ \Longleftrightarrow\ (D_r(G),S_r(G))=(D_r(H),S_r(H)).
\end{align*}
\end{theorem}

\begin{proof}[Proof idea]
The full list $S_{\le r}$ contains $S_0$ and $S_r$, and $S_0$ determines
$D_r$, because $3$-WL equivalence preserves the numbers of claw and path
components. For the converse, we recover the signatures from depth $r$
down to zero. The signature of $L(G)$ determines that of $G$ once the
numbers of isolated vertices and claw components of $G$ are known. These
counts come from $D_r$: $L^q(G)$ has $p_{q+1}(G)$ isolated vertices,
$L^q(G)$ is claw-free for $q\ge1$, and $\kappa(G)$ is part of $D_r$
(Appendix~\ref{app:all-graphs-complete}).
\end{proof}

Therefore, comparing only the original and final signatures gives the
same strict hierarchy and universal identification on all finite simple
graphs. Section~\ref{sec:adapters} uses this result to construct
adapters requiring at most two model evaluations.

\subsection{No fixed depth is universal}

The depth required for identification can be arbitrarily large, even for
connected $3$-regular graphs.

\begin{theorem}[No fixed depth suffices]
\label{thm:hard-prefix}
For every $R\ge0$, there are connected non-isomorphic $3$-regular graphs $G,H$
with $L^r(G)\equivthreewl L^r(H)$ for all $0\le r\le R$.
\end{theorem}

\begin{proof}[Proof idea]
$3$-WL equivalence is equivalence in first-order logic with counting
quantifiers and three variables \citep{cai1992cfi}.
A vertex of $L^r(G)$ can be described using at most $r+1$ vertices of $G$.
These descriptions translate each such formula on $L^r(G)$ into one on
$G$, using $r+1$ root variables for each line-graph variable.
Graphs equivalent in counting logic with $3(r+1)$ variables therefore
remain $3$-WL equivalent after $r$ transformations.
For any fixed number of variables, the uncolored $3$-regular
Cai--F\"urer--Immerman (CFI) construction
provides a non-isomorphic pair that this logic cannot distinguish
\citep{cai1992cfi,chen2025uncolored}. Taking $3(R+1)$ variables therefore
gives a pair indistinguishable at every depth up to $R$
(Appendix~\ref{app:hard-prefix}). These pairs are also used in the proof
of the strict hierarchy.
\end{proof}

\section{A Universal Adapter for Graph Encoders}
\label{sec:adapters}
\label{sec:architecture}
\label{sec:one-step}

The adapter uses only the model's graph input and graph-level output.
It is independent of the model's internal layers, so the same
construction applies to PPGN \citep{maron2019ppgn}, PPGN++, and G$^2$N$^2$.

\begin{figure}[t]
 \centering
 \includegraphics[width=\linewidth]{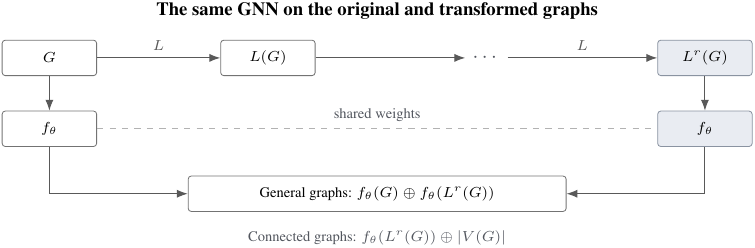}
 \caption{The general line graph adapter applies the same model to $G$ and $L^r(G)$ and
 concatenates their outputs. Intermediate line graphs are used to construct
 $L^r(G)$ but are not passed through the model. For connected graphs,
 $|V(G)|$ can replace the output on $G$.}
 \label{fig:ilg-adapter}
\end{figure}

For the expressivity guarantee below, let $f_\theta$ belong to a
$3$-WL-equivalent GNN family, and let $\oplus$ denote concatenation.
For arbitrary simple graphs, define the
\emph{general adapter}
\begin{equation}
 z^{\mathrm{gen}}_{\theta,r}(G)
   = f_\theta(G)\oplus f_\theta(L^r(G)).
 \label{eq:general-adapter}
\end{equation}
Figure~\ref{fig:ilg-adapter} shows the two model evaluations. The weights may
be shared, as in our default implementation. Allowing separate weights does
not change which graph pairs the model family can distinguish. At $r=0$,
one evaluation gives both outputs.

For connected graphs, the \emph{connected adapter} uses one neural branch:
\begin{equation}
 z^{\mathrm{con}}_{\theta,r}(G)
   = f_\theta(L^r(G))\oplus |V(G)|.
 \label{eq:connected-adapter}
\end{equation}
The vertex count of $G$ separates the triangle from the claw, and separates
short paths whose iterates have become empty. This definition therefore applies to every
connected finite simple graph. If paths and the claw are excluded, the scalar
can be omitted and only $L^r(G)$ is encoded.

\begin{corollary}[Universal expressivity transfer]
\label{cor:universal-adapter}
The general adapter family distinguishes exactly the same graph pairs as
$S_{\le r}$ on all finite simple graphs. The connected adapter has the same
property on connected graphs. Each family therefore distinguishes every
non-isomorphic pair in its domain at all sufficiently large
depths, and becomes strictly more expressive with each additional depth.
\end{corollary}

The general statement follows from Theorem~\ref{thm:endpoint-sufficiency}.
For connected
graphs, the vertex count identifies a path whose iterate is empty and distinguishes
the Whitney pair; in all other cases, backward transfer recovers the
earlier signatures. Appendix~\ref{app:adapter-proof} gives the proof.
The argument applies to any $3$-WL-equivalent family, using its existing
expressivity result.

\paragraph{GNN instantiations.}
We instantiate the adapter with PPGN++ \citep{puny2023polynomials} and
G$^2$N$^2$ \citep{piquenot2024grammatical}. Both maintain pair features;
G$^2$N$^2$ also maintains vertex features. The adapter supplies the equality
and adjacency relations of $L^r(G)$ to their existing update rules.
We also extend ILG-$k$-GNN \citep{yang2026implicit} to arbitrary line depth.
Let $J_k$ denote its underlying graph model. Replacing $J_k(L(G))$ with
$J_k(L^r(G))$ defines ILG$^r$-$k$-GNN. At positive depths, it represents
vertices of $L^r(G)$ by edges of $L^{r-1}(G)$ and determines adjacency from
shared endpoints. We test $k=3$, matching the other model families and our
expressivity guarantee. Appendix~\ref{app:backbone-implementations} gives
the model equations and implementation details.

\section{Expressivity Evaluation on BREC}
\label{sec:experiments}

We test whether the adapted GNNs distinguish graph pairs that $3$-WL cannot
distinguish before transformation. BREC contains $400$ non-isomorphic pairs
and relabeled isomorphic pairs for reliability checks \citep{wang2024brec}.
We use the official dataset and keep its pair numbering at every depth.
$3$-WL distinguishes $270/400$ original pairs. Separating any of the other
$130$ pairs therefore demonstrates expressivity beyond the original
$3$-WL-equivalent model.

\paragraph{Exact WL results.}
For each pair, we determine the first depth at which $3$-WL distinguishes
its iterated line graphs, using exact refinement or a mathematical
certificate. The cumulative numbers of separated pairs through depths
$0$--$6$ are $270,359,360,399,399,399,400$. One transformation adds $50$
strongly regular, $20$ four-vertex-condition and $19$ distance-regular
pairs. A second transformation separates the remaining distance-regular
pair, and a third separates another $39$ CFI pairs. Pair $354$ is
indistinguishable through depth five and distinguished at depth six.
Appendix~\ref{app:brec-depth-certificate} proves this without constructing
the full sixth line graph.

\begin{table}[t]
\centering
\caption{\textbf{BREC coverage grows with line depth.}
Cumulative separations out of $400$ through depth $R$. After the full
depth-zero run, we evaluate each pair at the first depth where exact $3$-WL
separates it, avoiding the cost of larger line graphs for pairs already
separated. \emph{Pairs run} gives the number evaluated at that depth; native ILG
differs at depth one ($^\dagger$). Indented rows split each depth's new
separations by BREC category. Exact counts are certified $3$-WL results; every neural separation
passes its own isomorphic control.}
\label{tab:brec}
\vspace{4pt}
\small
\setlength{\tabcolsep}{3pt}
\renewcommand{\arraystretch}{1.13}
\begin{tabular*}{\linewidth}{@{\extracolsep{\fill}}clrrrrr@{}}
\toprule
& & & & \multicolumn{3}{c}{Neural separations, untrained models}\\
\cmidrule(l){5-7}
$R$ & Pairs first separated at this depth & Pairs run & Exact
  & PPGN++ & G$^2$N$^2$ & Native ILG$^\dagger$\\
\midrule
0 & Root-separable groups ($270$) & 400 & 270 & 270 & 270 & ---\\
1 & Harder regular graphs ($89$) & 89 & 359 & 359 & 359 & 359\\
& \quad Strongly regular & 50 & $+50$ & $+50$ & $+50$ & $+50$\\
& \quad Four-vertex condition & 20 & $+20$ & $+20$ & $+20$ & $+20$\\
& \quad Distance regular & 19 & $+19$ & $+19$ & $+19$ & $+19$\\
\addlinespace[3pt]
2 & Remaining distance-regular pair & 1 & 360 & 360 & 360 & 360\\
\addlinespace[3pt]
\textbf{3} & \textbf{Harder CFI pairs ($39$)} & \textbf{39} & \textbf{399}
  & \textbf{399} & \textbf{384} & \textbf{399}\\
& \quad CFI, $3$-WL-hard & 20 & $+20$ & $+20$ & $+15$ & $+20$\\
& \quad CFI, $4$-WL-hard & 19 & $+19$ & $+19$ & $+9$ & $+19$\\
\midrule
6 & Final CFI pair $354$ ($1$) & --- & 400 & --- & --- & ---\\
\bottomrule
\end{tabular*}
\par\vspace{4pt}
\begin{minipage}{\linewidth}
\footnotesize
All models use untrained FP64/$\sin(5x)$ evaluation on the stated graph
transformation.
The root row is a full $400$-pair control; later rows evaluate only the pairs
assigned to that depth. Counts through $R\le2$ agree across ten seeds; the
$R=3$ row and its sub-rows use seed $100$ only.
$^\dagger$Native ILG starts with all $400$ pairs at $r=1$.
---: not evaluated. Depth six is certified only, with neural evaluation
omitted due to computational limits.
\end{minipage}
\end{table}

\paragraph{Neural protocol.}
\looseness=-1
We first evaluate PPGN++ and G$^2$N$^2$ on all $400$ original pairs and
native ILG on all $400$ pairs at depth one. We then evaluate each remaining pair except $354$
at the first depth where exact $3$-WL separates it. We test $89$ pairs at
depth one for PPGN++ and G$^2$N$^2$, one distance-regular pair at depth two,
and $39$ CFI pairs at depth three. All models use width $16$,
five neural layers, FP64 arithmetic, $\sin(5x)$ activation and a
$16$-dimensional output on $L^r(G)$ alone. No original-graph embedding or
vertex count is appended in these experiments; the general adapter in
Equation~\eqref{eq:general-adapter} is not evaluated.

All neural results in Table~\ref{tab:brec} use randomly initialized models without
training. Counts through depth two agree across ten seeds
($100,200,\ldots,1000$); depth three uses seed $100$ for each backbone.
Appendix~\ref{app:numerical-ablation} reports activation and precision
ablations\rev{, trained on the original graphs,} that support our
numerical settings.

Following the BREC evaluation protocol \citep{wang2024brec}, we evaluate
$32$ relabeled non-isomorphic comparisons and $32$ isomorphic control
comparisons for each graph pair and seed. All $128$ graph
inputs are evaluated independently; neural outputs are not reused across
relabelings. We report separation only when both the main test and its
own reliability control pass.

Compressed execution reduces memory without changing the model's
formulation (Appendix~\ref{app:compressed-execution});
Appendix~\ref{app:neural-protocol} gives the remaining details.
\rev{Only depth three uses compressed execution. Its classes are the orbits of vertex pairs under automorphisms of the CFI
graphs. It stores $6$ to $79$ times fewer features (median $26$).}

\paragraph{Observed gains.}
PPGN++ rises from $270$ root separations to $399$ through depth three;
native ILG rises from $359$ at depth one to $399$. G$^2$N$^2$ matches the
exact WL counts through depth two and separates another $24$ of the $39$
depth-three CFI pairs, reaching $384$. All $117$ depth-three evaluations pass
their own isomorphic control. Thus every model distinguishes more pairs
after transformation, and PPGN++ and native ILG match the exact WL counts
through depth three. At depth three, however, G$^2$N$^2$ outputs for
relabeled copies of one graph lie up to $3.0$ from their mean (output norm
about $1.7$), compared with below $10^{-4}$ for the other models. In each of
its $15$ misses, this variation exceeds the distance between the mean
outputs of the two graphs. A finite network evaluated in floating point can therefore fall
short of its family's expressivity.

\paragraph{Interpretation.}
For PPGN++, the gain from $270$ to $399$ pairs shows that an unchanged
$3$-WL-equivalent GNN applied to iterated line graphs can separate pairs
beyond the $3$-WL limit on the original graphs. The $39$ depth-three
pairs show that a third transformation adds further separations.

These results measure separation on BREC with the stated model parameters.
They do not measure generalization to unseen graph families or performance
on a prediction task. The table also does not establish that neural
separation persists at greater depths, since each additional pair is
evaluated only at its assigned depth.

\section{Expressivity and Computational Cost}
\label{sec:complexity-evidence}
\label{sec:computation}

Increasing WL dimension uses larger vertex tuples, whereas increasing
line depth uses the same pair update on a transformed graph. One-step
ILG-$3$-WL and root $4$-WL are incomparable
\citep{yang2026implicit}. We also obtain
$S_{\le r}\preceq(3r+2)\text{-FWL}$ for every $r\ge0$
(Appendix~\ref{app:relative-expressivity}). In particular, $6$-WL on the
original graphs distinguishes every pair distinguished by ILG-$3$-WL.
Since one line step and one extra WL dimension do not subsume each other,
the choice between them also depends on cost.
We examine how graph structure affects the cost of these two ways to
increase expressivity.

The cost of line refinement is set by the order of the transformed graph,
which depends on the degrees of $G$.
Write $n_r=|V(L^r(G))|$, and let $\bar d$ and $\sigma_d^2$ be the mean
and variance of the degrees in $G$. Then
\begin{equation}
 n_1=m,\qquad
 n_2=\sum_{v\in V(G)}\binom{d_G(v)}2
     =\frac n2\bigl(\bar d^2-\bar d+\sigma_d^2\bigr).
 \label{eq:degree-growth}
\end{equation}
Direct $4$-WL, implemented as $3$-FWL, stores $n^3$ tuple colors;
ILG$^r$-$3$-WL stores $n_r^2$ pair colors. In each refinement round,
the update for every pair on $L^r(G)$ uses all $n_r$ replacement vertices,
giving $n_r^3$ combinations. Root $4$-WL instead considers $n^4$
combinations of a triple and a replacement vertex. The line test can
therefore store fewer colors than $4$-WL ($n_r^2<n^3$) yet perform more work
per round ($n_r^3>n^4$). These counts describe direct
enumeration; actual runtime also depends on sorting and assigning colors.

\begin{figure}[t]
 \centering
 \includegraphics[width=\linewidth]{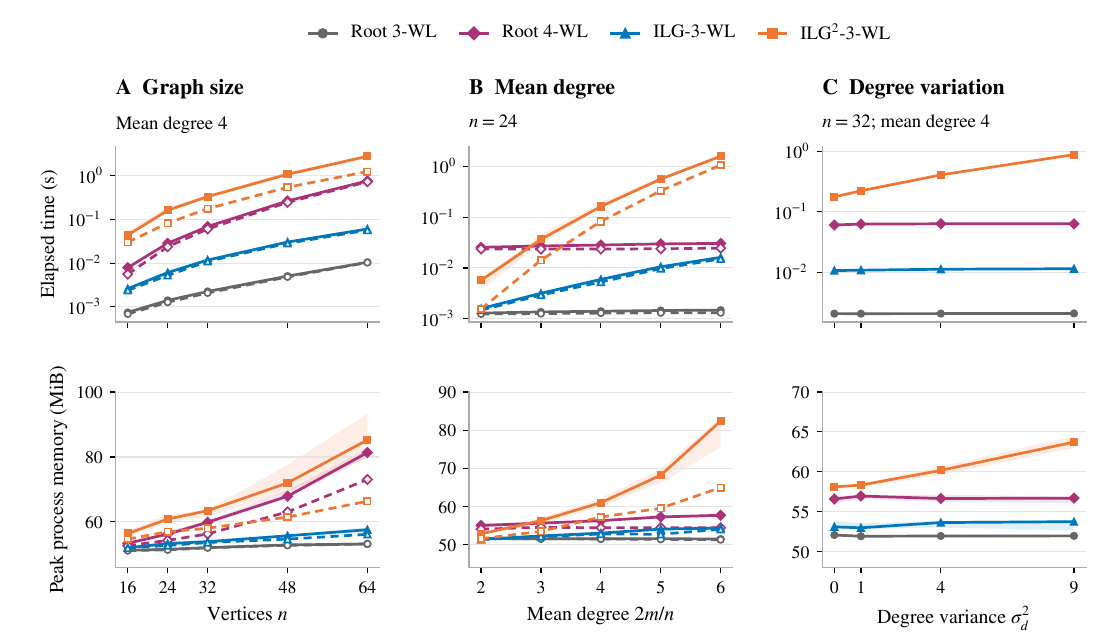}
 \caption{\textbf{Time and memory costs across graph sizes and degree distributions.}
 Solid curves represent uniform fixed-edge graphs in A--B and two-degree
 graphs in C; dashed curves represent regular graphs.
 Appendix~\ref{app:synthetic-cost} gives the protocol.}
 \label{fig:synthetic-cost}
\end{figure}

Figure~\ref{fig:synthetic-cost} measures time and peak process memory for
one refinement round, including construction and initialization, on an
Apple M2 CPU. Both FWL dimensions use the same batched refinement routine.
We use $24$ settings, five graph seeds and five timing repetitions per graph
and method. Panels A--C vary graph size, mean degree and degree variance
in turn.

\paragraph{Sparsity can favor shallow transformation.}
At fixed mean degree, $n_1=n\bar d/2$ grows linearly with $n$, so one
transformation retains a quadratic pair-state count. In panel A, uniform
graphs with $64$ vertices and mean degree four take $0.061$ seconds with
ILG-$3$-WL versus $0.771$ seconds with root $4$-WL, a $12.7\times$ speedup,
with $58$ versus $81$ MiB peak memory. This advantage concerns the measured
refinement step, not time to identification.

\paragraph{Density can reverse the cost ordering.}
Panel B holds $n=24$ fixed. Increasing mean degree from two to six raises
depth-two time on uniform graphs from $0.0057$ to $1.588$ seconds
($279\times$), compared with $0.0256$ to $0.0305$ seconds ($1.19\times$)
for root $4$-WL. ILG$^2$-$3$-WL changes from faster to slower than root
$4$-WL. Added edges enlarge the line graphs but leave the root tuple count
unchanged.

\paragraph{Degree variation adds a cost at the second step.}
Panel C fixes both $n$ and $m$, so $n_1$ stays constant. Increasing degree
variance from zero to nine enlarges $n_2$ from $192$ to $336$ and raises
depth-two time $4.99\times$, while depth-one and root costs change little.
Thus with the same numbers of vertices and edges, more diverse node degrees
make the second transformation much more expensive. Peak memory
rises from $58$ to $64$ MiB. Its relative increase is smaller because
these totals include roughly $51$ MiB of baseline process memory.

Overall, the direct work of a line transformation grows with the degrees of
the graph being transformed, whereas that of a higher WL dimension depends
only on the number of vertices. Shallow transformation therefore gains most
over root $4$-WL on sparse graphs with similar degrees.

\rev{\paragraph{Cost to stability and to separation.}
The orderings above remain when each test runs until its coloring is
stable. One line step is $1.7$ to $15.5$ times faster than root $4$-WL in all $24$
settings, and two line steps are faster only at mean degree two or, for regular
graphs, three (Appendix~\ref{app:stable-cost}). We also measured the time
to separate hard pairs. Raising $k$ is faster on the strongly regular and four-vertex-condition
families, with median factors of $9$ and $77$, and on the two CFI pairs
where both searches finished. One line step is $4$ times
faster on a pair that needs $5$-WL
(Appendix~\ref{app:depth-vs-dimension}). We do not claim that either route
is more efficient in general. The read counts $2n_r^3$ and $(k-1)n^k$
predict the cheaper route for $198$ of the $201$ pairs.}

\section{Discussion and Conclusion}
\label{sec:conclusion}

We prove that $3$-WL distinguishes every non-isomorphic graph pair at some
finite line transformation depth. Each additional depth can distinguish
new pairs, and retaining the original and final graph signatures is
sufficient to preserve all earlier separations. The resulting adapter
extends $3$-WL-equivalent GNN families without changing their update rules.
On BREC, all three tested models improve with line transformation, and
PPGN++ and native ILG match the exact separation counts through depth three.

The required depth and graph size can still be large. For some families of
$3$-regular CFI graph pairs, the first separating depth grows at least
linearly with the original vertex count. By that depth, the number of
vertices in the iterated graph grows at least exponentially with the square
of the original vertex count (Appendix~\ref{app:structural-cost-rules}).
These bounds concern the size of explicit line graphs; compressed
execution may avoid storing them in full.
\rev{There are known classes of graphs that do not require large line
depth. Graphs of treewidth at most two need no line step
\citep{kiefer2022decompose}. On BREC, the hard regular
pairs need depth one or two, and the $40$ CFI pairs not separated on the original graphs need depth three or six.}

Our compressed evaluation uses graph symmetries to make the tested cases
feasible. Efficient execution on less symmetric graphs remains an open
problem. Another question is the width, number of layers and numerical
conditioning needed for a finite network to match $3$-WL on large line graphs.
The depth-three G$^2$N$^2$ misses in Section~\ref{sec:experiments} show
that this question matters in practice.

We study uncolored graphs and graph-level representations. Extending the
adapter to attributed graphs or node and edge prediction requires specifying
how attributes and predictions map between the original and transformed graphs.

\clearpage
\subsubsection*{Reproducibility}
The supplementary code includes both adapters, all three models, tests
comparing dense and compressed evaluation, and the runners and configurations
that regenerate every reported result: the exact WL depths and their
per-pair certificates, the pair-$354$ certificates, the neural BREC
evaluations, the numerical ablation and the cost measurements. It also contains the Lean formalization, its theorem index
and its explicitly stated published premises.
Appendices~\ref{app:neural-protocol} and~\ref{app:complexity-details}
specify the evaluation and resource measurements.

\subsubsection*{Ethics Statement}
This work studies finite graph invariants and synthetic expressivity
benchmarks. It uses no personal or sensitive data.

\subsubsection*{Use of AI Tools}
AI tools assisted with proofs, implementation, synthetic graph generation,
and writing TikZ code for diagrams.
AI tools also assisted in writing and revising the manuscript.
The author formulated the research questions and mathematical claims,
designed the experiments, and is responsible for all claims, citations and
experimental results.

\pdfbookmark[1]{References}{refs}
\begingroup
\raggedright
\bibliography{iclr2027_conference}

@article{whitney1932congruent,
  title = {Congruent Graphs and the Connectivity of Graphs},
  author = {Whitney, Hassler},
  journal = {American Journal of Mathematics},
  volume = {54},
  number = {1},
  pages = {150--168},
  year = {1932},
  doi = {10.2307/2371086}
}

@article{cai1992cfi,
  title = {An optimal lower bound on the number of variables for graph identification},
  author = {Cai, Jin-Yi and F{\"u}rer, Martin and Immerman, Neil},
  journal = {Combinatorica},
  volume = {12},
  number = {4},
  pages = {389--410},
  year = {1992},
  doi = {10.1007/BF01305232}
}

@article{hartke2003minimum,
  title = {Minimum Degree Growth of the Iterated Line Graph},
  author = {Hartke, Stephen G. and Higgins, Aparna W.},
  journal = {Ars Combinatoria},
  volume = {69},
  pages = {275--283},
  year = {2003}
}

@inproceedings{xu2019gin,
  title = {How Powerful are Graph Neural Networks?},
  author = {Xu, Keyulu and Hu, Weihua and Leskovec, Jure and Jegelka, Stefanie},
  booktitle = {International Conference on Learning Representations},
  year = {2019},
  url = {https://openreview.net/forum?id=ryGs6iA5Km}
}

@article{morris2019weisfeiler,
  title = {{Weisfeiler} and {Leman} Go Neural: Higher-Order Graph Neural Networks},
  author = {Morris, Christopher and Ritzert, Martin and Fey, Matthias and Hamilton, William L. and Lenssen, Jan Eric and Rattan, Gaurav and Grohe, Martin},
  journal = {Proceedings of the AAAI Conference on Artificial Intelligence},
  volume = {33},
  number = {01},
  pages = {4602--4609},
  year = {2019},
  doi = {10.1609/aaai.v33i01.33014602}
}

@inproceedings{maron2019ppgn,
  title = {Provably Powerful Graph Networks},
  author = {Maron, Haggai and Ben-Hamu, Heli and Serviansky, Hadar and Lipman, Yaron},
  booktitle = {Advances in Neural Information Processing Systems},
  editor = {H. Wallach and H. Larochelle and A. Beygelzimer and F. d\textquotesingle Alch\'{e}-Buc and E. Fox and R. Garnett},
  volume = {32},
  publisher = {Curran Associates, Inc.},
  year = {2019},
  url = {https://proceedings.neurips.cc/paper_files/paper/2019/file/bb04af0f7ecaee4aae62035497da1387-Paper.pdf}
}

@inproceedings{grohe2021logic,
  title = {The Logic of Graph Neural Networks},
  author = {Grohe, Martin},
  booktitle = {2021 36th Annual ACM/IEEE Symposium on Logic in Computer Science (LICS)},
  pages = {1--17},
  year = {2021},
  doi = {10.1109/LICS52264.2021.9470677}
}

@book{chen2019coherent,
  title = {Coherent Configurations},
  author = {Chen, Gang and Ponomarenko, Ilia},
  publisher = {Central China Normal University Press},
  address = {Wuhan},
  year = {2019}
}

@article{ramane2005spectra,
  title = {Spectra and energies of iterated line graphs of regular graphs},
  author = {Ramane, H. S. and Walikar, H. B. and Rao, S. B. and
            Acharya, B. D. and Hampiholi, P. R. and Jog, S. R. and Gutman, I.},
  journal = {Applied Mathematics Letters},
  volume = {18},
  number = {6},
  pages = {679--682},
  year = {2005},
  doi = {10.1016/j.aml.2004.04.012}
}

@inproceedings{yang2024theoretical,
  title = {Theoretical Insights into Line Graph Transformation on Graph Learning},
  author = {Yang, Fan and Huang, Xingyue},
  booktitle = {Proceedings of the 4th (2025) and 3rd (2024) NeurIPS Workshops on Symmetry and Geometry in Neural Representations},
  pages = {996--1016},
  year = {2026},
  editor = {Acosta, Francisco and Azeglio, Simone and Tolooshams, Bahareh and
    van de Geijn, Chase and Shewmake, Christian and Sanborn, Sophia and Miolane, Nina},
  volume = {282},
  series = {Proceedings of Machine Learning Research},
  publisher = {PMLR},
  url = {https://proceedings.mlr.press/v282/yang26a.html}
}

@misc{chen2025uncolored,
  title = {Some remarks on the uncolored versions of the original {CFI}-graphs},
  author = {Chen, Yijia and Flum, J{\"o}rg and Liu, Mingjun},
  year = {2025},
  eprint = {2507.01459},
  archivePrefix = {arXiv},
  primaryClass = {cs.DM},
  url = {https://arxiv.org/abs/2507.01459}
}

@article{fuhlbruck2021identifiability,
  title = {Identifiability of Graphs with Small Color Classes by the {Weisfeiler--Leman} Algorithm},
  author = {Fuhlbr{\"u}ck, Frank and K{\"o}bler, Johannes and Verbitsky, Oleg},
  journal = {SIAM Journal on Discrete Mathematics},
  volume = {35},
  number = {3},
  pages = {1792--1853},
  year = {2021},
  doi = {10.1137/20M1327550}
}

@article{ponomarenko2023wl,
  title = {On the {WL}-dimension of circulant graphs of prime power order},
  author = {Ponomarenko, Ilia},
  journal = {Algebraic Combinatorics},
  volume = {6},
  number = {6},
  pages = {1469--1490},
  year = {2023},
  doi = {10.5802/alco.315}
}

@inproceedings{knor1998histories,
  title = {Histories in iterated line graphs},
  author = {Knor, Martin and Niepel, {\v L}udov{\'\i}t},
  booktitle = {Zborn{\'\i}k z v{\'y}ro{\v c}nej konferencie Stavebnej fakulty STU},
  publisher = {Slovak Technical University},
  address = {Bratislava},
  pages = {201--210},
  year = {1998}
}

@misc{yang2026implicit,
  title = {On the Expressive Power of Implicit Line-Graph Higher-Order
    {Weisfeiler--Leman}},
  author = {Yang, Fan},
  year = {2026},
  eprint = {2609.16412},
  archivePrefix = {arXiv},
  primaryClass = {cs.SI},
  url = {https://arxiv.org/abs/2609.16412}
}

@inproceedings{wang2024brec,
  title = {An Empirical Study of Realized {GNN} Expressiveness},
  author = {Wang, Yanbo and Zhang, Muhan},
  booktitle = {Proceedings of the 41st International Conference on Machine Learning},
  pages = {52134--52155},
  year = {2024},
  editor = {Salakhutdinov, Ruslan and Kolter, Zico and Heller, Katherine and
    Weller, Adrian and Oliver, Nuria and Scarlett, Jonathan and Berkenkamp, Felix},
  volume = {235},
  series = {Proceedings of Machine Learning Research},
  publisher = {PMLR},
  url = {https://proceedings.mlr.press/v235/wang24cl.html}
}

@misc{immerman2019wl,
  title = {The {$k$}-Dimensional {Weisfeiler-Leman} Algorithm},
  author = {Immerman, Neil and Sengupta, Rik},
  year = {2019},
  eprint = {1907.09582},
  archivePrefix = {arXiv},
  primaryClass = {cs.CC},
  url = {https://arxiv.org/abs/1907.09582}
}

@inproceedings{puny2023polynomials,
  title = {Equivariant Polynomials for Graph Neural Networks},
  author = {Puny, Omri and Lim, Derek and Kiani, Bobak and Maron, Haggai and Lipman, Yaron},
  booktitle = {Proceedings of the 40th International Conference on Machine Learning},
  pages = {28191--28222},
  year = {2023},
  editor = {Krause, Andreas and Brunskill, Emma and Cho, Kyunghyun and
    Engelhardt, Barbara and Sabato, Sivan and Scarlett, Jonathan},
  volume = {202},
  series = {Proceedings of Machine Learning Research},
  publisher = {PMLR},
  url = {https://proceedings.mlr.press/v202/puny23a.html}
}

@inproceedings{piquenot2024grammatical,
  title = {{G$^2$N$^2$}: {Weisfeiler} and {Lehman} go grammatical},
  author = {Piquenot, Jason and Moscatelli, Aldo and B{\'e}rar, Maxime and H{\'e}roux, Pierre and Raveaux, Romain and Ramel, Jean-Yves and Adam, S{\'e}bastien},
  booktitle = {The Twelfth International Conference on Learning Representations},
  year = {2024},
  url = {https://openreview.net/forum?id=eZneJ55mRO}
}

@book{otto1997bounded,
  title = {Bounded Variable Logics and Counting: A Study in Finite Models},
  author = {Otto, Martin},
  series = {Lecture Notes in Logic},
  volume = {9},
  publisher = {Springer},
  address = {Berlin},
  year = {1997}
}

@article{vanrooij1965interchange,
  title = {The interchange graph of a finite graph},
  author = {van Rooij, A. C. M. and Wilf, H. S.},
  journal = {Acta Mathematica Academiae Scientiarum Hungaricae},
  volume = {16},
  number = {3--4},
  pages = {263--269},
  year = {1965},
  doi = {10.1007/BF01904834}
}

@article{beineke1970characterizations,
  title = {Characterizations of derived graphs},
  author = {Beineke, Lowell W.},
  journal = {Journal of Combinatorial Theory},
  volume = {9},
  number = {2},
  pages = {129--135},
  year = {1970},
  doi = {10.1016/S0021-9800(70)80019-9}
}

@article{hella1996logical,
  title = {Logical Hierarchies in {PTIME}},
  author = {Hella, Lauri},
  journal = {Information and Computation},
  volume = {129},
  number = {1},
  pages = {1--19},
  year = {1996},
  doi = {10.1006/inco.1996.0070}
}

@inproceedings{morris2020sparse,
  title = {{Weisfeiler} and {Leman} Go Sparse: Towards Scalable Higher-Order Graph Embeddings},
  author = {Morris, Christopher and Rattan, Gaurav and Mutzel, Petra},
  booktitle = {Advances in Neural Information Processing Systems},
  pages = {21824--21840},
  publisher = {Curran Associates, Inc.},
  volume = {33},
  year = {2020},
  url = {https://proceedings.neurips.cc/paper_files/paper/2020/hash/f81dee42585b3814de199b2e88757f5c-Abstract.html}
}

@inproceedings{bodnar2021topological,
  title = {{Weisfeiler} and {Lehman} Go Topological: Message Passing Simplicial Networks},
  author = {Bodnar, Cristian and Frasca, Fabrizio and Wang, Yuguang and Otter, Nina and Mont{\'u}far, Guido F. and Li{\`o}, Pietro and Bronstein, Michael M.},
  booktitle = {Proceedings of the 38th International Conference on Machine Learning},
  pages = {1026--1037},
  volume = {139},
  series = {Proceedings of Machine Learning Research},
  publisher = {PMLR},
  year = {2021},
  url = {https://proceedings.mlr.press/v139/bodnar21a.html}
}

@inproceedings{bodnar2021cellular,
  title = {{Weisfeiler} and {Lehman} Go Cellular: {CW} Networks},
  author = {Bodnar, Cristian and Frasca, Fabrizio and Otter, Nina and Wang, Yuguang and Li{\`o}, Pietro and Mont{\'u}far, Guido and Bronstein, Michael},
  booktitle = {Advances in Neural Information Processing Systems},
  pages = {2625--2640},
  publisher = {Curran Associates, Inc.},
  volume = {34},
  year = {2021},
  url = {https://proceedings.neurips.cc/paper_files/paper/2021/hash/157792e4abb490f99dbd738483e0d2d4-Abstract.html}
}

@inproceedings{chen2019supervised,
  title = {Supervised Community Detection with Line Graph Neural Networks},
  author = {Chen, Zhengdao and Li, Lisha and Bruna, Joan},
  booktitle = {International Conference on Learning Representations},
  year = {2019},
  url = {https://openreview.net/forum?id=H1g0Z3A9Fm}
}

@article{jiang2023coembedding,
  title = {Co-Embedding of Nodes and Edges with Graph Neural Networks},
  author = {Jiang, Xiaodong and Zhu, Ronghang and Ji, Pengsheng and Li, Sheng},
  journal = {IEEE Transactions on Pattern Analysis and Machine Intelligence},
  volume = {45},
  number = {6},
  pages = {7075--7086},
  year = {2023},
  doi = {10.1109/TPAMI.2020.3029762},
}

@article{cai2022linegraph,
  title = {Line Graph Neural Networks for Link Prediction},
  author = {Cai, Lei and Li, Jundong and Wang, Jie and Ji, Shuiwang},
  journal = {IEEE Transactions on Pattern Analysis and Machine Intelligence},
  volume = {44},
  number = {9},
  pages = {5103--5113},
  year = {2022},
  doi = {10.1109/TPAMI.2021.3080635}
}

@article{choudhary2021alignn,
  title = {Atomistic Line Graph Neural Network for Improved Materials Property Predictions},
  author = {Choudhary, Kamal and DeCost, Brian},
  journal = {npj Computational Materials},
  volume = {7},
  pages = {185},
  year = {2021},
  doi = {10.1038/s41524-021-00650-1}
}

@inproceedings{feng2023fwl,
  title = {Extending the Design Space of Graph Neural Networks by Rethinking Folklore {Weisfeiler-Lehman}},
  author = {Feng, Jiarui and Kong, Lecheng and Liu, Hao and Tao, Dacheng and Li, Fuhai and Zhang, Muhan and Chen, Yixin},
  booktitle = {Advances in Neural Information Processing Systems},
  pages = {9029--9064},
  publisher = {Curran Associates, Inc.},
  volume = {36},
  year = {2023},
  doi = {10.52202/075280-0397},
  url = {https://proceedings.neurips.cc/paper_files/paper/2023/hash/1cac8326ce3fbe79171db9754211530c-Abstract-Conference.html}
}

@inproceedings{neuen2024homomorphism,
  title = {Homomorphism-Distinguishing Closedness for Graphs of Bounded Tree-Width},
  author = {Neuen, Daniel},
  booktitle = {41st International Symposium on Theoretical Aspects of Computer Science (STACS 2024)},
  series = {Leibniz International Proceedings in Informatics (LIPIcs)},
  volume = {289},
  pages = {53:1--53:12},
  publisher = {Schloss Dagstuhl -- Leibniz-Zentrum f{\"u}r Informatik},
  year = {2024},
  doi = {10.4230/LIPIcs.STACS.2024.53}
}

@article{kiefer2022decompose,
  title = {The Power of the {Weisfeiler--Leman} Algorithm to Decompose Graphs},
  author = {Kiefer, Sandra and Neuen, Daniel},
  journal = {SIAM Journal on Discrete Mathematics},
  volume = {36},
  number = {1},
  pages = {252--298},
  year = {2022},
  doi = {10.1137/20M1314987}
}

@inproceedings{maron2019universality,
  title = {On the Universality of Invariant Networks},
  author = {Maron, Haggai and Fetaya, Ethan and Segol, Nimrod and Lipman, Yaron},
  booktitle = {Proceedings of the 36th International Conference on Machine Learning},
  series = {Proceedings of Machine Learning Research},
  volume = {97},
  publisher = {PMLR},
  year = {2019}
}

@inproceedings{abboud2021surprising,
  title = {The Surprising Power of Graph Neural Networks with Random Node Initialization},
  author = {Abboud, Ralph and Ceylan, {\.I}smail {\.I}lkan and Grohe, Martin and Lukasiewicz, Thomas},
  booktitle = {Proceedings of the Thirtieth International Joint Conference on Artificial Intelligence},
  year = {2021}
}
\bibliographystyle{iclr2027_conference}
\endgroup

\clearpage
\appendix
\numberwithin{equation}{section}

\section{Mathematical Background and Proof Roadmap}
\subsection{Proof roadmap}
\label{sec:proof}

To prove Theorem~\ref{thm:tower-rigidity}, suppose two graphs $G,H$ agree
under $3$-WL at every line depth. We show that they are isomorphic.
First assume the graphs are connected and have minimum degree at least five. In a
sufficiently deep iterate of $G$, we find vertices that encode a list of
all vertices of $G$, and whose stable pair colors reveal which entries of
the list are equal or adjacent. It suffices to encode one such list; we
do not need to encode every tuple of vertices.

\paragraph{Building the list.}
Each vertex of $L^2(G)$ is a pair of edges of $G$ with a common
endpoint. The Kneser relations of Appendix~\ref{app:kneser-complete} group
these vertices by that endpoint, giving one group for each vertex of $G$.
Appendix~\ref{app:endpoint-complete} relates groups whose vertices lie at a
given distance in $G$, and Appendix~\ref{app:tag-complete} creates disjoint
copies of the groups. With these constructions, we add the vertices of $G$
to the list one at a time, keeping every entry tied to the same copy of $G$
(Appendix~\ref{app:tuple-compiler-complete}). Because groups can have
different sizes, each construction divides by the group sizes, and every
relation therefore counts vertices of $G$ rather than their representatives.

\paragraph{Recovering an isomorphism.}
Matching the stable colors of $G$ and $H$ at a given depth induces matchings
at every lower depth, and the backward-transfer identity of
Appendix~\ref{app:backward-complete} makes these matchings compatible
(Appendix~\ref{app:stable-prefix-complete}). Every relation constructed for
$G$ therefore has a counterpart for $H$. We combine the relations into one
matrix expression that is nonzero exactly on encoded lists whose entries
are distinct and have the adjacencies of the list for $G$. The expression
is nonzero for $G$; hence its counterpart is nonzero for $H$, and any list
on which the counterpart is nonzero gives an isomorphism.
Appendix~\ref{app:tuple-compiler-complete} gives the construction and the
extraction of the isomorphism.

\paragraph{Returning to general graphs.}
Every connected graph other than a path, a cycle or the claw eventually
has minimum degree at least five \citep{hartke2003minimum}. The preceding
argument identifies its sufficiently high iterates; Whitney's theorem
then recovers the original graph. Paths, cycles and the claw are handled
directly (Appendix~\ref{app:connected-tower-complete}). For disconnected
graphs, Appendix~\ref{app:all-graphs-complete} matches components with
multiplicity and shows that one matching works at all depths. The
connected result applies to each matched pair.

\subsection{Notation and cited results}
\label{app:foundations}

We define the matrix notation used in the proofs. Stable pair refinement
is represented by a coherent matrix algebra; its operations let us
construct relations that are preserved between equivalent graphs.

\subsubsection{Stable pair algebras and transport}

For a finite graph \(X\), let
\[
 \mathcal A(X)=\mathcal A_X
 =\operatorname{CC}\langle I_{V(X)},J_{V(X)},A_X\rangle
\]
be the coherent matrix algebra generated by equality and adjacency.  Here
\(\operatorname{CC}\langle\cdot\rangle\) denotes closure over
\(\mathbb R\) under linear combinations, ordinary multiplication,
transpose, and Hadamard product. Stable joint refinement of ordered pairs partitions
\(V(X)^2\) into basis relations.  We write \(R_\rho^X\) for both such a
relation and its \(0\)--\(1\) matrix.  The matrices \(R_\rho^X\) have
disjoint supports, sum to \(J_{V(X)}\), and form the distinguished basis of
\(\mathcal A(X)\).  Their intersection numbers are defined by
\[
 p_{\rho\sigma}^{\tau}
 =\bigl|\{z:(x,z)\in R_\rho^X,\ (z,y)\in R_\sigma^X\}\bigr|
 \quad\bigl((x,y)\in R_\tau^X\bigr),
\]
and satisfy
\[
 R_\rho^X R_\sigma^X
 =\sum_\tau p_{\rho\sigma}^{\tau}R_\tau^X.
\]
The intersection numbers do not depend on the chosen pair \((x,y)\).
This fact and the characterization by coherent closure follow from stable pair refinement
\citep{fuhlbruck2021identifiability};
see also \citet{ponomarenko2023wl}.

An \emph{algebraic isomorphism}
\(\Phi:\mathcal A(X)\to\mathcal A(Y)\) is a linear bijection that maps the
distinguished basis bijectively and preserves \(I,J\), transpose, ordinary
multiplication, and Hadamard multiplication.  We use the term
\emph{weak isomorphism} for the same map. Trace preservation, diagonal-class
sizes, and relation cardinalities follow from the coherent operations
(Lemma~\ref{lem:weak-trace}); they are not additional hypotheses.
Matching stable signatures gives an adjacency-preserving weak isomorphism:
the shared signature encoding supplies a canonical stable-color bijection.
A general weak isomorphism need not preserve adjacency.
After choosing matching indices so that
\(\Phi(R_\rho^X)=R_\rho^Y\), we say that \(\Phi\)
\emph{transports} \(M_X\) to \(M_Y\) when \(M_Y=\Phi(M_X)\).
A construction is called \emph{canonical} below when it is defined from the
distinguished coherent basis, independently of vertex labels.

Within the tuple construction we also write \(\mathcal W(X)=\mathcal A(X)\).
Each diagonal basis relation has the form \(I_U\) for a nonempty vertex set
\(U\), called a \emph{fiber}. These fibers partition the vertex set.

\begin{lemma}[Trace and cardinalities are intrinsic]
\label{lem:weak-trace}
Every weak isomorphism of coherent matrix algebras preserves trace.  If
\(\Phi(R)=R'\) for distinguished basis relations, then
\(|R|=|R'|\); in particular, corresponding diagonal fibers have the same
cardinality.
\end{lemma}

\begin{proof}
Weak isomorphisms are exactly the algebraic isomorphisms of the
corresponding coherent configurations
\citep{chen2019coherent}. These preserve
fiber sizes and relation sizes
\citep{chen2019coherent}. Trace
preservation follows, since a diagonal basis relation \(I_U\) has trace
\(|U|\) and every other basis relation has trace zero.
\end{proof}

\begin{lemma}[Restriction to generated coherent subalgebras]
\label{lem:weak-restrict-generated}
Let \(\mathcal B_X,\mathcal B_Y\) be coherent matrix algebras and let
\(\Phi:\mathcal B_X\to\mathcal B_Y\) be a weak isomorphism.  If
\(\mathcal S_X\subseteq\mathcal B_X\) and
\(\mathcal S_Y=\Phi(\mathcal S_X)\), then \(\Phi\) restricts to a weak
isomorphism
\[
 \operatorname{CC}\langle I,J,\mathcal S_X\rangle
 \longrightarrow
 \operatorname{CC}\langle I,J,\mathcal S_Y\rangle .
\]
\end{lemma}

\begin{proof}
By \citet{chen2019coherent}, \(\Phi\) maps the left
generated algebra onto a coherent algebra and restricts to a weak
isomorphism onto it. The image contains \(I,J,\mathcal S_Y\), so it
contains the right generated algebra; applying the same argument to
\(\Phi^{-1}\) gives equality.
\end{proof}

For a coherent matrix \(M\) and a scalar \(a\), write
\([M=a]\) for the entrywise \(0\)--\(1\) indicator of the level set
\(M_{xy}=a\); similarly define \([M\ne0]\) and \([M>0]\).
We also write \(\operatorname{supp}_+(M)=[M>0]\).
These selectors belong to the same coherent algebra by finite Lagrange interpolation with
Hadamard products. The same interpolation polynomial on corresponding matrices
shows that every selector used below is transported.

\begin{lemma}[Finite coherent expressions]
\label{lem:finite-coherent-expression}
Let \(S\) be a finite set of real \(n\times n\) matrices whose real span
contains \(I,J\). Every member of \(\operatorname{CC}_{\mathbb R}\langle S\rangle\),
and in particular every distinguished basis relation, is the value of a
finite expression over \(S\) using real linear combinations, transpose,
ordinary multiplication and Hadamard multiplication. Taking
\(S=\{I,J,A_X\}\) gives \(\mathcal A(X)\).
\end{lemma}

\begin{proof}
The values of such expressions form a coherent algebra containing \(S\), and
every coherent algebra containing \(S\) contains them. They are therefore
the coherent closure of \(S\)
\citep{fuhlbruck2021identifiability}.
\end{proof}

\subsubsection{Parabolics and normalized quotients}

A \emph{parabolic} is an equivalence relation whose matrix belongs to the
coherent algebra. We also allow a \emph{restricted parabolic}, defined on a
subset of the vertex set. Thus
\[
 E=\bigcup_{a\in A} C_a\times C_a
\]
for pairwise disjoint nonempty classes \(C_a\). Its diagonal domain
projector is \(Z_E=I\circ E\).  If \(N\) is nonnegative diagonal, let
\(N^\dagger\) replace each positive diagonal entry by its reciprocal and
leave zero fixed.  The intrinsic class-size normalizer is
\[
 D_E=(I\circ E^2)^\dagger,
 \qquad D_E(x,x)=|C_a|^{-1}\quad(x\in C_a).
\]

For a matrix \(M=(M_{ab})_{a,b\in A}\), its \emph{block inflation} copies
each entry \(M_{ab}\) to every position in \(C_a\times C_b\):
\[
 \iota_E(M)[x,y]=
 \begin{cases}
 M_{ab},&x\in C_a,\ y\in C_b,\\
 0,&x\notin\operatorname{dom}(E)\text{ or }
      y\notin\operatorname{dom}(E).
 \end{cases}
\]
Such a matrix is called \emph{block-complete}. The quotient map \(q_E\)
recovers its value on each class pair, so it is the inverse of \(\iota_E\).
Dividing by the size of each intermediate class gives
\begin{equation}
\label{eq:supp-1-F-1}
\iota_E(MN)=\iota_E(M)D_E\iota_E(N).
\end{equation}
Thus a weak isomorphism that transports \(E\) also transports \(D_E\) and
the corresponding quotient operations. No ordering of the classes is needed.

\subsubsection{Line-graph conventions}

For a finite simple graph \(X\), let
\(B_X\in\{0,1\}^{V(X)\times E(X)}\) be its unsigned vertex--edge incidence
matrix, so \(B_X(v,e)=\one[v\in e]\).  With \(D_X\) the diagonal degree
matrix,
\begin{equation}
\label{eq:supp-1-F-2}
B_X^{\mathsf T}B_X=2I+A_{L(X)},
 \qquad
 B_XB_X^{\mathsf T}=D_X+A_X.
\end{equation}

We call a connected graph \emph{Whitney-general} when it is neither
\(K_3\) nor \(K_{1,3}\).  On this domain the line graph determines its root
up to isomorphism by Whitney's theorem \citep{whitney1932congruent}.  This
term refers to graph reconstruction up to isomorphism.
\citet{yang2026implicit} also proves backward transfer for stable pair
refinement. Appendix~\ref{app:stable-prefix-complete} applies their
incidence-matrix identity repeatedly to the stable algebras at successive
line depths.

\subsubsection{Cited results}

The proofs use coherent-algebra theory \citep{ponomarenko2023wl}; the
ILG equivalence, backward transfer with its incidence form, and component
matching of \citet{yang2026implicit}; Whitney reconstruction
\citep{whitney1932congruent}; and eventual minimum-degree growth
\citep{hartke2003minimum}. The proof of Theorem~\ref{thm:hard-prefix} additionally uses
line-history support bounds \citep{knor1998histories}, counting-logic
interpretations \citep{otto1997bounded}, and uncolored CFI lower bounds
\citep{cai1992cfi,chen2025uncolored}. Each result is stated with its
hypotheses where it is applied.

\section{Proofs of the Main Graph-Theoretic Results}
\label{app:graph-proofs}
\subsection{Exact execution from parent pairs}
\label{app:history-execution}

Let \(\Omega_0=V(G)\).  Recursively define
\[
 \Omega_{s+1}=\{\{x,y\}:x,y\in\Omega_s,\ x\neq y,
                    \ x\sim_{L^s(G)}y\}.
\]
Fix an arbitrary internal ID order and list each pair in that order.
The map \(\Omega_{s+1}\to E(L^s(G))\) is a bijection, and hence
\(\Omega_s\simeq V(L^s(G))\) for every \(s\).  Two elements of
\(\Omega_{s+1}\) are adjacent exactly when their two-element parent sets
intersect. We call an element of \(\Omega_s\) a \emph{history}: its nested
parent pairs record how it was obtained from \(G\). For \(s\geq1\), its
\emph{root footprint} is the subgraph of \(G\) formed by the root edges
appearing in those pairs.

This parent-pair representation of \(L^r(G)\) is the implicit line-graph
representation of \citet{yang2026implicit} applied to \(L^{r-1}(G)\). Their
proof that ILG-\(k\)-WL and \(k\)-WL on the line graph produce the same
partitions in every round therefore shows that refinement on parent pairs
computes \(S_r(G)\) exactly. The internal pair identifiers are used only for
storage and do not enter the initial colors.

\subsection{One-step backward transfer}
\label{app:backward-complete}

We use the one-step backward-transfer theorem of \citet{yang2026implicit}
and record the incidence-matrix identity from its proof, which
Appendix~\ref{app:stable-prefix-complete} needs. The cited result uses joint
ordered-pair refinement, called $2$-FWL in the present paper, and then
applies the standard arity shift. Its graph-level equivalence relation is
therefore exactly the invariant denoted $3$-WL here.

\begin{theorem}[One-step backward transfer {\citep{yang2026implicit}}]
\label{thm:backward}
Let $X,Y$ be nonempty connected finite simple graphs. If
$L(X)\equivthreewl L(Y)$, then either $X\equivthreewl Y$ or
$\{X,Y\}=\{K_3,K_{1,3}\}$ up to isomorphism. In particular, the implication
holds for connected Whitney-general graphs.
\end{theorem}

\subsubsection{Incidence-matrix identity from backward transfer}
\label{sec:published-reflection-interface}

The coordinate construction will use relations from several line depths in
one matrix algebra. For this purpose, we need more than the implication in
Theorem~\ref{thm:backward}: we also need the
reconstructed maps to preserve incidence-matrix products. We record this
property from the proof of \citet{yang2026implicit} in their notation.

For a connected Whitney-general graph $X$, outside the four small roots
$K_1$, $K_2$, the paw, and the diamond handled directly in the cited
proof, the stable basis of
$\mathcal A(L(X))$ canonically determines endpoint degrees, wedge types,
root star profiles, and endpoint dart profiles.  Let
$\mathfrak C_X$ be the resulting partition of $V(X)$ into star-profile
classes, with diagonal projectors $P_C$.  Let
\begin{equation}
\mathcal I_X=\{B_X\}\cup
 \{\widetilde B_{X,\alpha}:\alpha
       \text{ has two unequal endpoint dart profiles}\},
 \label{eq:published-incidence-family}
\end{equation}
where $B_X$ is unsigned vertex--edge incidence and each
$\widetilde B_{X,\alpha}$ is the signed incidence obtained by ordering the
two transported dart-profile labels.  Equal-profile edge fibers are left
unoriented.

The reconstruction forms
\begin{equation}
\mathcal W_X=\operatorname{span}\!\left(
   \{P_C:C\in\mathfrak C_X\}\cup
   \{P_CSMT^{\mathsf T}P_D:
     C,D\in\mathfrak C_X,\ S,T\in\mathcal I_X,\
     M\in\mathcal A(L(X))\}
 \right).
 \label{eq:published-root-space}
\end{equation}
Given an adjacency-preserving weak isomorphism
\(\varphi:\mathcal A(L(X))\to\mathcal A(L(Y))\), write primes for the
transported profile and incidence objects and
\(\Omega:\mathcal W_X\to\mathcal W_Y\) for the atomwise root map constructed
in the cited reconstruction proof. That proof establishes the following three facts.

\begin{enumerate}
  \item[(P1)] \emph{Mixed Grams.}  For every $C\in\mathfrak C_X$ and
  $S,T\in\mathcal I_X$,
  \begin{equation}
S^{\mathsf T}P_CT\in\mathcal A(L(X)),
    \label{eq:published-mixed-gram}
\end{equation}
  and the corresponding matrix is transported to its counterpart for $Y$.

  \item[(P2)] \emph{Ordinary algebra and compression.}  The space
  $\mathcal W_X$ is a unital transpose-closed real algebra containing
  $I_{V(X)},J_{V(X)},A_X$.  The map \(\Omega\) is a well-defined
  trace-preserving algebra isomorphism.  For every
  $Z\in\mathcal W_X$ and $U,V\in\mathcal I_X$,
  \begin{equation}
U^{\mathsf T}ZV\in\mathcal A(L(X)),\qquad
    \varphi(U^{\mathsf T}ZV)
      =U'{}^{\mathsf T}\Omega(Z)V',
    \label{eq:published-compression}
\end{equation}
  where \(U',V'\) are the transported incidence counterparts.  The membership of
  $I_{V(X)},\allowbreak J_{V(X)},A_X$ follows from
  $B_XB_X^{\mathsf T}=D_X+A_X$ and
  $B_XJ_{E(X)}B_X^{\mathsf T}=D_XJ_{V(X)}D_X$, together with the
  transported star-profile degree diagonal $D_X$.  On this domain $D_X$ has
  strictly positive diagonal, so finite interpolation also transports
  $D_X^{-1}$; explicitly,
  \[
    A_X=B_XB_X^{\mathsf T}-D_X,
    \qquad
    J_{V(X)}=D_X^{-1}
      (B_XJ_{E(X)}B_X^{\mathsf T})D_X^{-1}.
  \]

  \item[(P3)] \emph{Coherent closure.}  Canonical profile cells are
  constructed first on the diagonal and root edges and then by induction on
  root distance.  They are disjoint $0$--$1$ matrices summing to $J_{V(X)}$,
  form a transported basis of $\mathcal W_X$, and make it Hadamard closed.
  Hence $\mathcal W_X$ is coherent and the transported map restricts to the
  stable root algebra $\mathcal A(X)$.
\end{enumerate}

Items (P1)--(P3) summarize the backward-transfer proof in
\citet{yang2026implicit}.
Below we use its restriction to
\(\mathcal A(X)\) and equation~\eqref{eq:published-compression} with
unsigned incidence on both sides.

\subsection{Compatible stable maps and matrix constructions}
\label{app:stable-prefix-complete}

Suppose both prefixes are reconstruction-admissible and
$3$-WL does not distinguish \(L^r(G)\) and \(L^r(H)\). Backward
transfer gives a weak isomorphism between the stable algebras at each lower
depth. We show that these maps preserve incidence-matrix products between
successive depths. This allows a matrix relation constructed at one depth
to be used at a later depth while preserving the correspondence between
\(G\) and \(H\).

For graphs \(G,H\), let
\[
\begin{aligned}
 B_i&=B_{L^i(G)}\in\{0,1\}^{V(L^i(G))\times V(L^{i+1}(G))},\\
 B_i'&=B_{L^i(H)}\in\{0,1\}^{V(L^i(H))\times V(L^{i+1}(H))}.
\end{aligned}
\]
For \(0\le a\le b\), define the unsigned ancestry matrix
\[
 C_{a,b}=B_aB_{a+1}\cdots B_{b-1},
 \qquad C_{a,a}=I_{V(L^a(G))}.
\]
Write \(C_{a,b}'\) for the corresponding ancestry matrix of \(H\).

\begin{lemma}[Uniqueness on a graph-generated stable algebra]
\label{lem:stable-map-uniqueness}
If
\(\Phi,\Psi:\mathcal A(X)\to\mathcal A(Y)\) are weak isomorphisms and
\(\Phi(A_X)=\Psi(A_X)=A_Y\), then \(\Phi=\Psi\).
\end{lemma}

\begin{proof}
Both maps preserve \(I\), \(J\), transpose, ordinary multiplication,
Hadamard multiplication, and real linear combinations.  They therefore agree
on every finite expression over \(I,J,A_X\).  By
Lemma~\ref{lem:finite-coherent-expression}, those expressions span
\(\mathcal A(X)=\operatorname{CC}\langle I,J,A_X\rangle\).
\end{proof}

\begin{definition}[Reconstruction-admissible prefix]
\label{def:absolute-admissible-prefix}
A finite prefix \(G,L(G),\ldots,L^r(G)\) is
\emph{re\-con\-struction-admissible} when every \(L^i(G)\), \(i<r\), is
connected and is none of
\[
 K_1,\ K_2,\ K_3,\ K_{1,3},\ \text{the paw},\ \text{or the diamond}.
\]
These are precisely the connected graphs for which we use properties
(P1)--(P3) and equation~\eqref{eq:published-compression} at every step.
\end{definition}

\begin{theorem}[Compatible stable maps at successive depths]
\label{thm:stable-prefix-naturality}
Let \(G,H\) have reconstruction-admissible depth-\(r\) prefixes, and let
\[
 \phi_r:\mathcal A(L^r(G))\longrightarrow\mathcal A(L^r(H))
\]
be a weak isomorphism satisfying \(\phi_r(A_{L^r(G)})=A_{L^r(H)}\).
Then there are unique adjacency-preserving weak isomorphisms
\[
 \phi_i:\mathcal A(L^i(G))\longrightarrow\mathcal A(L^i(H)),
 \qquad 0\le i<r,
\]
obtained by applying the reconstruction (P1)--(P3) at each depth, and for every \(i<r\) and
\(M\in\mathcal A(L^i(G))\),
\begin{equation}
\begin{aligned}
 B_i^{\mathsf T}MB_i&\in\mathcal A(L^{i+1}(G)),\\
 \phi_{i+1}(B_i^{\mathsf T}MB_i)
 &=B_i'{}^{\mathsf T}\phi_i(M)B_i'.
\end{aligned}
\label{eq:stable-forward-naturality}
\end{equation}
Consequently, for \(0\le a\le b\le r\) and every
\(M\in\mathcal A(L^a(G))\),
\begin{equation}
\begin{aligned}
 C_{a,b}^{\mathsf T}MC_{a,b}&\in\mathcal A(L^b(G)),\\
 \phi_b(C_{a,b}^{\mathsf T}MC_{a,b})
 &=C_{a,b}'{}^{\mathsf T}\phi_a(M)C_{a,b}'.
\end{aligned}
\label{eq:stable-ancestry-naturality}
\end{equation}
\end{theorem}

\begin{proof}
Descend from \(i=r-1\) to \(0\).  Suppose that \(\phi_{i+1}\) has already
been constructed. Apply the reconstruction of
\citet{yang2026implicit} to
\(L^i(G),L^i(H)\) and the stable line-algebra map \(\phi_{i+1}\).  Items
(P1)--(P3) give a transported coherent root space and a root-side weak
isomorphism.  Restricting that map to
\(\mathcal A(L^i(G))=\operatorname{CC}\langle I,J,A_{L^i(G)}\rangle\) gives an
adjacency-preserving weak isomorphism \(\phi_i\).  Its restriction is unique
by Lemma~\ref{lem:stable-map-uniqueness}.

Now take \(M\in\mathcal A(L^i(G))\).  The stable root algebra is contained in
the reconstructed root space \(\mathcal W_{L^i(G)}\), and \(B_i\) is the unsigned
member of the incidence family \eqref{eq:published-incidence-family}.  Substituting
\(Z=M\) and \(U=V=B_i\) into \eqref{eq:published-compression} gives both the membership assertion and
\eqref{eq:stable-forward-naturality}, including compatibility with the already fixed line-side map
\(\phi_{i+1}\).  This completes the downward induction.

For \eqref{eq:stable-ancestry-naturality}, start with \(M\) at level \(a\) and apply \eqref{eq:stable-forward-naturality} successively to
\[
 M,\quad B_a^{\mathsf T}MB_a,\quad
 B_{a+1}^{\mathsf T}B_a^{\mathsf T}MB_aB_{a+1},\quad\ldots .
\]
Associativity identifies the final matrix with
\(C_{a,b}^{\mathsf T}MC_{a,b}\), and the transported side with its primed
counterpart.
\end{proof}

\begin{corollary}[Backward transfer at every earlier depth]
\label{cor:stable-prefix-equivalence}
Under the admissibility hypotheses of
Theorem~\ref{thm:stable-prefix-naturality},
\[
 L^r(G)\equivthreewl L^r(H)
 \quad\Longleftrightarrow\quad
 L^i(G)\equivthreewl L^i(H)\ \text{for every }0\le i\le r.
\]
Moreover, the canonical top stable-color map gives the unique family
\((\phi_i)_{i=0}^r\) satisfying \eqref{eq:stable-forward-naturality}.
\end{corollary}

\begin{proof}
The reverse implication is immediate.  For the forward implication, equality
of the top stable signatures supplies the adjacency-preserving weak
isomorphism \(\phi_r\) described in Appendix~\ref{app:foundations}.
Theorem~\ref{thm:stable-prefix-naturality} constructs the remaining maps, so
the stable signatures agree at every lower level.  Uniqueness follows from
Lemma~\ref{lem:stable-map-uniqueness}.
\end{proof}

\begin{corollary}[Restriction to selected vertex sets]
\label{cor:stable-corner-transport}
In the setting of Theorem~\ref{thm:stable-prefix-naturality}, every matrix
obtained from a stable input by finitely many coherent operations at one level
and products of the form \(C_{a,b}^{\mathsf T}MC_{a,b}\) lies in the stable algebra of its output
level and is transported by the corresponding \(\phi_i\).
In particular, diagonal extraction followed by a level-set selector
gives a diagonal projector onto a corresponding vertex subset. If \(Z\) is such a projector and
\(R=ZRZ\) is a transported symmetric zero--one relation, then \(\phi_i\)
restricts to a weak isomorphism between the supported coherent algebras
generated by
\[
 Z,\quad ZJZ,\quad R
\]
and their counterparts for $H$.
\end{corollary}

\begin{proof}
Same-level closure and finite interpolation hold in every coherent algebra;
level changes use \eqref{eq:stable-forward-naturality} or \eqref{eq:stable-ancestry-naturality}.
The matrices supported on this subset are closed under the same operations,
with identity \(Z\) and all-ones matrix \(ZJZ\).
The proof of Lemma~\ref{lem:weak-restrict-generated}, applied inside the
corresponding subsets, gives the final restriction.
\end{proof}

\begin{corollary}[Minimum-degree sufficient condition]
\label{cor:stable-prefix-high-degree}
If \(G,H\) are connected and have minimum degree at least five, then for
every \(r\), both depth-\(r\) prefixes are
reconstruction-admissible. Hence an adjacency-preserving weak
isomorphism at depth \(r\)
determines compatible maps at every earlier depth, satisfying
\eqref{eq:stable-forward-naturality}--\eqref{eq:stable-ancestry-naturality}.
\end{corollary}

\begin{proof}
For every graph \(X\) of minimum degree at least two,
\[
 \delta(L(X))\ge2\delta(X)-2.
\]
Thus
\(\delta(L^i(G))\ge2^i(\delta(G)-2)+2\ge5\), and likewise for \(H\).
Line graphs of connected graphs with at least two edges are connected.
Minimum degree five excludes every exceptional graph in
Definition~\ref{def:absolute-admissible-prefix}.
\end{proof}

\subsubsection{Finite stable matrix constructions}

The proofs below construct matrices using coherent operations and incidence
products. We record the permitted operations once so that each later proof
can focus on what its matrices count.

\begin{definition}[Finite stable matrix construction]
\label{def:typed-compiler-program}
Fix a reconstruction-admissible finite prefix
\(X,L(X),\ldots,L^r(X)\). For each step \(t\), let \(\ell(t)\) be
its line depth and let \(M_t=\operatorname{ev}(t)\) be the resulting
matrix. Its row and column sets are specified by coherent diagonal
projectors \(Z_L(t),Z_R(t)\), so
\[
 M_t=Z_L(t)M_tZ_R(t)\in\mathcal A(L^{\ell(t)}(X)).
\]
Thus a rectangular block is represented as a square matrix that vanishes
outside its specified row and column sets. A construction is a finite
sequence of such matrices, each obtained from the inputs or earlier
matrices.

The inputs are finitely many specified matrices in
\(\mathcal A(L^\ell(X))\), including \(I,J,A\) at each required depth.
Their row and column projectors must also be inputs or previously
constructed matrices; an unrestricted matrix uses \(I\).
At one level we allow real linear combinations, transpose, ordinary and
Hadamard products, diagonal extraction, and entrywise level-set selectors.

To pass from level \(\ell\) to \(\ell+1\), we use the incidence product
\begin{equation}
\mathsf{Gram}_\ell(t)
 =B_\ell^{\mathsf T}\operatorname{ev}(t)B_\ell
 \quad\text{at level }\ell+1.
 \label{eq:compiler-gram}
\end{equation}
Equation~\eqref{eq:stable-forward-naturality} shows that the result is
coherent and is preserved by the corresponding weak isomorphism.

We also use block inflation when the required class relation and generator
matrices have already been constructed at the target level.
A \emph{normalized inflation certificate} from level \(a\) to
level \(b>a\) consists of a finite generator set
\(S=\{s_\nu\}\subseteq\mathcal A(L^a(X))\), a coherent parabolic
\(E\in\mathcal A(L^b(X))\) whose nonempty classes are indexed by
\(V(L^a(X))\), its normalizer \(D_E\in\mathcal A(L^b(X))\), and
block-complete lifts
\(\widetilde s_\nu=\iota_E(s_\nu)\in\mathcal A(L^b(X))\).
Matched certificates satisfy
\[
 \phi_b(E)=E',\qquad \phi_b(D_E)=D_{E'},\qquad
 \phi_b(\widetilde s_\nu)
   =\widetilde s_\nu'
   =\iota_{E'}(\phi_a(s_\nu)).
\]
For a finite expression \(u\) over \(S\), define
\begin{equation}
\begin{aligned}
 \mathsf{Inf}_E(s_\nu)&=\widetilde s_\nu,\\
 \mathsf{Inf}_E(\alpha u+\beta v)
   &=\alpha\mathsf{Inf}_E(u)+\beta\mathsf{Inf}_E(v),\\
 \mathsf{Inf}_E(u^{\mathsf T})
   &=\mathsf{Inf}_E(u)^{\mathsf T},\\
 \mathsf{Inf}_E(u\circ v)
   &=\mathsf{Inf}_E(u)\circ\mathsf{Inf}_E(v),\\
 \mathsf{Inf}_E(uv)
   &=\mathsf{Inf}_E(u)D_E\mathsf{Inf}_E(v).
\end{aligned}
\label{eq:compiler-inflation}
\end{equation}
By \eqref{eq:supp-1-F-1}, its value is exactly
\(\iota_E(\operatorname{ev}(u))\). All matrices on the right have already
been constructed at level \(b\), so the result belongs to
\(\mathcal A(L^b(X))\). The two-line Kneser
certificate uses \(S=\{I,J,A_{L^\ell(X)}\}\) and the transported lifts
\(E,J,R_{L^\ell(X)}\) at level \(\ell+2\).

Reciprocals of nonzero diagonal entries are obtained by interpolation at the
same level:
\begin{equation}
N^\dagger=\sum_{a\in\operatorname{im}(N)\setminus\{0\}}
             a^{-1}[N=a].
\label{eq:compiler-reciprocal}
\end{equation}
For every selected value \(a\ne0\), interpolate on
\(\{0\}\cup\operatorname{im}(N)\).  Its indicator polynomial vanishes at
zero, so \eqref{eq:compiler-reciprocal} uses only positive Hadamard powers and needs neither \(J\) nor
matrix inversion. A construction starting at \(L^a(X)\) adds \(a\) to
all displayed line depths.
\end{definition}

\begin{lemma}[Transport of finite matrix constructions]
\label{lem:typed-compiler-naturality}
Suppose matching finite prefixes carry the stable maps
\((\phi_\ell)\) of Theorem~\ref{thm:stable-prefix-naturality}.  Let
\(\mathsf P,\mathsf P'\) be finite supported stable matrix constructions with the
same sequence of operations, supports, and inflation data.
Suppose their inputs and input supports correspond under those maps. Then every pair of corresponding expressions \(t,t'\)
satisfies
\begin{equation}
\label{eq:supp-4-19}
{\;
 \phi_{\ell(t)}(\operatorname{ev}_X(t))
 =\operatorname{ev}_Y(t').
 \;}
\end{equation}
\end{lemma}

\begin{proof}
Induct through the common sequence of operations. The claim holds for
matched inputs. A weak isomorphism preserves every coherent operation, and a
finite selector uses the same interpolation polynomial on both sides.  The
Gram case is \eqref{eq:stable-forward-naturality}.

For a normalized inflation, the parabolic \(E\), normalizer \(D_E\),
and generator lifts have already been constructed, so they correspond by induction.
Induction through the five rules in \eqref{eq:compiler-inflation}, using \eqref{eq:supp-1-F-1} for multiplication,
gives
\begin{equation}
\label{eq:supp-4-20}
\operatorname{ev}(\mathsf{Inf}_E(u))
 =\iota_E(\operatorname{ev}(u)),\qquad
 \phi_b\!\left(\operatorname{ev}(\mathsf{Inf}_E(u))\right)
 =\operatorname{ev}(\mathsf{Inf}_{E'}(u')).
\end{equation}
Here \(u'\) is the same expression with each \(s_\nu\) replaced by
\(\phi_a(s_\nu)\).
Lemma~\ref{lem:finite-coherent-expression} supplies a finite expression \(u\)
for every stable-basis generator requested by the construction.  Formula \eqref{eq:compiler-reciprocal}
handles diagonal reciprocals. For the
two-line Kneser certificate, \eqref{eq:supp-4-20} also gives
\begin{equation}
\label{eq:supp-4-21}
q_{E'}\!\left(\phi_{\ell+2}(\iota_E(M))\right)=\phi_\ell(M).
\end{equation}
Thus every constructed matrix belongs to the stable algebra at its stated
depth and is preserved by the corresponding map \(\phi_\ell\).
\end{proof}

\subsection{Recovering root vertices by Kneser relations}
\label{app:kneser-complete}

If \(\delta(G)\geq5\), stable pair refinement on \(L^2(G)\) recovers a
class for each vertex of \(G\) and the adjacency relation between these
classes. The key observation is that four common neighbors identify
disjoint edge pairs belonging to the same root star.

All matrices claimed to be coherent below are constructed using the
operations in Definition~\ref{def:typed-compiler-program}. Rectangular
incidence matrices may be used to describe their entries; the coherent
matrices themselves are square matrices at the stated line depth.

\subsubsection{The four-common-neighbor relation}

Let \(G\) be a finite simple graph, put

\[
X=L(G),\qquad Y=L(X)=L^2(G),
\]

and write \(A=A_Y\). A vertex of \(Y\) is an edge of \(X\). Define the binary relation

\begin{equation}
\label{eq:supp-5-1}
D=(J-I-A)\circ[A^2=4].
\end{equation}

Thus \(D(e,f)\) says that the two represented \(X\)-edges are disjoint and
have exactly four common neighbors in \(Y=L(X)\). This relation belongs to
\(\mathcal A(Y)\) by closure under multiplication and entrywise selection.

For a root vertex \(u\), its incident edges form a clique in \(X=L(G)\).
The edge sets of these cliques partition \(E(X)\); they are the
\emph{Krausz classes} used below.

\begin{lemma}[Krausz meaning of \(D\)]
\label{lem:krausz-meaning}

For disjoint edges \(e=ab\) and \(f=cd\) of the line graph \(X\),

\begin{align}
D(e,f)=1
&\quad\Longleftrightarrow\quad
\{a,b,c,d\}\text{ induces }K_4\text{ in }X \notag\\
&\quad\Longleftrightarrow\quad
e,f\text{ belong to the same Krausz class of }X.
\label{eq:supp-5-2}
\end{align}
\end{lemma}

\begin{proof}
A common neighbor of \(e\) and \(f\) in \(L(X)\) is an \(X\)-edge joining one endpoint of \(e\) to one endpoint of \(f\). There are at most four:

\[
ac,\ ad,\ bc,\ bd.
\]

There are exactly four precisely when all four cross edges exist. Together with \(ab,cd\), this says that the four endpoints induce \(K_4\).

Every clique of size at least four in a line graph consists of root edges through one common root vertex; a root triangle has only three members. Hence the four \(X\)-vertices lie in one root-star clique. The two \(X\)-edges \(e,f\) therefore belong to the same edge class of the Krausz decomposition. Conversely, two disjoint edges inside one root-star clique have all four cross edges, proving \eqref{eq:supp-5-2}.
\end{proof}

\subsubsection{Kneser connectivity recovers each center block}

For \(u\in V(G)\), let

\begin{equation}
\label{eq:supp-5-3}
W_u=\{\{e,f\}:e,f\in E_G(u),\ e\ne f\}\subseteq V(Y).
\end{equation}

Inside \(W_u\), relation \(D\) joins two two-element subsets of \(E_G(u)\) exactly when they are disjoint. Thus

\begin{equation}
\label{eq:supp-5-4}
D[W_u]\cong KG(d_G(u),2).
\end{equation}

For every \(s\ge5\), \(KG(s,2)\) is connected with diameter at most two: disjoint two-sets are adjacent, while two intersecting two-sets have a common disjoint two-set because their union has size three and at least two points remain.

\begin{theorem}[Recovering the root-center classes]
\label{thm:kneser-center-parabolic}

If \(\delta(G)\ge5\), then

\begin{equation}
\label{eq:supp-5-5}
{
E_W=\operatorname{supp}_+(I+D+D^2)
=\bigcup_{u\in V(G)}W_u\times W_u
}
\end{equation}

belongs to \(\mathcal A(L^2(G))\).
\end{theorem}

\begin{proof}
Lemma~\ref{lem:krausz-meaning} shows that \(D\) has no pair joining distinct Krausz classes. Equation \eqref{eq:supp-5-4} and diameter two show that every two members of one \(W_u\) are joined by a \(D\)-walk of length at most two. The \(W_u\)'s partition \(V(L^2(G))\), so the positive support in \eqref{eq:supp-5-5} is exactly their equivalence relation. Every operation in \eqref{eq:supp-5-5} is coherent.
\end{proof}

The degree-five threshold is necessary for this formula. For \(s=4\),
\(KG(4,2)\) is three disjoint edges, and for \(s=3\) it has no edges.
In either case, \eqref{eq:supp-5-5} does not connect every pair in \(W_u\).

\subsubsection{Recovering root adjacency}

For \(uv\in E(G)\), write

\[
 W_{u\mid v}
 =\bigl\{\{uv,e\}:e\in E_G(u)\setminus\{uv\}\bigr\}
 \subseteq W_u.
\]

The exact cross-block formula is

\begin{equation}
\label{eq:supp-5-6}
E_Y(W_u,W_v)=
\begin{cases}
W_{u\mid v}\times W_{v\mid u},&uv\in E(G),\\
\varnothing,&uv\notin E(G).
\end{cases}
\end{equation}

Consequently, if

\[
T=E_WAE_W,
\]

then

\begin{equation}
\label{eq:supp-5-7}
R_G=\operatorname{supp}_+(T)\circ(J-E_W)
\end{equation}

is constant on ordered pairs of distinct \(E_W\)-classes, and its quotient is exactly the adjacency relation of \(G\).

Equations \eqref{eq:supp-5-5} and \eqref{eq:supp-5-7}, together with ambient \(J\), are the generator data
of the normalized two-line certificate
\eqref{eq:compiler-inflation} from \(G\) to \(Y=L^2(G)\):
\[
 E_W=\mathsf{Inf}_{E_W}(I),\qquad
 J=\mathsf{Inf}_{E_W}(J),\qquad
 R_G=\mathsf{Inf}_{E_W}(A_G).
\]

\begin{corollary}[Root quotient exposed at depth two]
\label{cor:kneser-root-quotient}

For connected simple roots of minimum degree at least five, stable pair
refinement on \(L^2(G)\) determines:

\begin{enumerate}
\def\labelenumi{\arabic{enumi}.}
\tightlist
\item
  one quotient class \(W_u\) for every root vertex \(u\); and
\item
  root adjacency between those classes.
\end{enumerate}

An adjacency-preserving algebraic isomorphism of the two second-line stable
configurations therefore gives an algebraic isomorphism between
coherent root-side algebras containing the stable root algebras.
\end{corollary}

\begin{proof}
The relation \(E_W\) is the coherent expression \eqref{eq:supp-5-5}, so an
adjacency-preserving algebraic isomorphism transports it to its counterpart.  The
same is then true of \(T=E_WAE_W\), its positive support, and the relation
\(R_G\) in \eqref{eq:supp-5-7}.  Standard parabolic quotient calculus therefore turns the
map into an algebraic isomorphism of the two \(E_W\)-quotient configurations
that preserves the quotient of \(R_G\).  Formula \eqref{eq:supp-5-6} identifies that quotient
with root adjacency, which proves both assertions.
\end{proof}

The following appendices use these recovered root classes to represent
several root coordinates jointly in one deeper stable algebra.

\subsubsection{Evolution of the minimum degree}

For every graph \(X\) and every edge \(uv\) of \(X\),
\begin{equation}
\label{eq:supp-5-8}
d_{L(X)}(uv)=d_X(u)+d_X(v)-2,\qquad
 \delta(L^r(G))\ge2^r(\delta(G)-2)+2,
\end{equation}
where the second inequality follows by iterating the first.

Thus minimum degree at least three becomes minimum degree at least six
after two line transformations. At every later depth,
Theorem~\ref{thm:kneser-center-parabolic} recovers the vertices from two
levels earlier by the same formula.

\subsection{Endpoint relations with unequal class sizes}
\label{app:endpoint-complete}

We next group shortest-path histories by their two root endpoints. The
classes recovered above may have different sizes, so ordinary matrix
multiplication would count some root vertices more often than others.
Dividing by the class sizes removes these multiplicities. This gives the
endpoint relations needed for the tuple construction for every connected
graph of minimum degree at least five.

\subsubsection{Normalization by class size}

Let \(G\) be a finite connected graph with minimum degree at least five, put \(Y=L^2(G)\), and let

\begin{equation}
\label{eq:supp-6-1}
E=\bigcup_{s\in V(G)}S_s\times S_s
\end{equation}

be the Kneser center parabolic on \(Y\), with \(S_s=W_s\) in the notation
of Appendix~\ref{app:kneser-complete}. Here

\begin{equation}
\label{eq:supp-6-2}
|S_s|=q_s=\binom{d_G(s)}2,
\end{equation}

which need not be independent of \(s\).  With the notation of
Appendix~\ref{app:foundations}, its intrinsic normalizer is

\begin{equation}
\label{eq:supp-6-3}
H=D_E=(I\circ E^2)^\dagger,
\qquad H(h,h)=q_s^{-1}\quad(h\in S_s).
\end{equation}

Let \(W\in\{0,1\}^{V(G)\times V(Y)}\) be the class-incidence matrix,
with \(W(s,h)=1\) exactly when \(h\in S_s\), and write

\begin{equation}
\label{eq:supp-6-4}
\iota(M)=W^{\mathsf T}MW.
\end{equation}

Equation~\eqref{eq:supp-6-4} describes the entries of the square matrix
\(\iota(M)\); coherence will follow from the normalized products below.
The Kneser quotient gives

\begin{equation}
\label{eq:supp-6-5}
\iota(I)=E,\qquad \iota(J)=J,
 \qquad \iota(A_G)=R_G,
\end{equation}

where \(R_G\) is the full cross-block relation whose quotient is root adjacency. Moreover,

\begin{equation}
\label{eq:supp-6-6}
\begin{aligned}
 \iota(M\circ N)&=\iota(M)\circ\iota(N),\\
 \iota(M^{\mathsf T})&=\iota(M)^{\mathsf T},\\
 {\iota(MN)}&={\iota(M)H\iota(N)}.
\end{aligned}
\end{equation}

The product identity follows from \(WHW^{\mathsf T}=I\).
Every \(M\in\mathcal A(G)\) is a finite expression over \(I,J,A_G\)
by Lemma~\ref{lem:finite-coherent-expression}. Applying
\eqref{eq:supp-6-6} to this expression constructs \(\iota(M)\) from
\(E,J,R_G,H\), so \(\iota(M)\in\mathcal A(Y)\).

\subsubsection{Recovering the two outer vertices of a wedge}

At the two-level window
\[
 L^{2m}(G)=L^2\bigl(L^{2m-2}(G)\bigr),\qquad m\geq1,
\]
write \(S_s^{(m)}\) for its Kneser center class, \(E_m\) for the center parabolic, and

\begin{equation}
\label{eq:supp-6-8}
H_m=\bigl(I\circ E_m^2\bigr)^\dagger.
\end{equation}

Here and below, \(\iota_m\) is the normalized inflation
\(\mathsf{Inf}_{E_m}:L^{2m-2}(G)\to L^{2m}(G)\).

The minimum-degree hypothesis persists under line transformation, so all
these Kneser parabolics exist.  With \(A_m=A_{L^{2m}(G)}\), define the coherent
zero--one arm relation

\begin{equation}
\label{eq:supp-6-9a}
{
 P_m=\operatorname{supp}_+(A_mE_m)\circ(J-E_m).
 }
\end{equation}

If

\[
 h=(s;a,b)\in L^{2m}(G),
\]

write \(s\) for the common endpoint of its two edges and \(a,b\) for
their other endpoints in \(L^{2m-2}(G)\). Then the \(P_m\)-row is the indicator of
\(S_a^{(m)}\cup S_b^{(m)}\).  Indeed, multiplication by \(E_m\) expands
each adjacent vertex to its center block, while \(J-E_m\) removes the
center block \(S_s^{(m)}\).  Define

\begin{equation}
\label{eq:supp-6-9}
{
 \mathcal L_m(M)=\bigl(2I+P_mH_m\bigr)\iota_m(M).
 }
\end{equation}

\begin{lemma}[Irregular exact arm transfer]
\label{lem:irregular-arm-transfer}

For every square matrix \(M\) on \(L^{2m-2}(G)\),

\begin{equation}
\label{eq:supp-6-10}
\mathcal L_m(M)(h,\mathord\cdot)
 =\iota_m\bigl(
 M(a,\mathord\cdot)+2M(s,\mathord\cdot)+M(b,\mathord\cdot)
 \bigr).
\end{equation}
\end{lemma}

\begin{proof}
Every row of \(\iota_m(M)\) indexed by \(S_a^{(m)}\) is the block inflation of \(M(a,\mathord\cdot)\). Without normalization, multiplying by the arm relation \(P_m\) would add \(q_a^{(m)}\) identical copies of this row. The diagonal \(H_m\) gives each such row weight \(1/q_a^{(m)}\). Hence \(P_mH_m\iota_m(M)\) supplies one copy of the \(a\)-row and one copy of the \(b\)-row. The term \(2I\iota_m(M)\) supplies two copies of the center \(s\)-row. This is \eqref{eq:supp-6-10}.
\end{proof}

\subsubsection{A recurrence for path endpoints}

Define nested blocks by

\begin{equation}
\label{eq:supp-6-11}
F_x^{(0)}=\{x\},
 \qquad
 F_x^{(m)}=
 \bigcup_{s\in F_x^{(m-1)}}S_s^{(m)}
 \quad(m\ge1).
\end{equation}

Their sizes \(f_x^{(m)}=|F_x^{(m)}|\) may vary with \(x\), but their
equivalence relation is coherent:

\begin{equation}
\label{eq:supp-6-12}
E_F^{(1)}=E_1,
 \qquad E_F^{(m)}=\iota_m(E_F^{(m-1)}).
\end{equation}

On \(L^2(G)\), set

\begin{equation}
\label{eq:supp-6-13}
U_2=P_1,
 \qquad V_2=P_1-E_1.
\end{equation}

For \(m\ge2\), set

\begin{equation}
\label{eq:supp-6-14}
{
\begin{aligned}
 U_{2m}
 &=\mathcal L_m(V_{2m-2})-\iota_m(U_{2m-2}),\\
 V_{2m}
 &=U_{2m}-\iota_m(V_{2m-2}).
\end{aligned}
}
\end{equation}

Every matrix in \eqref{eq:supp-6-14} is coherent. The two recurrences cancel
the contributions of internal path vertices, leaving only the endpoints.
Specifically, if \(h\in L^{2m}(G)\) is the history of a shortest
path

\[
 x_0-x_1-\cdots-x_{2m},
\]

then

\begin{equation}
\label{eq:supp-6-15}
{
\begin{aligned}
 U_{2m}(h,\mathord\cdot)
 &=\mathbf1_{F_{x_0}^{(m)}}+
   \mathbf1_{F_{x_{2m}}^{(m)}},\\
 V_{2m}(h,\mathord\cdot)
 &=\sum_{i=0}^{2m}(-1)^i
   \mathbf1_{F_{x_i}^{(m)}}.
\end{aligned}
}
\end{equation}

For \(m=1\), the \(P_1\)-row of the history centered at \(x_1\) is
\(\mathbf1_{F_{x_0}^{(1)}}+\mathbf1_{F_{x_2}^{(1)}}\); subtracting its
\(E_1\)-row gives the alternating identity.  Assume \eqref{eq:supp-6-15} for \(m-1\).
The two arms and center in the top two-level window are respectively the
canonical \((2m-2)\)-histories at shifts \(0,2,\) and \(1\) along the same
geodesic.  They are again shortest histories, so the induction hypothesis
applies to all three. Record their coefficients as polynomials:

\[
 u_{2m-2}(z)=1+z^{2m-2},
 \qquad
 v_{2m-2}(z)=\sum_{i=0}^{2m-2}(-z)^i.
\]

The transfer \eqref{eq:supp-6-10} adds the two arms and twice the center, hence multiplies
\(v_{2m-2}\) by \((1+z)^2\); the inflated center correction shifts
\(u_{2m-2}\) by \(z\).  Therefore

\[
 u_{2m}=(1+z)^2v_{2m-2}-zu_{2m-2}=1+z^{2m},
\]

and

\[
 v_{2m}=u_{2m}-zv_{2m-2}=\sum_{i=0}^{2m}(-z)^i.
\]

This proves \eqref{eq:supp-6-15} by induction from \eqref{eq:supp-6-13}.

\subsubsection{A normalized endpoint Gram}

We now divide by the nested class sizes so that each common endpoint is
counted once. Define

\begin{equation}
\label{eq:supp-6-16}
N_m=\bigl(I\circ(E_F^{(m)})^2\bigr)^\dagger.
\end{equation}

On a vertex of \(F_x^{(m)}\), the diagonal value of \(N_m\) is
\(1/f_x^{(m)}\).  Whenever a line history \(h\) has a root footprint that is
a path, write \(\partial h\) for the unordered set of the two endpoints of
that path.  If \(\delta=2m\), put

\begin{equation}
\label{eq:supp-6-17}
K_\delta=U_{2m}N_mU_{2m}^{\mathsf T}.
\end{equation}

For selected shortest-path histories \(h,h'\), equation \eqref{eq:supp-6-15} gives

\begin{equation}
\label{eq:supp-6-18}
{K_\delta(h,h')=|\partial h\cap\partial h'|.}
\end{equation}

Indeed, a common endpoint \(x\) contributes \(f_x^{(m)}\cdot(1/f_x^{(m)})=1\), and distinct nested blocks are disjoint.

If \(\delta=2m+1\ge3\), let \(B_{2m}\) be the unsigned incidence matrix from \(L^{2m}(G)\) to \(L^{2m+1}(G)\), and put

\begin{equation}
\label{eq:supp-6-19}
K_\delta
 =B_{2m}^{\mathsf T}V_{2m}N_mV_{2m}^{\mathsf T}B_{2m}.
\end{equation}

The two length-\(2m\) parent paths of a selected odd-length history start
one position apart. Their alternating coefficients cancel at every internal
vertex:

\begin{equation}
\label{eq:supp-6-20}
(1+z)\sum_{i=0}^{2m}(-z)^i=1+z^{2m+1}.
\end{equation}

Thus \eqref{eq:supp-6-18} holds for odd lengths as well. Coherence follows
by applying the incidence product to
\(V_{2m}N_mV_{2m}^{\mathsf T}\).

\subsubsection{Selecting shortest-path histories}

For a square matrix \(M\), write \(\Delta(M)=I\circ M\).  Let \(B_j\) be
unsigned incidence from \(L^j(G)\) to \(L^{j+1}(G)\), and set

\begin{equation}
\label{eq:supp-6-21}
C_\delta=B_0B_1\cdots B_{\delta-1}.
\end{equation}

\begin{lemma}[Distance matrices and history realization]
\label{lem:stable-distance-transport}
For every positive integer $j$, the matrix
\begin{equation}
 D_j=[(I+A_G)^j>0]-[(I+A_G)^{j-1}>0]
 \label{eq:distance-layer}
\end{equation}
has value one exactly on vertex pairs at distance $j$. It is coherent and
is transported by every adjacency-preserving weak isomorphism. Every
shortest path of length $j$ supports a genuine vertex of $L^j(G)$ whose
root footprint is exactly that path.
\end{lemma}

\begin{proof}
The positive support of $(I+A_G)^j$ records distance at most $j$, because
identity steps pad any shorter walk. Subtraction therefore gives exact
distance. Matrix powers and their value selectors are coherent and
transported. A shortest path is $P_{j+1}$, and
$L^j(P_{j+1})\cong P_1$. Its unique final vertex gives the claimed history.
\end{proof}

Let $R$ be any coherent zero--one relation supported at a single positive
distance $\delta$, and let $\overline R=[R+R^{\mathsf T}>0]$ be its
symmetric union. Define

\begin{equation}
\label{eq:supp-6-22}
{
 Z_R^{\rm path}
 =\frac12\Delta(C_\delta^{\mathsf T}\overline R C_\delta).
 }
\end{equation}

Here \(C_\delta\) abbreviates the incidence chain, so the middle matrix in
\eqref{eq:supp-6-22} is the iterated Gram construction from \(G\) to \(L^\delta(G)\).

\begin{lemma}[Shortest-path selection]
\label{lem:shortest-path-selector}

The matrix in \eqref{eq:supp-6-22} is the zero--one diagonal selector of those
\(h\in L^\delta(G)\) whose root footprint is a shortest path with unordered
endpoint pair in \(\overline R\).  It is coherent and is transported by the
stable-prefix map \(\phi_\delta\).
\end{lemma}

\begin{proof}

Let \(\sigma(h)\subseteq E(G)\) be the set of root edges in the recursive
line history \(h\).  Adjacent level-\(s\) histories \(a,b\) satisfy

\begin{equation}
\label{eq:supp-6-23}
|\sigma(a)\setminus\sigma(b)|\le1,\qquad
 |\sigma(b)\setminus\sigma(a)|\le1.
\end{equation}

For \(s=1\) this is immediate.  If at the next level
\(a=\{c,d\}\) and \(b=\{c,e\}\), then
\(\sigma(a)\setminus\sigma(b)\subseteq\sigma(d)\setminus\sigma(c)\);
the other inclusion is symmetric.  This proves \eqref{eq:supp-6-23} by induction.
Applying it once more to the two parents of \(h\) shows that
\(\sigma(h)\) is connected and \(|\sigma(h)|\le\delta\).

If the ancestry of \(h\) contains \(x,y\) with
\((x,y)\in\overline R\), then \(d_G(x,y)=\delta\).  A connected footprint
with at most \(\delta\) edges containing such a pair must be exactly a
simple shortest \(x\)--\(y\) path.  Conversely, every shortest path has one
level-\(\delta\) history: recursively join its prefix and suffix histories.
It is unique because histories supported on that path form
\(L^\delta(P_{\delta+1})\cong P_1\).

For this unique history, the column of \(C_\delta\) has endpoint weights
one (the interior weights are binomial coefficients).  Its only support
pairs at distance \(\delta\) are the two ordered endpoint pairs.  Hence

\begin{equation}
\label{eq:supp-6-24}
(C_\delta^{\mathsf T}\overline R C_\delta)_{hh}
 =\begin{cases}2,&h\text{ is selected},\\0,&\text{otherwise}.\end{cases}
\end{equation}

This proves the selector formula. Equation~\eqref{eq:stable-ancestry-naturality}
shows that \(C_\delta^{\mathsf T}\overline R C_\delta\) belongs to
\(\mathcal A(L^\delta(G))\) and is preserved by \(\phi_\delta\).
The same is true after diagonal extraction and multiplication by \(1/2\).
\end{proof}

\subsubsection{Grouping histories by their endpoints}

\begin{theorem}[Endpoint classes at every distance]
\label{thm:typed-endpoint-cover}

For every such relation $R$ at distance $\delta\geq1$,

\begin{equation}
\label{eq:supp-6-25}
{
 E_R^{\rm end}
 =
 \begin{cases}
 Z_R^{\rm path}IZ_R^{\rm path},&\delta=1,\\
 Z_R^{\rm path}[K_\delta=2]Z_R^{\rm path},&\delta\ge2,
 \end{cases}
 }
\end{equation}

is a restricted coherent equivalence relation whose classes are exactly the
shortest \(\delta\)-edge histories with one fixed unordered endpoint pair in
\(\overline R\).  Every unordered pair in \(\overline R\) indexes a
nonempty class.
\end{theorem}

\begin{proof}

By Lemma~\ref{lem:shortest-path-selector}, every selected history has exactly
two endpoints.  For \(\delta\ge2\), equation
\eqref{eq:supp-6-18} says that \(K_\delta(h,h')\) is their intersection cardinality; hence
the selected value two is equivalent to equality of the unordered endpoint
sets.  For \(\delta=1\), a selected line vertex is the unique history of its
root edge, so the restricted identity gives the same conclusion.
Lemma~\ref{lem:stable-distance-transport} supplies a shortest history for
every pair in \(R\), proving nonemptiness as well as the asserted classes
and transitivity.
The matrices \(P_m\), \(H_m\), \(N_m\), and \(Z_R^{\rm path}\) are obtained
by coherent operations. Equations~\eqref{eq:supp-6-6}, \eqref{eq:supp-6-14},
and \eqref{eq:supp-6-19}, together with
Theorem~\ref{thm:stable-prefix-naturality}, show that the compatible weak
isomorphisms preserve every step of the construction.
\end{proof}

\subsection{Two coherent copies in four line steps}
\label{app:tag-complete}

The tuple construction needs several distinguishable copies of each vertex
class. We show how four line transformations produce two nonempty, disjoint
copies, labeled by a bit \(0\) or \(1\). These labels are called
\emph{tags}. Relations between the original classes are copied at the same
time. Repeating the construction \(k\) times gives \(2^k\) tags after
\(4k\) line transformations.

\subsubsection{Internal and boundary edges}

Let \(Q\) be a connected simple graph with \(\delta(Q)\ge5\), and let

\begin{equation}
E=\bigcup_{C\in\mathcal C}C\times C
\label{eq:tag-domain}
\end{equation}

be a coherent restricted parabolic on \(D=\bigcup\mathcal C\) with
\(E\in\mathcal A(Q)\), and let \(B\) be the unsigned incidence matrix from
\(Q\) to \(L(Q)\). Put

\[
 \Delta(M)=I\circ M.
\]

\begin{equation}
\label{eq:supp-7-2}
K=B^{\mathsf T}EB.
\end{equation}

By \eqref{eq:compiler-gram}, \(K\) belongs to \(\mathcal A(L(Q))\).

For a line vertex \(e=xy\), its diagonal value is

\begin{equation}
K(e,e)=E(x,x)+E(y,y)+2E(x,y).
\label{eq:tag-diagonal-value}
\end{equation}

Thus the four possibilities are

\begin{center}
\begin{tabular}{@{}lr@{}}
\toprule
endpoints of \(e\) & diagonal value \\
\midrule
both in one \(E\)-class & 4 \\
both in \(D\), in different classes & 2 \\
exactly one in \(D\) & 1 \\
neither in \(D\) & 0 \\
\bottomrule
\end{tabular}
\end{center}

Let \(Z_a=[\Delta(K)=a]\). Direct endpoint counting gives

\begin{equation}
\frac14Z_4KZ_4
 =\bigcup_C E(Q[C])^2
\label{eq:tag-internal-split}
\end{equation}

and

\begin{equation}
Z_1KZ_1
 =\bigcup_C \partial_D(C)^2,
\label{eq:tag-boundary-split}
\end{equation}

where \(\partial_D(C)\) is the set of \(Q\)-edges with exactly one endpoint in \(D\), that endpoint belonging to \(C\).

These formulas suggest using internal edges for one copy of \(C\) and
edges leaving \(D\) for the other. Either set, however, can be empty. If
\(E=J\), then \(Z_1=0\); if \(E=I\), then \(Z_4=0\). We therefore
first replace each class by a set in \(L^3(Q)\) that has both kinds of edge.

\subsubsection{Ensuring both edge types after three transformations}

Keep the graph \(Q\) with \(\delta(Q)\ge5\).
On \(L^2(Q)\), let \(W_v\) be the Kneser center block indexed
by \(v\in V(Q)\).  Let

\begin{equation}
\label{eq:supp-7-6}
\mathbf W\in\{0,1\}^{V(Q)\times V(L^2(Q))},\qquad
 \mathbf W(v,w)=\mathbf1[w\in W_v],
\end{equation}

and put

\begin{equation}
\label{eq:supp-7-7}
E_2=\mathbf W^{\mathsf T}\mathbf W,\qquad
 H_2=(I\circ E_2^2)^\dagger .
\end{equation}

Thus \(H_2(w,w)=|W_v|^{-1}\) for \(w\in W_v\).

\begin{lemma}[Normalized Kneser block inflation]
\label{lem:tag-kneser-inflation}

For \(M\in\mathcal A(Q)\), the matrix

\begin{equation}
\iota_2(M)=\mathbf W^{\mathsf T}M\mathbf W
 \in\operatorname{Mat}_{V(L^2(Q))}(\mathbb R)
\label{eq:tag-kneser-inflation}
\end{equation}

belongs to \(\mathcal A(L^2(Q))\) and is constant with value \(M(u,v)\) on
\(W_u\times W_v\).  For every \(M,N\in\mathcal A(Q)\), it satisfies

\begin{equation}
\begin{aligned}
 \iota_2(M\circ N)&=\iota_2(M)\circ\iota_2(N),\\
 \iota_2(M^{\mathsf T})&=\iota_2(M)^{\mathsf T},\\
 \iota_2(MN)&=\iota_2(M)H_2\iota_2(N).
\end{aligned}
\label{eq:tag-normalized-products}
\end{equation}

The matrix is constructed by applying the normalized inflation rules
\eqref{eq:compiler-inflation} to a finite expression for \(M\).

If \(B_2\in\{0,1\}^{V(L^2(Q))\times V(L^3(Q))}\) is unsigned incidence, put

\[
 K_H=B_2^{\mathsf T}E_2B_2,\qquad
 Z_H=[\Delta(K_H)=4].
\]

The support of \(Z_H\) is the disjoint union of
\(H_v=E(L^2(Q)[W_v])\): a line vertex has diagonal value four exactly when
both its parents lie in the same \(W_v\).  Then

\begin{equation}
\widehat M_H
 =\frac14 Z_HB_2^{\mathsf T}\iota_2(M)B_2Z_H
 \in\operatorname{Mat}_{V(L^3(Q))}(\mathbb R)
\label{eq:tag-three-line-lift}
\end{equation}

is coherent and has value \(M(u,v)\) on \(H_u\times H_v\).  In particular,
\(\widehat I_H=\bigcup_vH_v^2=:E_H\).
Both \eqref{eq:tag-kneser-inflation} and
\eqref{eq:tag-three-line-lift} are preserved by the compatible weak
isomorphisms of Theorem~\ref{thm:stable-prefix-naturality}.
\end{lemma}

\begin{proof}
The Kneser quotient of Appendix~\ref{app:kneser-complete} gives
\(\iota_2(I)=E_2\), \(\iota_2(J)=J\), and
\(\iota_2(A_Q)=R_Q\), which records root adjacency between classes. The first two
identities in \eqref{eq:tag-normalized-products} are entrywise.  For the third,
\(\mathbf WH_2\mathbf W^{\mathsf T}=I_{V(Q)}\); hence it follows by direct
multiplication. Since \(\mathcal A(Q)\) is the coherent closure of
\(I,J,A_Q\), structural induction using
\eqref{eq:tag-normalized-products} proves coherent membership of
\eqref{eq:tag-kneser-inflation}.  Every vertex of \(H_u\) has exactly two
parents in \(W_u\), so the middle Gram in
\eqref{eq:tag-three-line-lift} has value \(4M(u,v)\) on
\(H_u\times H_v\).  This proves the value formula and coherent membership.
The root-adjacency relation, \(E_2,H_2,Z_H\), and both incidence products
are preserved by the compatible weak isomorphisms, by
\eqref{eq:stable-forward-naturality}.
\end{proof}

The sets \(H_v\) are pairwise disjoint and their union \(H\) is a proper
restricted domain in \(L^3(Q)\).  Let \(E\) be as in
\eqref{eq:tag-domain}.  By
Lemma~\ref{lem:tag-kneser-inflation}, its three-line block lift is

\begin{equation}
\label{eq:supp-7-11}
\widehat E_H
 =\bigcup_{C\in\mathcal C}K_C^2,
 \qquad
 K_C=\bigcup_{v\in C}H_v.
\end{equation}

Explicitly,

\begin{equation}
\label{eq:supp-7-12}
\widehat E_H
 =\frac14Z_HB_2^{\mathsf T}\iota_2(E)B_2Z_H.
\end{equation}

This is \eqref{eq:tag-three-line-lift} with \(M=E\).

For every \(M\in\mathcal A(Q)\) supported on the domain of \(E\) and
constant on its class rectangles, the same lift satisfies

\begin{equation}
\widehat M_H[K_C,K_{C'}]=m_{C,C'}J.
\label{eq:tag-block-values}
\end{equation}

\begin{lemma}[The padding has both kinds of edge]
\label{lem:tag-padding-edges}

For every nonempty \(C\in\mathcal C\):

\begin{enumerate}
\def\labelenumi{\arabic{enumi}.}
\tightlist
\item
  \(L^3(Q)[K_C]\) has an edge; and
\item
  an edge of \(L^3(Q)\) has exactly one endpoint in the full padded domain \(\widehat D=\bigcup_CK_C\), with that endpoint in \(K_C\).
\end{enumerate}
\end{lemma}

\begin{proof}
Choose \(v\in C\). Take four distinct root edges \(a,b,c,d\) incident with \(v\). In \(L^2(Q)\), put

\[
 p=\{a,b\},\qquad q=\{a,c\},\qquad r=\{a,d\}.
\]

Then \(\eta_0=\{p,q\}\) and \(\eta_1=\{p,r\}\) lie in \(H_v\), and they are adjacent in \(L^3(Q)\) because they share the \(L^2(Q)\)-vertex \(p\). This proves the first assertion.

For the second, write \(a=vv_1\), take distinct \(b,c\ne a\) at \(v\), and choose a root edge \(d_1\ne a\) at \(v_1\). Put

\[
 p=\{a,b\},\qquad q=\{a,c\},\qquad r_1=\{a,d_1\}.
\]

The history \(\eta=\{p,q\}\) lies in \(H_v\). The history \(\zeta=\{p,r_1\}\) is adjacent to \(\eta\), but its two wedge parents have different root centers \(v\) and \(v_1\). Hence \(\zeta\) lies outside the universal domain \(H\), and therefore outside \(\widehat D\), regardless of which vertices belong to the original domain \(D\). The edge \(\eta\zeta\) is the required boundary edge.
\end{proof}

The first construction needs four edges at \(v\); the second needs three
at \(v\) and two at \(v_1\). Minimum degree five guarantees these choices
and the Kneser classes used to define the sets \(H_v\).

\subsubsection{The binary copying construction}

Let \(B_3\) be the unsigned incidence matrix from \(L^3(Q)\) to \(L^4(Q)\), and put

\begin{equation}
\label{eq:supp-7-14}
K_E=B_3^{\mathsf T}\widehat E_HB_3,
 \qquad
 Z_4=[\Delta(K_E)=4],
 \qquad
 Z_1=[\Delta(K_E)=1].
\end{equation}

The incidence identity \eqref{eq:compiler-gram} and diagonal selection show
that all three matrices belong to \(\mathcal A(L^4(Q))\).

For each old class \(C\), define two sets of \(L^4(Q)\)-vertices:

\begin{equation}
\label{eq:supp-7-15}
\begin{aligned}
 T_C^0
 &=E(L^3(Q)[K_C]),\\
 T_C^1
 &=\{xy\in E(L^3(Q)):
       |\{x,y\}\cap\widehat D|=1,
       \text{ and the inside endpoint lies in }K_C\}.
\end{aligned}
\end{equation}

By \eqref{eq:tag-diagonal-value}, \(Z_4\) and \(Z_1\) are exactly the
diagonal selectors of the two
respective unions. Lemma~\ref{lem:tag-padding-edges} says that every \(T_C^i\) is nonempty. They are
pairwise disjoint because a line vertex has one unambiguous endpoint status
and, in the boundary case, one unique inside endpoint.

\begin{theorem}[Four-step tag doubling]
\label{thm:tag-doubling}

The matrix

\begin{equation}
{
 E_{\rm tag}
 =\frac14Z_4K_EZ_4+Z_1K_EZ_1
 }
\label{eq:tag-parabolic-formula}
\end{equation}

is the coherent restricted parabolic

\begin{equation}
E_{\rm tag}
 =\bigcup_{C\in\mathcal C}
   \bigl((T_C^0)^2\cup(T_C^1)^2\bigr).
\label{eq:tag-parabolic-classes}
\end{equation}

Thus its classes are indexed by

\begin{equation}
\label{eq:supp-7-18}
(C,i)\in\mathcal C\times\{0,1\}.
\end{equation}
\end{theorem}

\begin{proof}
An internal tag vertex has two endpoints in one \(K_C\); a boundary tag
vertex has one endpoint in one \(K_C\) and one endpoint outside
\(\widehat D\). For two internal vertices, the Gram \(K_E\) is four if their
classes agree and zero otherwise. For two boundary vertices it is one if
their inside-endpoint classes agree and zero otherwise. This gives
\eqref{eq:tag-parabolic-formula}--\eqref{eq:tag-parabolic-classes}.
Coherent membership follows from forward Gram, diagonal value
selection, restriction, scaling, and addition on disjoint supports.
\end{proof}

\begin{theorem}[Simultaneous lift of block matrices]
\label{thm:tag-matrix-lift}

For \(M\) as in \eqref{eq:tag-block-values}, put

\begin{equation}
K_M=B_3^{\mathsf T}\widehat M_HB_3
\label{eq:tag-forward-block-gram}
\end{equation}

and define

\begin{equation}
{
\begin{aligned}
 \mathcal T(M)={}&
 \frac14 Z_4K_MZ_4
 +\frac12 Z_4K_MZ_1\\
 &+\frac12 Z_1K_MZ_4
 +Z_1K_MZ_1.
\end{aligned}
}
\label{eq:tag-simultaneous-lift}
\end{equation}

All matrices in \eqref{eq:tag-simultaneous-lift} belong to
\(\mathcal A(L^4(Q))\).

Then, for all tags \(i,j\in\{0,1\}\),

\begin{equation}
\label{eq:supp-7-21}
\mathcal T(M)[T_C^i,T_{C'}^j]
 =m_{C,C'}J.
\end{equation}
\end{theorem}

\begin{proof}
A tag-\(i\) line vertex has \(2-i\) endpoints in the padded domain, all in
its one class \(K_C\). Since \(\widehat M_H\) vanishes whenever an endpoint
lies outside that domain, \eqref{eq:tag-forward-block-gram} has the constant
value

\begin{equation}
\label{eq:supp-7-22}
(2-i)(2-j)m_{C,C'}
\end{equation}

on \(T_C^i\times T_{C'}^j\). The four coefficients in
\eqref{eq:tag-simultaneous-lift} are the reciprocals of these factors.
\end{proof}

The diagonal selectors \(Z_4\) and \(Z_1\) distinguish the two tags.
Equation~\eqref{eq:tag-simultaneous-lift} preserves each original matrix
entry between copies with either equal or different tags.

Line transformation preserves the minimum-degree-five hypothesis, so this
binary construction can be repeated as coordinates are added. Each use lifts
all required matrices together. Appendix~\ref{app:tuple-compiler-complete}
applies it to the identity partition of the whole current graph, which keeps
previously aligned relations consistent even when their domains overlap.

\subsection{One enumerating tuple suffices}
\label{app:tuple-compiler-complete}

We construct a domain representing a subset of vertex tuples, including
one prescribed tuple. The endpoint and copying constructions allow us to
add one coordinate at a time. All coordinates refer to the same copy of the
root graph, and one weak isomorphism transports the resulting matrices.
When the prescribed tuple lists every root vertex, these matrices determine
a graph isomorphism. We therefore need not represent every possible tuple.

Throughout, \(D_E=(I\circ E^2)^\dagger\) and \(\iota_E\) have the meanings
fixed in Appendix~\ref{app:foundations}; every quotient multiplication uses
the normalized identity \eqref{eq:supp-1-F-1}. Each reciprocal \(D_E\),
including \(D_F,D_A,D_B\) below, is constructed by
\eqref{eq:compiler-reciprocal}, and each inflation \(\iota_E\) by
\eqref{eq:compiler-inflation}.

\subsubsection{Representing odd histories at an even depth}

Let \(A\) be a finite connected graph with minimum degree at least five,
and put \(T=L^3(A)\). Let

\begin{equation}
\label{eq:supp-8-5}
E_S=\bigcup_{h\in E(A)}S_h^2,
 \qquad
 E_H=\bigcup_{t\in V(A)}H_t^2
\end{equation}

be the edge-indexed Kneser and vertex-indexed internal-history parabolics.
In the matrix notation above,
\[
 E_S=\operatorname{ev}\!\left(
 \mathsf{Inf}_{E_S}(I_{L(A)})\right)
 \colon L(A)\longrightarrow L^3(A)
\]
is the identity output of the two-line Kneser certificate over \(L(A)\).
For the other parabolic, let \(E_2\) be the two-line Kneser parabolic over
\(A\), and put
\[
 K_H=\operatorname{ev}\!\left(
 \mathsf{Gram}_2\bigl(\mathsf{Inf}_{E_2}(I_A)\bigr)\right),\qquad
 Z_H=[\Delta(K_H)=4],\qquad
 E_H=\frac14Z_HK_HZ_H.
\]
This is the supported three-line identity lift of
\eqref{eq:tag-three-line-lift}; its inflation goes from \(A\) to \(L^2(A)\)
and its Gram goes from \(L^2(A)\) to \(L^3(A)\). Thus both parabolics in
\eqref{eq:supp-8-5} are obtained by the previously established incidence
and inflation operations. Their classes intersect in

\begin{equation}
\label{eq:supp-8-6}
|S_h\cap H_t|
 =\mathbf1[t\in h]\binom{d_A(t)-1}{2}.
\end{equation}

Put

\begin{equation}
\label{eq:supp-8-7}
C_{SH}=I\circ(E_SE_H),
 \qquad
 I_{SH}=E_SC_{SH}^\dagger E_H.
\end{equation}

Equation~\eqref{eq:compiler-reciprocal} constructs the diagonal
\(C_{SH}^\dagger\) within the same stable algebra. Multiplication by
\(E_S\) and \(E_H\) makes the result constant on each \(S_h\times H_t\).

The middle reciprocal cancels the varying value in \eqref{eq:supp-8-6}, so

\begin{equation}
\label{eq:supp-8-8}
I_{SH}[S_h,H_t]=\mathbf1[t\in h]J.
\end{equation}

The selector above satisfies \(Z_H=I\circ E_H\).  Put
\(Z_\circ=I-Z_H\), and

\begin{equation}
\label{eq:supp-8-9}
S_h^\circ=S_h\setminus\operatorname{dom}(E_H).
\end{equation}

If \(h=uv\), then

\begin{equation}
\label{eq:supp-8-10}
|S_h^\circ|=(d_A(u)-1)(d_A(v)-1)>0,
\end{equation}

and \(T[S_h^\circ]\) is the rectangular rook graph

\begin{equation}
\label{eq:supp-8-11}
K_{d_A(u)-1}\mathbin\square K_{d_A(v)-1},
\end{equation}

of degree \(d_A(u)+d_A(v)-4\). Thus its internal-edge set is nonempty. The restricted cross matrix

\begin{equation}
\label{eq:supp-8-12}
I_{\circ H}=Z_\circ I_{SH}
\end{equation}

still has the block values in \eqref{eq:supp-8-8}, and its row and column
domains are now disjoint.

For \(V\in\mathcal A(A)\), let \(\widehat V_H\) be its normalized three-line
block lift to the \(H_t\)-classes. Appendix~\ref{app:tag-complete} constructs
this lift by applying \(\mathsf{Inf}_{E_2}\), then \(\mathsf{Gram}_2\),
and restricting to the required support. Put

\begin{equation}
\label{eq:supp-8-13}
{
 \mathcal R_\circ(V)=I_{\circ H}D_{E_H}\widehat V_H.
 }
\end{equation}

For \(h=uv\),

\begin{equation}
\label{eq:supp-8-14}
\mathcal R_\circ(V)[S_h^\circ,H_t]
 =(V(u,t)+V(v,t))J
 =(B_A^{\mathsf T}V)(h,t)J.
\end{equation}

The factor \(D_{E_H}\) cancels \(|H_u|\) and \(|H_v|\) separately; no equality of those sizes is used.

\subsubsection{One internal lift and canonical containment}

Apply one further line transformation and define

\begin{equation}
\label{eq:supp-8-15}
I_S(h)=E(T[S_h^\circ]),
 \qquad
 I_H(t)=E(T[H_t]).
\end{equation}

We can construct the corresponding parabolics by the same matrix operations.
Put \(P_S^\circ=Z_\circ E_SZ_\circ\), \(P_H=E_H\), and, for
\(P\in\{P_S^\circ,P_H\}\), define
\begin{equation}
\label{eq:supp-8-15a}
K_P=B_T^{\mathsf T}PB_T
     =\operatorname{ev}(\mathsf{Gram}_3(P)),\qquad
 Z_P=[\Delta(K_P)=4],\qquad
 E_{I(P)}=\frac14 Z_PK_PZ_P.
\end{equation}
The internal-edge calculation \eqref{eq:tag-internal-split} of
Appendix~\ref{app:tag-complete} gives
\(E_{I(P_S^\circ)}=E_{I_S}\) and \(E_{I(P_H)}=E_{I_H}\), at \(L^4(A)\).
Set \(Z_{I_S}=I\circ E_{I_S}\) and \(Z_{I_H}=I\circ E_{I_H}\).
Both parabolics therefore belong to the stable algebra of \(L^4(A)\).
The incidence Gram takes matrices from \(L^3(A)\) to \(L^4(A)\);
selection, restriction, and scaling take place within the latter algebra.
Applying the same operation to \(\mathcal R_\circ(V)\) gives
\begin{equation}
\label{eq:supp-8-16}
{\mathcal R^+(V)
 =\frac14 Z_{I_S}B_T^{\mathsf T}\mathcal R_\circ(V)B_TZ_{I_H}
 =\frac14Z_{I_S}\operatorname{ev}
   (\mathsf{Gram}_3(\mathcal R_\circ(V)))Z_{I_H}.}
\end{equation}
This matrix retains the block values in \eqref{eq:supp-8-14}. The factor
four comes from the two parents of each selected line vertex, so it does
not depend on the class sizes.

Let \(W_t^{[1]}\subseteq V(L^2(A))\) denote the Kneser center class over
\(t\in V(A)\), and let \(W_s^{[2]}\subseteq V(L^4(A))\) denote the center
class in the next two-line Kneser window over \(s\in V(L^2(A))\).  Let
\(E_F^{[2]}\) be the canonical two-successive-Kneser parabolic on \(L^4(A)\),
with classes

\begin{equation}
\label{eq:supp-8-17}
F_t^{[2]}=\bigcup_{s\in W_t^{[1]}}W_s^{[2]}.
\end{equation}

The endpoint recurrence constructs this parabolic by two successive
inflations. Choose a finite expression \(u_{E_F^{[1]}}\) with value
\(E_F^{[1]}\).  Then
\(E_F^{[1]}=\operatorname{ev}(\mathsf{Inf}_{E_1}(I_A))\) from \(A\) to
\(L^2(A)\), followed by
\(E_F^{[2]}=\operatorname{ev}(
\mathsf{Inf}_{E_2}(u_{E_F^{[1]}}))\) from \(L^2(A)\) to \(L^4(A)\).

The required containment is

\begin{equation}
\label{eq:supp-8-18}
{I_H(t)\subseteq F_t^{[2]}}
\end{equation}

for every \(t\): two adjacent internal \(W_t^{[1]}\)-edges share a center
\(s\in W_t^{[1]}\), so their four-line history lies in \(W_s^{[2]}\).
Different indices remain disjoint. Hence

\begin{equation}
\label{eq:supp-8-19}
{
 J_{I_H,F}=E_{I_H}D_{E_{I_H}}E_F^{[2]}
 }
\end{equation}

is complete from \(I_H(t)\) to \(F_t^{[2]}\), even though \(|I_H(t)|\)
varies.

For a coherent relation supported at odd distance $\delta=2r+1$, take
$A=L^{2r}(G)$. Let $Z_R$ be its diagonal shortest-history selector on $L(A)$ and put
\begin{equation}
 Z_{R,\circ}=Z_\circ\bigl(I\circ\iota_{E_S}(Z_R)\bigr)Z_\circ,
 \qquad
 Q_R^{\rm odd}=Z_{I_S}
 \bigl[I\circ(B_T^{\mathsf T}Z_{R,\circ}B_T)=2\bigr]Z_{I_S}.
 \label{eq:odd-selected-domain}
\end{equation}
An internal edge of $S_h^\circ$ has both parents selected exactly when $h$
is selected. Hence this is precisely the required diagonal domain. Each
selected $S_h^\circ$ contains an internal edge by \eqref{eq:supp-8-11}, so
no represented endpoint pair is lost.

The resulting endpoint row is

\begin{equation}
\label{eq:supp-8-20}
{
 R_{\delta}^{\rm can}
 =Q_R^{\rm odd}\mathcal R^+(V)D_{E_{I_H}}E_F^{[2]}.
 }
\end{equation}

Here \(\delta=2r+1\ge3\) and \(V=V_{2r}\) is the alternating-boundary
matrix of \eqref{eq:supp-6-14} in Appendix~\ref{app:endpoint-complete}.  For
\(\delta=1\), set \(F_x^{(0)}=\{x\}\), use \(V=I\), and omit the empty
recurrence.  In either case a
selected odd history has value one on its two endpoint blocks and zero on
all other root blocks.

The nested block \(F_x^{(r)}\) inflates under \eqref{eq:supp-8-17} to \(F_x^{(r+2)}\) by
definition. Thus odd- and even-distance endpoint rows refer to the same
root classes at an even line depth. Further pairs of line transformations
preserve the selected domain and its endpoint row under normalized inflation.

\subsubsection{A partial product at one distance}

Let \(W\) be the current connected graph, with \(\delta(W)\geq5\).
Suppose its stable algebra contains two parabolics with disjoint domains,
\[
 E_A=\bigcup_{a\in U}A_a^2,\qquad
 E_B=\bigcup_{b\in V}B_b^2.
\]
Fix one pair \((a_*,b_*)\in U\times V\) that we want to represent.
Choose \(p\in A_{a_*}\), \(q\in B_{b_*}\), and let
\(\delta=d_W(p,q)>0\). Write \(Z_A=I\circ E_A\) and
\(Z_B=I\circ E_B\). The coherent relation
\begin{equation}
 S=Z_A D_\delta Z_B
 \label{eq:partial-distance-relation}
\end{equation}
is supported at distance \(\delta\), lies in the ordered cross domain,
and contains \((p,q)\). It need not be a single stable color relation.

Apply Theorem~\ref{thm:typed-endpoint-cover} to \(S\cup S^{\mathsf T}\).
For odd distance, use the preceding odd-to-even construction. At one finite
even depth we obtain a coherent diagonal domain \(Q\), a root-indexed
parabolic \(E_F=\bigcup_{x\in V(W)}F_x^2\), and a coherent matrix \(R\)
with $R=QR$ whose selected rows satisfy
\begin{equation}
 R(h,\cdot)=\one_{F_x}+\one_{F_y},
 \qquad (x,y)\in S.
 \label{eq:partial-endpoint-row}
\end{equation}
Every pair in \(S\) has at least one selected history. The disjoint domains
distinguish the coordinate in \(A\) from the coordinate in \(B\), even
though an endpoint history is unordered.
Carry all matrices retained from \(W\) through the same normalized
inflation \(\iota_F\); write hats for their images and put
\(D_F=(I\circ E_F^2)^\dagger\).

Define
\begin{align}
 E_P&=Q\bigl[R D_F(\widehat E_A+\widehat E_B)D_FR^{\mathsf T}=2\bigr]Q,
 \label{eq:partial-product}\\
 J_A&=R D_F\widehat E_A,\qquad
 J_B=R D_F\widehat E_B.
 \label{eq:partial-incidences}
\end{align}
For selected histories \(h,h'\), normalization gives
\[
 \bigl(R D_F(\widehat E_A+\widehat E_B)D_FR^{\mathsf T}\bigr)(h,h')
 =\one[a(h)=a(h')]+\one[b(h)=b(h')].
\]
Thus \(E_P\) is a parabolic with a nonempty class \(P_{ab}\) for precisely
those class pairs \((a,b)\) met by \(S\). In particular,
\(P_{a_*b_*}\ne\varnothing\). The two matrices in
\eqref{eq:partial-incidences} are complete incidences to the inflated
classes \(\widehat A_a=\bigcup_{x\in A_a}F_x\) and
\(\widehat B_b=\bigcup_{y\in B_b}F_y\), respectively. The factor \(D_F\)
assigns unit total mass to each endpoint block before spreading it over its
entire class. No uniform class-size assumption is used.

The construction represents the class pairs reached at the chosen distance,
including \((a_*,b_*)\). No endpoint construction at another distance is
needed.

\subsubsection{One root copy for all coordinates}

Fix a connected root graph \(X\) with \(\delta(X)\geq5\), and fix a
finite source tuple \(\mathbf x=(x_1,\ldots,x_a)\). At stage \(k\leq a\)
we retain the following matrices in the stable algebra of one iterated line
graph:
\begin{enumerate}
 \item a tuple parabolic \(E_A=\bigcup_{\mathbf u\in U_k}A_{\mathbf u}^2\),
 where \(U_k\subseteq V(X)^k\) contains \((x_1,\ldots,x_k)\);
 \item a root parabolic \(E_B=\bigcup_{v\in V(X)}B_v^2\), with domain
 disjoint from the tuple domain;
 \item complete coordinate incidences
 \(J_i[A_{\mathbf u},B_v]=\one[u_i=v]J\), for \(1\leq i\leq k\);
 \item the root matrix lifts
 \(\widehat M[B_u,B_v]=M(u,v)J\), for \(M=I,A_X\).
\end{enumerate}
Every coordinate is related to the same root copy \(B\).

For the base case, apply the binary copying construction of
Appendix~\ref{app:tag-complete} directly to $X$ with its identity parabolic.
At depth four, use one copy for $A_v$, the other for $B_v$, the cross-copy
lift of $I$ for $J_1$, and the within-root-copy lifts of $I,A_X$.
This represents every one-coordinate tuple, including \(x_1\).

For the induction step, apply \eqref{eq:partial-product} to the current
tuple domain and the common root domain. Choose the distance between one representative
of $(x_1,\ldots,x_k)$ and one representative of $x_{k+1}$, and use
$S$ from \eqref{eq:partial-distance-relation}.
The partial product contains the desired extended tuple.
At its endpoint depth, let \(\widetilde J_i\) denote the common inflation
of the old coordinate incidence and let
\(D_A=(I\circ\widehat E_A^2)^\dagger\). Set
\begin{equation}
 K_i=J_A D_A\widetilde J_i\quad(1\leq i\leq k),
 \qquad K_{k+1}=J_B.
 \label{eq:partial-coordinate-successor}
\end{equation}
On \(P_{\mathbf u,v}\times\widehat B_w\), the first product has value
\(\one[u_i=w]\): summing over \(\widehat A_{\mathbf u}\) is canceled
by its reciprocal size. The last incidence has value \(\one[v=w]\).

The new tuple domain need not yet be disjoint from the inflated root domain.
Apply the binary copying operation to the \emph{whole current graph}, using
its identity parabolic. If \(\Lambda_{ij}\), \(i,j\in\{0,1\}\), denotes
the jointly normalized lift to these two copies, retain
\begin{equation}
 \begin{aligned}
 E_A^{\rm new}&=\Lambda_{00}(E_P),&
 E_B^{\rm new}&=\Lambda_{11}(\widehat E_B),\\
 J_i^{\rm new}&=\Lambda_{01}(K_i),&
 \widehat M^{\rm new}&=\Lambda_{11}(\widetilde M)
 \quad(M=I,A_X).
 \end{aligned}
 \label{eq:partial-binary-copy}
\end{equation}
Here \(\widetilde M\) is the common inflation of the retained root matrix
lift. All these matrices pass through one copying operation, so their class
indices stay aligned. The two domains are disjoint and the original matrix
entries are unchanged. This proves the induction step. Repeated root coordinates
are allowed: the tuple and root domains remain disjoint even when
their root labels coincide.

\begin{theorem}[A finite coordinate construction for one source tuple]
\label{thm:finite-tuple-frame}
For every connected \(X\) with \(\delta(X)\geq5\) and every nonempty
finite tuple \(\mathbf x\) of its vertices, the preceding finite
construction produces the stated partial tuple parabolic, common root copy,
coordinate incidences, and equality and adjacency lifts. Its tuple domain
contains a class representing \(\mathbf x\).
\end{theorem}

\begin{proof}
The base case and the induction step preserve all four conditions. There are
exactly \(a-1\) induction steps. Each chooses a positive distance \(d\) in the
current connected graph. The endpoint construction followed by binary copying
uses \(d+4\) line steps for even \(d\), and \(d+7\) for odd \(d\).
Thus the construction ends at finite depth.
\end{proof}

\subsubsection{Joint transport of the finite construction}

\begin{lemma}[Joint transport of the partial coordinate construction]
\label{lem:finite-top-frame}
Let \(X,Y\) be connected with minimum degree at least five and agree
under \(3\)-WL at every line depth. The construction for a prescribed
source tuple can be performed jointly at one finite common depth \(r\),
with every matrix transported to the corresponding matrix on \(Y\).
\end{lemma}

\begin{proof}
Equivalence at every line depth gives an adjacency-preserving weak
isomorphism between the stable pair algebras at each depth.
Theorem~\ref{thm:stable-prefix-naturality} makes their restrictions
compatible through each finite prefix. Apply these maps in the order of
the construction. Coherent operations are transported within a
level; Equation~\eqref{eq:stable-forward-naturality} transports incidence
products between levels; and normalized Kneser inflation transports earlier
matrices to the common even depth of the endpoint relations. The odd-to-even construction and the binary copying
operation use these same operations, so all their outputs are transported
jointly.

At each induction step, use on $Y$ the same distance $\delta$ and the
transported tuple and root domain selectors in
\eqref{eq:partial-distance-relation}. The resulting relation is coherent
and supported at distance $\delta$ between the corresponding domains.
The endpoint calculation and
\eqref{eq:partial-product} therefore produce a partial product on \(Y\),
with the same projection and coordinate identities. Its tuple labels need
not match those of \(X\), nor need every possible tuple be represented.
Only the nonempty classes in the resulting domain are needed.

The selected representatives determine only an integer distance. The
construction uses the entire typed relation at that distance and adds no
predicate selecting a named vertex. Equation~\eqref{eq:distance-layer} gives a shared
finite matrix expression for it. All remaining normalizers and selectors
are explicit coherent expressions, so every level change in the finite
construction commutes with the compatible incidence and inflation maps.
\end{proof}

\subsubsection{Coordinate relations and direct extraction}

\begin{lemma}[Joint coordinate relations]
\label{lem:coordinates-main}
Let $X,Y$ be connected with minimum degree at least five and agree under
$3$-WL at every line depth. For a prescribed tuple $\mathbf x\in V(X)^a$,
$a\geq1$, there are a finite common depth $r$, a set $U\subseteq V(X)^a$
containing $\mathbf x$, and pairwise disjoint nonempty sets
$P_{\mathbf u}\subseteq V(L^r(X))$, one for each $\mathbf u\in U$.
Let $Z$ be the diagonal
indicator of their union. The stable algebra contains $Z$ and matrices
$C_{ij}(I),C_{ij}(A_X)$, for $1\leq i,j\leq a$, satisfying
\begin{equation}
 C_{ij}(M)(p,q)=M(u_i,v_j)
 \quad\text{if }p\in P_{\mathbf u},\ q\in P_{\mathbf v}.
 \label{eq:coordinate-value}
\end{equation}
Under the adjacency-preserving weak isomorphism at depth $r$, the images satisfy
the same coordinate identities for a partial tuple construction on $Y$.
\end{lemma}

\begin{proof}
Use the partial tuple construction of Theorem~\ref{thm:finite-tuple-frame}
and its joint transport from Lemma~\ref{lem:finite-top-frame}.
At the final depth, write \(E_P\) for the partial tuple parabolic,
\(Z=I\circ E_P\), and \(D_B=(I\circ E_B^2)^\dagger\). Define
\begin{equation}
 C_{ij}(M)=J_iD_B\widehat M D_BJ_j^{\mathsf T},\qquad M=I,A_X.
 \label{eq:partial-cylinders}
\end{equation}
On \(P_{\mathbf u}\times P_{\mathbf v}\), this has value
\(M(u_i,v_j)\). Each of the two root-class sums is canceled by its
normalizer. Lemma~\ref{lem:finite-top-frame} transports all these matrices
jointly, giving the same identities on $Y$.
\end{proof}

For an enumeration $\mathbf x=(x_1,\ldots,x_n)$ of $V(X)$, apply
Lemma~\ref{lem:coordinates-main} and define
\begin{equation}
 F_X=Z\circ
 \mathop{\bigcirc}_{i<j}\bigl(J-C_{ij}(I)\bigr)
 \circ\mathop{\bigcirc}_{\substack{i<j\\x_i\sim_X x_j}}C_{ij}(A_X)
 \circ\mathop{\bigcirc}_{\substack{i<j\\x_i\not\sim_X x_j}}
       \bigl(J-C_{ij}(A_X)\bigr).
 \label{eq:enumeration-selector}
\end{equation}
Here $\bigcirc$ denotes entrywise product. Within the tuple domain, this
diagonal matrix selects tuples with distinct entries and exactly the
adjacencies of the fixed source enumeration.

\begin{lemma}[Direct extraction of an isomorphism]
\label{lem:direct-isomorphism}
Let \(X,Y\) have the same positive order \(n\). Suppose one weak
isomorphism transports a partial \(n\)-coordinate construction whose
source domain contains an enumeration of \(V(X)\). Then \(X\cong Y\).
\end{lemma}

\begin{proof}
Let \(\mathbf x\) be that enumeration, and form \(F_X\) by
\eqref{eq:enumeration-selector}. All factors belong to the final stable
algebra. For every \(p\in P_{\mathbf x}\), the coordinate identities give
\(F_X(p,p)=1\), so \(F_X\ne0\).
Apply the weak isomorphism to this single expression, keeping the source
edge and nonedge index sets fixed. Its image \(F_Y\) is nonzero, diagonal,
and supported on the target tuple domain. Choose a nonzero diagonal entry,
and let \(\mathbf y\) label its class. Every factor is zero or one, so
\[
 y_i\ne y_j\quad(i<j),\qquad
 x_i\sim_X x_j\ \Longleftrightarrow\ y_i\sim_Y y_j\quad(i<j).
\]
The \(n\) distinct target coordinates exhaust \(V(Y)\). Therefore
\(x_i\mapsto y_i\) is a graph isomorphism.
\end{proof}

\begin{theorem}[High-degree graph identification]
\label{thm:high-degree-identification}
Let \(X,Y\) be connected graphs of minimum degree at least five. If
\(L^r(X)\equivthreewl L^r(Y)\) for every \(r\geq0\), then \(X\cong Y\).
Consequently, every non-isomorphic such pair separates at a finite line depth.
\end{theorem}

\begin{proof}
Root equivalence gives equal orders. Apply the finite coordinate
construction to an enumeration of \(V(X)\), with joint transport supplied by
Lemma~\ref{lem:finite-top-frame}. Lemma~\ref{lem:direct-isomorphism} gives
the required vertex bijection. The finite-depth conclusion is the
contrapositive.
\end{proof}

\subsection{Connected completeness of iterated line refinement}
\label{app:connected-tower-complete}

We extend the high-degree identification theorem from
Appendix~\ref{app:tuple-compiler-complete} to all finite connected simple
graphs. Paths, cycles, and the claw are identified at depth zero. Every
other connected graph eventually has minimum degree at least five, where
the preceding theorem applies.

\subsubsection{Statement}

\begin{theorem}[Connected all-depth identification]
\label{thm:connected-tower-appendix}

Let \(G,H\) be finite connected simple graphs. Suppose

\begin{equation}
\label{eq:supp-9-1}
L^r(G)\equivthreewl L^r(H)
 \qquad\text{for every }r\ge0.
\end{equation}

Then

\begin{equation}
\label{eq:supp-9-2}
{G\cong H.}
\end{equation}

Equivalently, every pair of non-isomorphic connected graphs is separated by
stable pair refinement at some finite line depth. The proof gives no useful
uniform bound on that depth.
\end{theorem}

\subsubsection{The elementary nonprolific cases}

A connected graph is called prolific when it is not a path, a cycle, or the claw \(K_{1,3}\). First suppose one of \(G,H\), say \(G\), is nonprolific.

Already the \(r=0\) instance of \eqref{eq:supp-9-1} preserves the vertex number and degree
multiset. This follows at the first diagonal refinement: the diagonal color
of a vertex records its adjacency row sum, and the stable graph signature
records the multiplicity of every such color.

\begin{itemize}
\tightlist
\item
  If \(G=P_n\), its degree multiset is \((0)\) for \(n=1\), \((1,1)\) for \(n=2\), and two ones with \(n-2\) twos for \(n\ge3\). A connected graph with that degree multiset is the same path.
\item
  If \(G=C_n\), every vertex has degree two. A finite connected 2-regular graph is the same cycle.
\item
  If \(G=K_{1,3}\), its degree multiset is \((3,1,1,1)\), which identifies the claw among connected graphs.
\end{itemize}

Thus \(H\cong G\) in every nonprolific case. In particular, the Whitney pair \(K_3,K_{1,3}\) is not a counterexample: it collides after one line transformation, but it is already separated at level zero by order and degree.

It remains to consider two prolific graphs.

\subsubsection{Reaching minimum degree five in both graphs}

Hartke and Higgins prove that for every connected prolific graph \(X\) there is an index \(c(X)\) such that

\begin{equation}
\label{eq:supp-9-3}
\delta(L^{k+1}(X))=2\delta(L^k(X))-2
 \qquad(k\ge c(X)),
\end{equation}

with \(\delta(L^{c(X)}(X))\ge3\)
\citep{hartke2003minimum}.  We use this published growth
theorem without reproving it.

Writing \(a_k=\delta(L^k(X))-2\), equation \eqref{eq:supp-9-3} gives

\begin{equation}
\label{eq:supp-9-4}
a_{k+1}=2a_k,
\end{equation}

so the minimum degree tends to infinity. Choose one common \(s\) large enough that

\begin{equation}
\label{eq:supp-9-5}
X:=L^s(G),\qquad Y:=L^s(H),
 \qquad
 \delta(X),\delta(Y)\ge5.
\end{equation}

Both \(X\) and \(Y\) remain connected and simple. Equation \eqref{eq:supp-9-1} shifts to

\begin{equation}
\label{eq:supp-9-6}
L^t(X)\equivthreewl L^t(Y)
 \qquad(t\ge0).
\end{equation}

\subsubsection{One finite coordinate construction identifies the shifted graphs}
The depth-zero instance of \eqref{eq:supp-9-6} gives \(N=|V(X)|=|V(Y)|\). Apply
Theorem~\ref{thm:high-degree-identification} to the all-depth equivalence
\eqref{eq:supp-9-6}. It follows that
\begin{equation}
\label{eq:supp-9-8}
X\cong Y.
\end{equation}
Lemma~\ref{lem:direct-isomorphism} obtains the isomorphism from one
enumeration of \(V(X)\).

\subsubsection{Whitney descent through the finite prefix}

Whitney's line-graph isomorphism theorem says that connected simple graphs
with isomorphic line graphs are isomorphic, with the unique nonisomorphic pair
\(K_3,K_{1,3}\) \citep{whitney1932congruent}.

Starting from \eqref{eq:supp-9-8}, descend one line level at a time. Suppose at some \(1\le j\le s\) that

\begin{equation}
\label{eq:supp-9-9}
L^j(G)\cong L^j(H).
\end{equation}

Whitney gives

\begin{equation}
\label{eq:supp-9-10}
L^{j-1}(G)\cong L^{j-1}(H)
\end{equation}

unless the two roots in \eqref{eq:supp-9-10} are \(K_3\) and \(K_{1,3}\) in some order. But in that exceptional case their common line graph is \(K_3\), and every subsequent line graph remains \(K_3\). It would follow that \(X=L^s(G)\cong K_3\), contradicting \(\delta(X)\ge5\).

The exception is therefore impossible at every descent step. Induction from \(j=s\) to \(j=0\) proves \eqref{eq:supp-9-2}.

The coordinate construction uses compatible weak isomorphisms obtained
from one final depth, as established in
Lemma~\ref{lem:finite-top-frame}. We next treat disconnected graphs.

\subsection{Arbitrary graphs and sufficiency of the first and last depths}
\label{app:all-graphs-complete}

For disconnected graphs, line transformation deletes isolated vertices
and maps both triangle and claw components to triangles. We first identify
the component counts needed for one-step backward transfer. We then prove
Theorem~\ref{thm:endpoint-sufficiency} and extend graph identification to arbitrary finite
simple graphs.

All graphs below are finite, undirected, and simple. The empty graph on zero
vertices is allowed. The notation \(X\equivthreewl Y\) means equivalence under
the paper's stable joint ordered-pair refinement defined in
Section~\ref{sec:definition}.

\subsubsection{Main statements}

For a graph \(G\), write

\[
 i(G)=\#\{\text{components of }G\text{ isomorphic to }K_1\},
\]

\[
 \kappa(G)=\#\{\text{components of }G\text{ isomorphic to }K_{1,3}\},
\]
\[
 t(G)=\#\{\text{components of }G\text{ isomorphic to }K_3\}.
\]
For $m\geq1$, also write
\[
 p_m(G)=\#\{\text{components of }G\text{ isomorphic to }P_m\}.
\]

\begin{theorem}[Exact all-graph one-step criterion]
\label{thm:all-graph-one-step-appendix}
\label{thm:all-graph-one-step}

Let \(G,H\) be arbitrary finite simple graphs and suppose

\begin{equation}
\label{eq:supp-10-1}
L(G)\equivthreewl L(H).
\end{equation}

Then the following are equivalent:

\begin{enumerate}
\def\labelenumi{\arabic{enumi}.}
\tightlist
\item
  \(G\equivthreewl H\);
\item
  \(i(G)=i(H)\) and \(\kappa(G)=\kappa(H)\);
\item
  \(i(G)=i(H)\) and \(t(G)=t(H)\);
\item
  the root degree multisets agree: \(\operatorname{Deg}(G)=\operatorname{Deg}(H)\).
\end{enumerate}

Thus one line step loses exactly two pieces of root information at the $3$-WL level:

\begin{itemize}
\tightlist
\item
  isolated root vertices, which disappear; and
\item
  for each line component \(K_3\), whether its connected root was \(K_3\) or \(K_{1,3}\).
\end{itemize}

The equivalence classes of all other connected root components under
$3$-WL are determined by their line graphs.
\end{theorem}

\begin{theorem}[All-simple-graph completeness]
\label{thm:all-graph-tower-appendix}

Let \(G,H\) be arbitrary finite simple graphs. If

\begin{equation}
\label{eq:supp-10-2}
L^r(G)\equivthreewl L^r(H)
 \qquad\text{for every }r\geq 0,
\end{equation}

then

\begin{equation}
\label{eq:supp-10-3}
{G\cong H.}
\end{equation}

Isolated vertices, triangle components, and claw components are all allowed.
At depth zero, \eqref{eq:supp-10-2} determines the multiplicity of each
nonprolific component. We match the remaining components using their
$3$-WL signatures at successive line depths.
\end{theorem}

\subsubsection{Matching connected components by stable pair refinement}

Equivalent graphs have equally many connected components, which can be
paired so that corresponding components are themselves equivalent.

\begin{lemma}[Component matching {\citep{yang2026implicit}}]
\label{lem:component-parabolic-matching}
\label{lem:componentwise-congruence}
For finite graphs \(X,Y\), \(X\equivthreewl Y\) if and only if there is a
bijection \(\beta:\operatorname{Comp}(X)\to\operatorname{Comp}(Y)\) with
\(X[C]\equivthreewl Y[\beta(C)]\) for every \(C\in\operatorname{Comp}(X)\).
Components include isolated vertices, and two empty graphs have the empty
bijection.
\end{lemma}

\subsubsection{Proof of the exact one-step theorem}

Every connected component of \(L(G)\) comes from exactly one connected
component of \(G\) that contains an edge; isolated root vertices contribute
nothing. Apply Lemma~\ref{lem:component-parabolic-matching} to \eqref{eq:supp-10-1}, obtaining
a componentwise pairing of \(L(G)\) and \(L(H)\).

Consider one paired line-component pair

\begin{equation}
\label{eq:supp-10-16}
L(C)\equivthreewl L(D),
\end{equation}

where \(C,D\) are connected root components with at least one edge.

If one line component is \(K_3\), the other is isomorphic to \(K_3\):
$3$-WL equivalence preserves its order three and degree multiset
\((2,2,2)\). Whitney's theorem then gives

\begin{equation}
\label{eq:supp-10-17}
C,D\in\{K_3,K_{1,3}\}.
\end{equation}

If the paired line components are not \(K_3\), neither connected root is a member of the Whitney pair. They are therefore Whitney-general, and Theorem~\ref{thm:backward} applies directly to \eqref{eq:supp-10-16}:

\begin{equation}
\label{eq:supp-10-18}
C\equivthreewl D.
\end{equation}

Appendix~\ref{app:backward-complete} states the cited backward-transfer
theorem and treats the Whitney exception.

Consequently, all nonexceptional nonisolated root components pair $3$-WL equivalently, while

\begin{equation}
\label{eq:supp-10-19}
t(G)+\kappa(G)=t(H)+\kappa(H).
\end{equation}

If \(i(G)=i(H)\) and \(\kappa(G)=\kappa(H)\), equation \eqref{eq:supp-10-19} also gives \(t(G)=t(H)\). Re-pair the line-\(K_3\) components so that triangle roots meet triangle roots and claw roots meet claw roots, and pair the isolated vertices. Lemma~\ref{lem:componentwise-congruence} now proves \(G\equivthreewl H\). The same argument works starting from equality of \(i\) and \(t\).

To obtain the degree-multiset formulation, subtract the common degree
histograms of the paired nonexceptional components. The remaining counts are

\begin{equation}
\label{eq:supp-10-20}
\begin{array}{c|cccc}
 &d=0&d=1&d=2&d=3\\ \hline
G&i(G)&3\kappa(G)&3t(G)&\kappa(G),
\end{array}
\end{equation}

with zero entries at all other degrees. In view of \eqref{eq:supp-10-19}, equality of these residual histograms is equivalent to equality of \(i\) and \(\kappa\), and also to equality of \(i\) and \(t\). This proves all reverse implications. The forward implication from root $3$-WL equivalence to equal degree multisets is immediate from the first diagonal refinement. Theorem~\ref{thm:all-graph-one-step-appendix} follows. \(\square\)

\subsubsection{Recovering intermediate signatures from the first and last}

Stable pair refinement determines the path and claw component counts needed
to recover the intermediate signatures.

\begin{lemma}[Path and claw multiplicities]
\label{lem:loss-multiplicities}
If $X\equivthreewl Y$, then
\[
  p_m(X)=p_m(Y)\quad(m\geq1),
  \qquad
  \kappa(X)=\kappa(Y).
\]
\end{lemma}

\begin{proof}
Lemma~\ref{lem:component-parabolic-matching} bijects the connected components
of $X,Y$ so that every matched pair is $3$-WL equivalent.  Such a pair
has the same order and degree multiset.  Among connected graphs, these data
identify every path: $P_1$ is the one-vertex degree-zero graph, $P_2$ has two
vertices of degree one, and for $m\geq3$ the multiset with two degrees one and
$m-2$ degrees two forces a connected graph to be $P_m$.  They likewise
identify the claw by its degree multiset $(3,1,1,1)$.  The component bijection
therefore restricts to bijections of the $P_m$ components for every $m$ and of
the claw components, including all repeated copies.
\end{proof}

\begin{lemma}[Path extinction identity]
\label{lem:path-extinction}
For every finite simple graph $X$ and $q\geq0$,
\[
  i(L^q(X))=p_{q+1}(X).
\]
\end{lemma}

\begin{proof}
For a connected graph $C$ and $k\geq1$,
$L(C)\cong P_k$ if and only if $C\cong P_{k+1}$.  The forward implication is
elementary: a vertex of degree at least three would create a triangle in the
line graph, while a cycle in $C$ would create a cycle in $L(C)$.  Thus $C$ is
connected with maximum degree at most two and is not a cycle, so it is a path;
its number of edges fixes its order.  The reverse implication is
$L(P_{k+1})\cong P_k$.  Iterating gives
$L^q(C)\cong K_1$ if and only if $C\cong P_{q+1}$.

Line iteration acts componentwise on components containing an edge, and an
iterate of such a connected component remains connected until it becomes
empty.  Thus each isolated vertex of $L^q(X)$ comes from exactly one root
$P_{q+1}$ component, and every such component contributes one isolate.
\end{proof}

\begin{proof}[Proof of Theorem~\ref{thm:endpoint-sufficiency}]
Equality of $\T_{\le r}$ implies equality of the root and final
signatures. Root equivalence, together with
Lemma~\ref{lem:loss-multiplicities}, implies equality of $\Loss_r$.
It remains to recover $\T_{\le r}$ from equality of $\Loss_r$ and
of $\T_r$.

Descend from $n=r-1$ to $n=0$. Suppose
$\T_{n+1}(G)=\T_{n+1}(H)$. For $n\geq1$, both $L^n(G)$ and
$L^n(H)$ are claw-free, and Lemma~\ref{lem:path-extinction} gives
$i(L^n(G))=p_{n+1}(G)=p_{n+1}(H)=i(L^n(H))$.
At $n=0$, $\Loss_r$ gives equality of both the isolate and claw counts.
Theorem~\ref{thm:all-graph-one-step-appendix} therefore yields
$\T_n(G)=\T_n(H)$ at every step. This proves all three equivalences.
\end{proof}

\subsubsection{Proof of the all-simple-graph completeness theorem}

We prove Theorem~\ref{thm:all-graph-tower-appendix} by matching components
consistently across all line depths.

\subsubsection{Remove the nonprolific components at depth zero}

A connected graph is prolific when it is not a path, a cycle, or the claw
\(K_{1,3}\). Apply Lemma~\ref{lem:component-parabolic-matching} to the
\(r=0\) instance of \eqref{eq:supp-10-2}. A connected graph $3$-WL equivalent to
a nonprolific graph is isomorphic to it:

\begin{itemize}
\tightlist
\item
  order and degree multiset identify every path among connected graphs;
\item
  a connected 2-regular graph of a fixed order is that cycle; and
\item
  the degree multiset \((3,1,1,1)\) identifies the claw.
\end{itemize}

This includes \(K_1,K_2\) as paths and \(K_3\) as a cycle.  The same argument
shows symmetrically that a prolific component cannot be paired with a
nonprolific one. Hence the nonprolific components of \(G,H\) already have the
same isomorphism multiset. Write the remaining prolific components as

\begin{equation}
\label{eq:supp-10-24}
C_1,\ldots,C_p
 \qquad\text{and}\qquad
 D_1,\ldots,D_p.
\end{equation}

If \(p=0\), all matching statements below use the standard empty perfect matching and are vacuous.

\begin{lemma}[Prolificity is line-closed]
\label{lem:prolific-line-closed}
If \(X\) is connected and prolific, then \(L(X)\) is connected and prolific.
\end{lemma}

\begin{proof}
Since \(X\ne P_1\), it has an edge, so its line graph is connected.  It is
claw-free: among three neighbors of the
line vertex representing an edge \(uv\), two meet the same endpoint of
\(uv\) and hence are adjacent.  If \(L(X)\cong P_n\), then \(X\) has neither
a vertex of degree at least three (which would create a line-graph triangle)
nor a cycle (which would create a line-graph cycle).  Thus \(X\) is a path.
If \(L(X)\cong C_n\), then for \(n\geq4\), Whitney's theorem applied against
\(L(C_n)\cong C_n\) gives \(X\cong C_n\); for \(n=3\), the connected simple roots
are exactly \(K_3\) and \(K_{1,3}\).  Every alternative contradicts
prolificity.
\end{proof}

\subsubsection{Nested perfect matchings at the original depth}

For \(t\geq0\), let \(B_t\subseteq[p]\times[p]\) be the bipartite graph
defined by
\begin{equation}
\label{eq:supp-10-25}
i\,B_t\,j
 \quad\Longleftrightarrow\quad
 L^t(C_i)\equivthreewl L^t(D_j).
\end{equation}
Lemma~\ref{lem:prolific-line-closed} makes every graph in \eqref{eq:supp-10-25} connected and
prolific.  Conversely, nonprolific components remain nonprolific or vanish:
\(L(P_n)\cong P_{n-1}\) for \(n\geq2\) (while \(L(P_1)\) is empty),
\(L(C_n)\cong C_n\), and \(L(K_{1,3})\cong K_3\).  Line iteration is componentwise,
so the \(p\) descendants
\(L^t(C_i)\) and \(L^t(D_j)\) are precisely the prolific components at that
depth.  Apply
Lemma~\ref{lem:component-parabolic-matching} to \(L^t(G),L^t(H)\).
As above, order and degree multiset prevent an equivalent connected prolific
component from pairing with a nonprolific one.  Hence the component matching
restricts to a perfect matching of \(B_t\).

The graphs are nested:
\begin{equation}
\label{eq:supp-10-26}
B_{t+1}\subseteq B_t.
\end{equation}
Indeed, an edge of \(B_{t+1}\) gives equivalent line graphs of the connected
roots \(L^t(C_i),L^t(D_j)\).  Theorem~\ref{thm:backward} reflects this
equivalence unless the roots form the pair \(K_3,K_{1,3}\), which
prolificity excludes.  Since the decreasing sequence lies in the finite set
\([p]\times[p]\), it stabilizes; therefore
\(B_\infty=\bigcap_{t\geq0}B_t\) is one of the \(B_t\) and has a perfect
matching \(M\) (the empty matching when \(p=0\)).

For every \((i,j)\in M\), the connected graphs \(C_i,D_j\) are
$3$-WL equivalent at every line depth.  The connected completeness theorem
(Appendix~\ref{app:connected-tower-complete}) gives \(C_i\cong D_j\).
Together with the nonprolific components matched at depth zero, these
isomorphisms prove \(G\cong H\). \(\square\)

Thus all-depth equivalence determines the graph up to isomorphism, even
though an individual line transformation can lose component information.
Theorem~\ref{thm:endpoint-sufficiency} retains precisely the missing counts: either
$(\T_0,\T_r)$ or $(\Loss_r,\T_r)$ determines $\T_{\le r}$ for
$r\geq1$.

\subsection{Pairs indistinguishable up to any depth, and strictness}
\label{app:hard-prefix}

To prove Theorem~\ref{thm:hard-prefix}, we describe each vertex of $L^r(G)$
using at most $r+1$ root vertices, following the history description of
iterated line graphs \citep{knor1998histories}. The proof of
Lemma~\ref{lem:shortest-path-selector} shows that the root support of a
depth-$r$ history is connected, with at most $r$ edges and hence at most
$r+1$ vertices. The support does not uniquely
determine a line-graph vertex, so we also record the ordered ancestry.

An \emph{oriented history} records the ordered binary ancestry of a line
vertex down to vertices of $G$. At each internal node, forgetting the order
of the two children recovers the corresponding line vertex. Repeated
occurrences are retained. Replace the root-vertex labels by indices in
$[r+1]$. The resulting binary trees form a finite set of templates
$\mathcal T_r$ that depends only on $r$.

\begin{lemma}[Compact history interpretation]
\label{lem:compact-history}
Vertices of $L^r(G)$ admit codes $(\tau,\mathbf x)$ with
$\tau\in\mathcal T_r$ and $\mathbf x\in V(G)^{r+1}$.
Validity of a code, equality of the represented vertices, and their
adjacency are given by quantifier-free formulas on one or two coordinate
blocks. The valid codes map onto $V(L^r(G))$.
\end{lemma}

\begin{proof}
Label an oriented history using its at most $r+1$ root vertices and fill
unused coordinates by repeating a label. This gives a code for every line
vertex. The validity formula checks root adjacency at depth one and,
recursively, validity and adjacency of the two children. Equality allows
the two children to be swapped at each internal node. At positive depth,
two histories are adjacent exactly when they are distinct and share a
child. All these tests are finite Boolean combinations of root equalities
and edge predicates. Quotienting valid codes by represented equality
therefore gives exactly $L^r(G)$.
\end{proof}

Write $G\equiv_{\mathrm C^q}H$ for equivalence in $q$-variable counting
logic. At $q=3$ this is the $3$-WL relation used in this paper.
We use the generalized interpretation theorem for counting logic
\citep{otto1997bounded}. An interpretation using $m$ coordinates for each
output vertex pulls $q$-variable equivalence back to $mq$ variables,
provided its defining formulas fit this budget. The theorem allows a
quotient of the code domain, so the number of codes for each vertex need
not be constant.

\begin{lemma}[Finite template tags]
\label{lem:finite-template-tags}
Let $T$ be fixed and finite. Replace a structure $A$ by $T\times A$,
with unary tag predicates, equality of underlying elements, and each base
relation evaluated after dropping the tags. In particular, lifted graph
adjacency satisfies $E^*((t,x),(u,y))\Longleftrightarrow E(x,y)$ even when
$t\ne u$. This construction preserves $k$-variable counting equivalence.
\end{lemma}

\begin{proof}
Use the bijective \(k\)-pebble game, which characterizes \(k\)-variable
counting equivalence \citep{hella1996logical}. Whenever Duplicator's
strategy for the untagged structures answers with a bijection \(f\), she
answers with \(\mathrm{id}_T\times f\). Equality, tags and lifted relations of
pebbled elements depend only on their tags and underlying elements, so every
position remains a partial isomorphism.
\end{proof}

{\color{revcolor}
\paragraph{The variable budget.}
One variable over $L^r(G)$ becomes a block of $r+1$ variables over $G$,
so $q$ variables become $q(r+1)$. The rest of the interpretation needs no
further variables. The formulas for the validity of a code, for the
equality of the represented vertices and for their adjacency are
quantifier-free (Lemma~\ref{lem:compact-history}). They compare root
vertices within one or two blocks. The set $\mathcal T_r$ is finite, and
tagging vertices with a template preserves equivalence with the same number
of variables (Lemma~\ref{lem:finite-template-tags}). A vertex of $L^r(G)$
can have several codes, and their number differs between vertices. Counting
vertices of $L^r(G)$ therefore means counting classes of codes under the
equality formula. The generalized interpretation theorem covers
interpretations whose domain is a quotient by a definable equivalence,
within the same budget \citep{otto1997bounded}.
}

\begin{theorem}[Counting-logic pullback]
\label{thm:history-counting-pullback}
For finite simple graphs $G,H$, $r\geq0$, and $q\geq2$,
\begin{equation}
\label{eq:history-counting-pullback}
 G\equiv_{\mathrm C^{q(r+1)}}H
 \quad\Longrightarrow\quad
 L^r(G)\equiv_{\mathrm C^q}L^r(H).
\end{equation}
\end{theorem}

\begin{proof}
Apply Lemma~\ref{lem:finite-template-tags} with tags $\mathcal T_r$.
The code in Lemma~\ref{lem:compact-history} becomes an $(r+1)$-tuple
of tagged vertices whose coordinates have the same tag. Its domain formula
uses $r+1$ variables; equality and adjacency use at most $2(r+1)$.
The generalized interpretation theorem therefore applies within the
$q(r+1)$-variable budget and gives the conclusion whenever the interpreted
domains are nonempty. Existence of a valid code is itself expressible with
$r+1$ variables, so the two interpreted graphs are either both nonempty
or both empty. In the latter case they are isomorphic. This also covers
empty roots because $r+1\ge1$.
\end{proof}

\begin{proof}[Proof of Theorem~\ref{thm:hard-prefix}]
Fix $R$.  Choose a connected $3$-regular base of sufficiently large treewidth and
take the uncolored link/middle-vertex representatives
$Y(B),\widetilde Y(B)$ of the cited CFI construction.  The classical lower
bound supplies arbitrarily large counting widths \citep{cai1992cfi}, while
the uncolored representatives remain nonisomorphic and have the same exact
treewidth threshold
\citep{chen2025uncolored}.
Every middle vertex has three link neighbors, and every link vertex has two
middle neighbors and one cross-gadget neighbor, so these representatives
are $3$-regular; connectedness follows from connectedness of the base and minimum
base degree three.  This is the link/middle convention of the cited
uncolored construction, not the parity/wire convention used for the separate finite
certificate in Appendix~\ref{app:witness}.  Choose \(B\) so the resulting
pair is equivalent in $\mathrm C^s$ for some $s\geq3(R+1)$, and set
$G=Y(B)$ and $H=\widetilde Y(B)$.  For every $0\leq r\leq R$,
Theorem~\ref{thm:history-counting-pullback} with $q=3$ gives
\[
 L^r(G)\equivthreewl L^r(H),
\]
as required.

Their roots are connected and $3$-regular.  The line graph of a connected
graph with at least two edges is connected, and the line graph of a
$d$-regular graph is $(2d-2)$-regular. Thus every iterate remains connected
and regular of degree at least three.
\end{proof}

\begin{proof}[Proof of Theorem~\ref{thm:strict-hierarchy}]
First consider preservation. If $G,H$ are connected and are not paths,
their iterates remain nonempty and connected
(Lemma~\ref{lem:adapter-vanished-paths}). At every positive depth they are
also claw-free. For $r\geq1$, Theorem~\ref{thm:backward} therefore gives
\[
 S_{r+1}(G)=S_{r+1}(H)\quad\Longrightarrow\quad S_r(G)=S_r(H).
\]
The same implication holds at $r=0$ when the claw is excluded from the
root domain, removing the only exceptional pair.

To prove strictness at any prescribed $r\geq0$, choose nonisomorphic connected
$3$-regular graphs $G,H$ that agree through depth $r$
(Theorem~\ref{thm:hard-prefix}). By Theorem~\ref{thm:tower-rigidity}, they
have a first separating depth $t>r$. Set
$X=L^{t-r-1}(G)$ and $Y=L^{t-r-1}(H)$. Then
\[
 S_r(X)=S_r(Y),\qquad S_{r+1}(X)\ne S_{r+1}(Y),
\]
because these compare the original pair at depths $t-1$ and $t$.
Both shifted roots remain connected and regular of degree at least three,
so they lie in each of the asserted domains. Moreover,
$S_j(X)=S_j(Y)$ for every $0\leq j\leq r$, by the minimality of $t$.
They therefore also witness strictness of $S_{\leq r+1}$ over
$S_{\leq r}$ on all finite simple graphs, where refinement itself follows
directly by retaining the prefix.
\end{proof}

\section{GNN Adapter and Exact Execution}
\label{app:adapter-proof}

We prove that applying a $3$-WL-equivalent family to the original
graph and its final line graph gives exactly the cumulative distinguishing power of iterated
line-graph refinement. We then prove that compressed execution gives the
same output as dense execution for every choice of model parameters. The
first result concerns the whole family; an individual network may
distinguish fewer pairs.

\subsection{Root and final encoders on arbitrary graphs}

Let $\mathcal F=\{f_\theta:\theta\in\Theta\}$ be a nonempty family of
graph encoders, with a common output space. Its indistinguishability relation
is
\[
 G\equiv_{\mathcal F}H
 \quad\Longleftrightarrow\quad
 f_\theta(G)=f_\theta(H)\text{ for every }\theta\in\Theta.
\]
Assume that $\equiv_{\mathcal F}$ is exactly stable $3$-WL equivalence.
The family may contain networks of different widths and numbers of layers.
An individual network need not distinguish every pair separated by $3$-WL.
The empty graph is assigned a fixed embedding.

\begin{proposition}[Root and final augmentation]
\label{prop:adapter-general-family}
Fix $r\geq0$. On all finite simple graphs, the family
\[
 G\longmapsto\bigl(f_\theta(G),f_\theta(L^r(G))\bigr),
 \qquad\theta\in\Theta,
\]
has exactly the indistinguishability relation given by $S_{\leq r}$.
The same statement holds with independent parameters in the two branches.
\end{proposition}

\begin{proof}
Equality of the displayed pair for every $\theta$ holds exactly when
$G\equiv_{\mathcal F}H$ and $L^r(G)\equiv_{\mathcal F}L^r(H)$. By the encoder
assumption these are $S_0(G)=S_0(H)$ and $S_r(G)=S_r(H)$.
Theorem~\ref{thm:endpoint-sufficiency} identifies their conjunction with
equality of $S_{\leq r}$. The argument for independent parameters is the
same, since the parameter family is nonempty. At $r=0$ the two inputs
coincide, so a shared encoder need only be evaluated once.
\end{proof}

The original graph encoding preserves the component counts required by
Theorem~\ref{thm:endpoint-sufficiency}. Concatenating encodings of the
intermediate line graphs does not increase the family's distinguishing
power, although it may affect learning at a fixed width and number of
layers. The proof uses concatenation; averaging or gating the encodings
can discard information.

\subsection{One scalar suffices for connected roots}

For a connected graph, its vertex count can replace the original graph
encoding. This also covers paths and the triangle--claw pair.

\begin{lemma}[Connected graphs that disappear]
\label{lem:adapter-vanished-paths}
For a nonempty connected finite simple graph $G$ and $r\geq1$,
$L^r(G)$ is empty if and only if $G\cong P_j$ for some $1\leq j\leq r$.
\end{lemma}

\begin{proof}
Each line step deletes one vertex from a nontrivial path, and the line
graph of $P_1$ is empty. Conversely, a connected graph which is not a path
either contains a cycle or has a vertex of degree at least three. A cycle
persists as a subgraph after every line step. In the second case the three
incident edges form a triangle in the first line graph, which then
persists. Here an inclusion of root graphs induces an inclusion of their
line graphs. Thus a connected non-path graph never disappears.
\end{proof}

\begin{proposition}[Connected order and final signature]
\label{prop:adapter-connected-order}
For nonempty connected finite simple graphs $G,H$ and $r\geq0$,
\[
 S_{\leq r}(G)=S_{\leq r}(H)
 \quad\Longleftrightarrow\quad
 \bigl(|V(G)|,S_r(G)\bigr)=\bigl(|V(H)|,S_r(H)\bigr).
\]
\end{proposition}

\begin{proof}
The forward direction follows because $S_0$ preserves graph order.
The case $r=0$ is immediate. For the converse with $r\geq1$, suppose the
vertex counts and final signatures agree. Stable $3$-WL preserves the
number of vertices, so $L^r(G)$ and $L^r(H)$ are either both empty or both
nonempty.
In the empty case, Lemma~\ref{lem:adapter-vanished-paths} makes both roots
paths, and their common order makes them isomorphic.

Otherwise $L^j(G)$ and $L^j(H)$ are nonempty and connected for every
$0\leq j\leq r$. At every
positive depth they are line graphs and hence claw-free. Starting from
$L^r(G)\equivthreewl L^r(H)$, apply
Theorem~\ref{thm:backward} successively down to the roots. No positive-depth
step can encounter the exceptional pair $\{K_3,K_{1,3}\}$ because both
graphs there are claw-free. The root step either gives
$G\equivthreewl H$, or makes $G,H$ the Whitney pair. The latter is excluded
by the equal root orders, since those orders would be three and four.
Therefore $S_0(G)=S_0(H)$, and Theorem~\ref{thm:endpoint-sufficiency} gives the result.
\end{proof}

\begin{corollary}[Connected encoder augmentation]
\label{cor:adapter-connected-family}
Under the encoder-family assumption above, the family
\[
 G\longmapsto\bigl(f_\theta(L^r(G)),|V(G)|\bigr)
\]
has exactly the indistinguishability relation $S_{\leq r}$ on nonempty
connected finite simple graphs.
\end{corollary}

\begin{proof}
Equality for all parameters is equality of root order and of the final
stable signature. Apply Proposition~\ref{prop:adapter-connected-order}.
\end{proof}

\begin{corollary}[When the final encoder alone suffices]
\label{cor:adapter-pure-top}
On connected graphs that are neither paths nor claws, the family
$G\mapsto f_\theta(L^r(G))$ alone has exactly $S_{\leq r}$.
For a prescribed $r$, the same conclusion holds on the larger domain of
connected non-claw graphs whose $r$th line graph is nonempty.
\end{corollary}

\begin{proof}
Both final line graphs are nonempty. Apply backward transfer as above;
the excluded claw removes the only possible root exception. Theorem~\ref{thm:endpoint-sufficiency} completes the argument.
\end{proof}

The triangle may remain in these domains because its competing root, the
claw, is excluded. Excluding only $K_3$ and $K_{1,3}$ on all connected
graphs is insufficient: already at $r=2$, $P_1$ and $P_2$ have identical
empty final line graphs. Appending the original vertex count, as in
Corollary~\ref{cor:adapter-connected-family}, handles these cases. The count
must be represented exactly; a floating-point implementation must respect
its exact-integer range.

\subsection{Compressed execution of pair-based networks}
\label{app:compressed-execution}

Let $X=L^r(G)$ and $N=|V(X)|$. Dense pair features of width $d$ require
$N^2d$ scalars. When pairs share the same features at every layer,
compressed execution stores one feature vector per class.
Suppose the ordered pairs are partitioned into relations
$R_1,\ldots,R_q$ forming a coherent configuration whose indicator algebra
contains $I,A_X,J$. Stable pair colors and
the ordered-pair orbitals of an automorphism group both provide such
partitions. Write $B_c$ for the indicator matrix of $R_c$. A compressed
feature state stores $h_c\in\mathbb R^d$ and expands to the dense tensor
\[
 E(h)_{uv}=h_c\qquad\text{when }(u,v)\in R_c.
\]
For $(u,v)\in R_c$, the intersection numbers
\[
 p_{ab}^{c}=\#\{w:(u,w)\in R_a,\ (w,v)\in R_b\}
\]
do not depend on the representative $(u,v)$. Consequently
\[
 B_aB_b=\sum_c p_{ab}^{c}B_c,\qquad
 B_a\circ B_b=\mathbf1[a=b]B_a,
 \qquad B_c^{\mathsf T}=B_{c^*}.
\]
Here $c^*$ indexes the reversed relation
$R_{c^*}=\{(v,u):(u,v)\in R_c\}$.
Shared pointwise maps, channel mixing, transposition and Hadamard products
can therefore be computed from the class values. Channelwise matrix multiplication
and sum pooling are
\begin{equation}
 (h\star k)_c=\sum_{a,b}p_{ab}^{c}\,h_a\circ k_b,
 \qquad \operatorname{Pool}(h)=\sum_c |R_c|h_c.
 \label{eq:class-execution}
\end{equation}
Diagonal relations specify vertex classes. Each pair relation has a
fixed source class and target class, with a constant number of related
vertices in each row and column. These counts give matrix--vector
products and row and column sums; the diagonal classes give diagonal
insertion and extraction.
The trace readout uses only diagonal classes,
\[
 \operatorname{Tr}(h)=\sum_{c:\,R_c\subseteq\{(u,u):u\in V(X)\}}|R_c|h_c.
\]
These operations include every matrix operation used by PPGN++ and
G$^2$N$^2$. Class indices specify where values are stored and summed; the
network does not receive them as input features.

\begin{proposition}[Exact execution]
\label{prop:adapter-exact-execution}
Work in real arithmetic. Let a pair encoder be composed of the operations
above, with initialization
constant on each pair and vertex class. Replacing each operation by its
weighted compressed implementation gives the same expanded states and
graph output for every setting of the neural parameters.
In particular, a compressed layer $\widehat F_\theta$ and its dense version
$F_\theta$ satisfy
\begin{equation}
 E\bigl(\widehat F_\theta(h)\bigr)=F_\theta\bigl(E(h)\bigr)
 \quad\text{for every parameter choice }\theta.
 \label{eq:execution-equivalence}
\end{equation}
\end{proposition}

\begin{proof}
Initialization agrees by assumption. Each displayed identity shows that performing an operation on class
values and then expanding gives the same result as dense evaluation. Shared pointwise functions commute
because the expanded inputs are constant on each class. Induction over the
computation graph therefore proves equality of every intermediate state.
The weighted readout identities give the same graph output.
\end{proof}

A finer coherent configuration compatible with the initialization is also
valid. The same equations hold with more classes. Residual additions
and concatenations preserve the identity. The real
functions have equal derivatives wherever those derivatives exist, although
floating-point summation order can produce numerical differences.

For symmetry groups generated by commuting involutions, the implementation
computes the matrix products in \eqref{eq:class-execution} blockwise after a
real Fourier transform over the group, and returns to class values before
each nonlinear map. This changes how the same products are computed, not
Eq.~\eqref{eq:execution-equivalence}. The supplementary code provides
the implementations and tests comparing outputs and gradients with dense
evaluation. Appendix~\ref{app:backbone-implementations} gives the native ILG sine
factorization.

{\color{revcolor}
\paragraph{Use in the experiments.}
Only the depth-three neural evaluations use compressed execution. Depths zero to two store dense pair features. The exact WL
timing studies of Appendices~\ref{app:stable-cost}
and~\ref{app:depth-vs-dimension} use no compression. The depth-three costs
in Table~\ref{tab:neural-cost} are measured with compression. Each of the $39$ depth-three pairs is a
CFI pair. For each graph we take one automorphism for every independent
cycle of the base graph and verify that it preserves adjacency. These
automorphisms are commuting involutions, and the classes are the orbits of
ordered vertex pairs of $L^3(G)$ under the group they generate.

The line graphs at depth three have between $364$ and $109{,}156$ vertices
(median $11{,}824$). Compression reduces the number of stored pair states
by a factor between $6.4$ and $79$ (median $26$). Ten of the $39$ pairs have
at most $4{,}096$ line vertices and could be evaluated densely. The other
$29$ depend on compression. Preparing the classes takes a median of $13$
seconds per pair. A graph with a trivial automorphism group cannot be
compressed in this way, and it costs as much as dense evaluation.
}

\section{BREC Experiments and Exact Certificates}
\label{app:neural-protocol}

This appendix describes the models and neural evaluation. The reported
untrained results use ten seeds
through depth two and seed $100$ on the $39$ depth-three CFI pairs. PPGN++
and native ILG each separate $39/39$; G$^2$N$^2$ separates $24/39$, and
every pair passes its isomorphic control.

\subsection{Backbone implementations}
\label{app:backbone-implementations}

Our reference implementations follow the PPGN++ matrix layer of
\citet{puny2023polynomials} and the reduced G$^2$N$^2$ grammar of
\citet{piquenot2024grammatical}. The supplementary code checks the BREC dataset files by hash.

Let $\star$ denote channelwise matrix multiplication and $\odot$ entrywise
product. Square brackets denote feature concatenation. Neural maps share
parameters across the corresponding vertices or ordered pairs.

\paragraph{PPGN++.}
Following \citet{puny2023polynomials}, the pair-state update is
\begin{equation}
 Z'=\bar m_3\!\left[
       \bar m_1([Z,Z^{\mathsf T}])\star\bar m_2(Z),\ Z\right].
 \label{eq:ppgnpp}
\end{equation}
Each $\bar m_i$ has separate diagonal and off-diagonal MLPs. Initialization
uses $I,A,J-I-A$, with the redundant non-edge channel included explicitly.
The readout preserves pair multiplicities by separately summing diagonal
and off-diagonal features. We exclude the optional higher-degree polynomial
input features, which would change the expressivity comparison.

\paragraph{G$^2$N$^2$.}
The reduced matrix grammar of \citet{piquenot2024grammatical} maintains pair
memory $C$ and vertex memory $H$, with updates
\begin{align}
 C'&=m_M\!\left[C,\ L_1(C)\star L_2(C),\
             L_3(C)\odot L_4(C),\ \operatorname{Diag}(L_6(H))\right],\nonumber\\
 H'&=m_V\!\left[H,\ L_5(C)\star L_7(H)\right].
 \label{eq:g2n2}
\end{align}
Here $L_1,\ldots,L_7$ are learned linear maps on feature channels, distinct
from the line graph transformation $L$. The product in the vertex update
is channelwise matrix--vector multiplication. Both updates use the previous
$C,H$, including the vertex-state skip connection.
We initialize
$C=[I,A]$, $H=\one$, and preserve node, diagonal-pair and off-diagonal-pair
sums in the readout. Independent branch widths control the number of
matrix products.

\paragraph{Evaluation configuration.}
The reported models use five layers, width $16$, FP64 and
$\sin(5x)$ activations, with each backbone's $16$-output head and a readout of all layers.
PPGN++ and G$^2$N$^2$ use hidden LayerNorm, which normalizes each pair and
vertex feature vector over its channels.
Native ILG has no hidden normalization and uses parameter-free output
LayerNorm with $\epsilon=10^{-5}$. Pair dropout is absent. These models replace the published activations with sine.
As in BREC, each pair is evaluated with its own network. For a given seed,
the networks for successive pairs are drawn from one seeded random stream
with the default PyTorch parameter initialization.
Since layer normalization acts separately on each pair, vertex or
graph-output vector, it cannot separate inputs identified by stable $3$-WL, and the
exact counts in Table~\ref{tab:brec} remain upper bounds for these models.
We do not rely on the normalized variants attaining $3$-WL: the adapter
results assume a $3$-WL-equivalent family, and the experiments measure
separation directly. We exclude raw identifiers and positional encodings.

\paragraph{Native ILG$^r$-$3$-GNN.}
Let $J_k$ denote the graph encoder underlying ILG-$k$-GNN
\citep{yang2026implicit} on ordered $(k-1)$-tuples. ILG-$k$-GNN uses $J_k(L(G))$; at line depth $r$ we use
$J_k(L^r(G))$. Its input relations on $L^r(G)$ are computed from shared
endpoints of edges of $L^{r-1}(G)$. This
defines a model for each $k$; the adapter guarantee and the experiments
here concern $k=3$.

Write $a_{uv}$ for the atomic equality/adjacency/nonedge relation on the
graph being evaluated. With constant object inputs absorbed into the learned maps,
the pair recurrence has the form
\[
 z^{t+1}_{uv}=\phi_t\!\left(z^t_{uv},
    \sum_w\psi_t(z^t_{wv},z^t_{uw},a_{wu},a_{wv})\right).
\]
All replacement vertices participate jointly. On a line graph, these atomic
relations coincide with the equality, incidence and disjointness codes for edges
of ILG-$k$-GNN. They contain no endpoint identifiers or edge orientations.
For efficiency, the implementation splits the message map so that the sum
over replacement vertices becomes matrix products. With the sine
activation, the identity $\sin(a+b)=\sin a\cos b+\cos a\sin b$ turns each
message sum into two such products. These rewrites compute the same
function in real arithmetic; the supplementary code gives the details.

\subsection{Activation, precision and the root baseline}
\label{app:numerical-ablation}

The original BREC study reports $233$ separations for PPGN, compared with
$270$ for exact $3$-WL \citep{wang2024brec}. A finite network can fall short
of its family's expressivity because its parameters and numerical
implementation affect which distinctions are observed. We examined these
effects in a separate trained experiment on the original graphs.

We compared ReLU/FP32 with $\sin(5x)$/FP64 on all $400$ pairs using seeds
$100,200,\ldots,1000$. PPGN used the BREC implementation with five
width-$32$ blocks. PPGN++ and G$^2$N$^2$ used five layers, width $16$,
hidden LayerNorm and an all-layer readout. Within each model, the two
conditions used the same initialization seeds and training procedure.
We trained with Adam and the BREC cosine loss for at most $20$ epochs;
the supplementary code provides the full configurations.
The selected precision applied to the network, loss and evaluation
statistic. These trained controls are separate from the untrained results
in Table~\ref{tab:brec}. Following BREC \citep{wang2024brec}, we report
the best result over ten seeds. Table~\ref{tab:numerical-root-controls}
also shows the individual scores.

\begin{table}[ht]
\centering\small
\caption{Root-graph separations under two numerical configurations.
Each seed evaluates all $400$ pairs; \textbf{Best} is the highest
single-seed count. All isomorphic controls pass, and no pair outside the
exact $3$-WL separation set is counted.}
\label{tab:numerical-root-controls}
\setlength{\tabcolsep}{2pt}
\begin{tabular*}{\linewidth}{@{\extracolsep{\fill}}ll*{10}{r}r@{}}
\toprule
Model & Setting & \multicolumn{10}{c}{Seed} & \textbf{Best}\\
\cmidrule(lr){3-12}
 & & 100 & 200 & 300 & 400 & 500 & 600 & 700 & 800 & 900 & 1000 & \\
\midrule
PPGN & ReLU / FP32 & 230 & 234 & 233 & 229 & 232 & 231 & 232 & 233 & 229 & 229 & \textbf{234}\\
 & $\sin(5x)$ / FP64 & 265 & 265 & 267 & 266 & 266 & 265 & 266 & 266 & 266 & 265 & \textbf{267}\\
\addlinespace
PPGN++ & ReLU / FP32 & 202 & 206 & 206 & 202 & 205 & 204 & 204 & 204 & 203 & 205 & \textbf{206}\\
 & $\sin(5x)$ / FP64 & 270 & 270 & 270 & 270 & 270 & 270 & 270 & 270 & 270 & 270 & \textbf{270}\\
\addlinespace
G$^2$N$^2$ & ReLU / FP32 & 207 & 207 & 204 & 205 & 205 & 206 & 204 & 208 & 207 & 209 & \textbf{209}\\
 & $\sin(5x)$ / FP64 & 270 & 270 & 270 & 270 & 270 & 270 & 270 & 270 & 270 & 270 & \textbf{270}\\
\bottomrule
\end{tabular*}
\end{table}

The PPGN reproduction with ReLU/FP32 reaches $234$, close to the published
result of $233$. With $\sin(5x)$/FP64, its best single-seed score rises to
$267$, and the ten seeds collectively separate all $270$ theoretically
separable pairs. PPGN++ and G$^2$N$^2$ reach $270$ in every seed. The untrained root
controls in Table~\ref{tab:brec} also reach $270$ in every seed with these
numerical settings. Thus the line graph experiments start from models
that already attain the root $3$-WL count; the additional separations arise
after transformation.

Our PPGN runs use independent initialization seeds, do not
reproduce the official data-loading order, and retain the
upstream max-pooling routine. Its FP64 diagonal mask can admit diagonal
entries into the off-diagonal maximum; the effect of correcting this mask
on the reported decisions has not been tested. PPGN++ and G$^2$N$^2$ use
separate sum readouts. The supplementary code includes the ablation
harnesses.

\subsection{BREC graphs and evaluation pairs}

We preserve the official $400$ pair identities and their isomorphic controls.
Relabelings are copies of the same graph, not additional test pairs. The main study assigns each pair its first separating line depth.
Pair $380$ is the distance-regular pair evaluated at depth two.
Depth-three evaluation covers $320$--$353$ and $355$--$359$;
pair $354$ is assigned depth six and is excluded from these $39$ pairs.
These evaluations apply each model's $16$-output encoder only to
$L^3(G)$. The original graphs are connected and are neither paths nor
claws, so no original-graph encoding or vertex count is needed.

\subsection{BREC separation statistic}
\label{app:brec-statistic}

We use the reliable paired comparison of \citet{wang2024brec} as
implemented in their evaluation code. For the $32$ relabeled pairs with
output differences $D_i$, the statistic is
$\bar D^{\mathsf T}\widehat\Sigma^{+}\bar D$, where $\bar D$ and
$\widehat\Sigma$ are the sample mean and covariance of the $D_i$ and $+$
denotes the pseudoinverse. The $T^2$ statistic stated by
\citet{wang2024brec} has an additional factor $32$; we follow their
evaluation code. A pair counts as separated when its statistic exceeds the threshold
$72.34$ and differs from that of its own isomorphic control (absolute
tolerance $10^{-6}$, relative tolerance $10^{-5}$), and the control statistic stays below $72.34$.

\subsection{Checks on neural evaluation}

In exact arithmetic, relabeled copies of one graph have identical outputs.
At depth three, the largest distance of a copy's FP64 output from the mean
over copies of the same graph is $7.4\times10^{-6}$ for PPGN++ and
$3.2\times10^{-5}$ for native ILG, but $3.0$ for G$^2$N$^2$, whose outputs
have norm about $1.7$. In every G$^2$N$^2$ nonseparation, the spread is
larger than the distance between the mean outputs of its two graphs.
This also holds for three separations (pairs $340$, $349$ and $351$).
These results reflect
the numerical sensitivity of this untrained configuration on large
line graphs; the experiment does not determine whether the same weights would
separate these pairs in exact arithmetic.

Each model encodes the final line graph alone. The general adapter using
both original and final graph representations is not evaluated here.
Pairs $6$, $17$, $24$, $52$, $186$, $187$, $203$, $265$, $278$ and $297$
contain disconnected graphs, so Corollary~\ref{cor:adapter-pure-top} does
not cover final-only encoding for them at depth one; native ILG nevertheless
separates all ten in every seed.
For each pair and seed, $32$ main comparisons and $32$ isomorphic-control
comparisons use $128$ independently computed graph representations.
Separation requires finite statistics and both the main test and that
pair's own reliability control to pass, using the statistic specified in
Appendix~\ref{app:brec-statistic}.

Cumulative counts take the union of separations at the assigned depths.
The experiment does not retest earlier pairs at greater depths, so it does
not measure whether their neural separations persist. All planned
evaluations completed.

Configuration choices were developed using BREC. The depth-three
configuration is fixed across all $39$ depth-three pairs.
Appendix~\ref{app:backbone-implementations} specifies normalization and
initialization, and Appendix~\ref{app:compressed-execution} specifies
compressed execution.

\subsection{The depth-six certificate}
\label{app:experiments}
\label{app:evidence}
\label{app:brec-depth-certificate}

\begin{proposition}[Exact depth-six certificate]
\label{prop:brec-354-r6}
Let $X_0,X_1$ be BREC pair 354 in dataset order.  Then
\[
  \T_j(X_0)=\T_j(X_1)\quad(0\leq j\leq5),
  \qquad
  \T_6(X_0)\neq\T_6(X_1).
\]
Thus their first separating line depth is exactly six.
\end{proposition}

\paragraph{The CFI inputs.}
Let $U=\{1,2,3\}$ and $W=\{4,5,6\}$. The base graph $B$ has vertices
$\{0\}\cup U\cup W$ and edges $0U$, all of $U\times W$, and the three
edges within $W$. Write $E_B(v)$ for the edges incident to $v$.
For a twist vector $\epsilon\in\mathbb F_2^{E(B)}$, the standard CFI
construction has ports $p(v,e,b)$ for $e\in E_B(v)$ and $b\in\mathbb F_2$,
and middle vertices $m(v,S)$ for even-cardinality $S\subseteq E_B(v)$.
Its edges are
\[
 m(v,S)\sim p(v,e,\mathbf1[e\in S]),\qquad
 p(u,e,b)\sim p(v,e,b+\epsilon_e)\quad(e=uv).
\]
The two inputs use $\epsilon=0$ and a single twist on $\{5,6\}$.
The supplementary code constructs explicit bijections to BREC pair
$354$ and verifies every adjacency. The following proof applies to these
two constructed graphs, and hence to the benchmark inputs.

\paragraph{Nonseparation through depth five.}
For a line vertex $x$, its \emph{root support} is the set of root edges
occurring in its recursive history. Its \emph{middle support} $M(x)$ is
the set of base vertices whose middle vertices occur in that history.
Let $\mathcal S$ consist of the seven singletons and the fifteen endpoint
sets of base edges.

\begin{lemma}[Fifth-level supports and the residual base]
\label{lem:brec354-fifth-support}
Every vertex $x$ of either fifth line graph has $M(x)\in\mathcal S$.
Every root port occurring in its history lies over a base edge incident
to $M(x)$. For $M_1,M_2\in\mathcal S\cup\{\varnothing\}$, the graph
$B-(M_1\cup M_2)$ is connected and has at least three vertices.
\end{lemma}

\begin{proof}
Root supports of adjacent histories differ by at most one edge in either
direction. At depth one this is immediate. At the next depth, write the
adjacent histories as $\{a,b\},\{a,c\}$; their support difference is
contained in the support difference of $b$ and $a$, so induction applies.
It follows that a depth-$j$ history has connected root support with at
most $j$ edges. A fifth-level history contains at least two root edges.
Since cross edges form a matching, its connected support includes a
middle vertex.

A connected support meeting $k\ge2$ middle gadgets needs at least
$k-1$ cross edges. In a minimal connected subgraph joining those middles,
each endpoint of a cross edge also meets an internal middle--port edge.
These $2(k-1)$ internal edges are distinct, because cross edges form a
matching. Thus the support has at least $3(k-1)$ edges. Five root edges
can therefore meet at most two middle gadgets, and the two must be
adjacent in $B$. An occurring port either meets an internal support edge
itself or connects by its unique cross edge to a port that does. Its base
edge is consequently incident to $M(x)$.

Deleting two admissible supports removes at most four base vertices and
at most two vertices of $U$. If some vertex of $W$ remains, the complete
$U$--$W$ adjacency and the clique on $W$ connect the remainder; $0$, if
present, attaches to the remaining $U$. If all of $W$ is deleted, one
support contains an edge within $W$ and the other contains the third
vertex of $W$. Neither can contain $0$, so the remainder is a star
centered at $0$ with at least two vertices of $U$.
\end{proof}

\begin{proof}[Proof of the lower bound]
All bit operations below are in $\mathbb F_2$. An incidence assignment
$a=(a_{v,e}:v\in e)$ satisfying
\[
 a_{u,e}+a_{v,e}=\epsilon_e+\epsilon'_e,\qquad
 \sum_{e\in E_B(v)}a_{v,e}=\mathbf1[v=w]
\]
has a single \emph{defect} $w$. It defines a port map
$p(v,e,b)\mapsto p(v,e,b+a_{v,e})$ and, for $v\ne w$, a middle map
\[
 m(v,S)\longmapsto
 m\bigl(v,S\mathbin\triangle\{e\in E_B(v):a_{v,e}=1\}\bigr).
\]
The parity equation makes the translated subsets even outside $w$;
the edge equation preserves cross adjacency. These maps and their
inverses therefore give an induced isomorphism after deleting the
middle vertices at $w$. Five line transformations give an induced
isomorphism on precisely the histories avoiding those middles. It
bijects each class with middle support $M$ onto the corresponding class
in the other graph whenever $w\notin M$.

Such an assignment exists by placing the twist at one endpoint of the
twisted base edge. Flipping both incidence bits along a path from $w$
to $w'$ moves the sole defect to $w'$. A path avoiding a set
$V_0$ changes no incidence over an edge incident to $V_0$. By
Lemma~\ref{lem:brec354-fifth-support}, the change therefore leaves the
image of every history with middle support contained in $V_0$ unchanged.

Duplicator maintains one assignment whose defect avoids all pebbled
supports and whose fifth lift induces their correspondences. After a
pebble is removed, let $V_0=M_1\cup M_2$ be the union of the two
surviving supports, allowing empty supports for unoccupied pebbles.
For each possible incoming support $M\in\mathcal S$, choose
$w_M\notin V_0\cup M$. This is possible because $B-V_0$ has at least
three vertices and $|M|\le2$. Move the current defect to $w_M$ along a
path in the connected graph $B-V_0$. The resulting assignment fixes
both surviving correspondences and gives a bijection on the entire
class with support $M$.

Duplicator announces the union of these class bijections \emph{before}
Spoiler chooses the incoming vertex. The classes partition both
fifth line graphs, and each maps bijectively onto the class with the same support,
so the union is a global bijection. Its inverse handles a choice from
the other graph. Once Spoiler chooses a class, its single assignment
induces all three pebble correspondences. The lifted induced
isomorphism preserves and reflects equality and adjacency, restoring
the invariant. Duplicator can therefore play indefinitely, proving
$\mathrm C^3$ equivalence at depth five \citep{hella1996logical}, or $3$-WL equivalence under our
convention. Backward preservation gives the same conclusion at every
earlier depth.
\end{proof}

\paragraph{Separation at depth six.}
For either graph $X$, let $C=B_XB_{L(X)}\cdots B_{L^5(X)}$ be the product
of its six unsigned incidence matrices, and let $Z_M$ be the diagonal
selector of its CFI middle vertices, determined by stable vertex colors.
The ancestry Grams are $K_{\rm all}=C^{\mathsf T}C$ and
$K_M=C^{\mathsf T}Z_MC$.

\begin{proof}[Proof of the upper bound]
The roots are connected, have $136$ vertices, and have minimum degree
three. Their successive line graphs remain connected, grow in order,
and satisfy $\delta(L(X))\ge2\delta(X)-2$. They therefore avoid all
exceptional small roots in Theorem~\ref{thm:stable-prefix-naturality}.
That theorem transports both ancestry Grams under any adjacency-preserving
weak isomorphism at depth six. The middle selector is transported because its vertices
form a union of three shared stable vertex-color classes, of sizes
$4,24,48$.

The root-support argument above also bounds a sixth-level history by
six root edges. Enumerating the $52$ connected simple support graphs
with at most six edges covers all such histories. Exact integer
ancestry calculations on their $405{,}693$ sixth-level histories give
minimum diagonal value $K_{\rm all}(x,x)=924$. Equality occurs exactly
on a six-edge path, with ancestry weights $(1,6,15,20,15,6,1)$.
Among their squared weights, $402$ can only be the sum $1+400+1$.
Thus additionally requiring $K_M(x,x)=402$ selects exactly the paths
whose first, fourth and seventh vertices are middles.

On each CFI input, enumerating these paths gives $20{,}544$ selected
histories. The certificate forms the graph on them whose adjacency is
$K_M(x,y)\in\{40,41,401\}$; each graph has $819{,}264$ edges.
Both its vertex selector and its adjacency are finite level sets of
transported coherent matrices. By
Corollary~\ref{cor:stable-corner-transport}, equivalence of the sixth
line graphs would therefore imply $3$-WL equivalence of these selected
graphs.

A refinement of the selected graphs that may merge exact $3$-WL colors, but
never splits them, already gives different color histograms at round three.
Merging can only hide differences, so this mismatch shows that $3$-WL
distinguishes the selected graphs, contradicting their equivalence.
\end{proof}

\begin{figure}[ht]
\centering
\includegraphics[width=\linewidth]{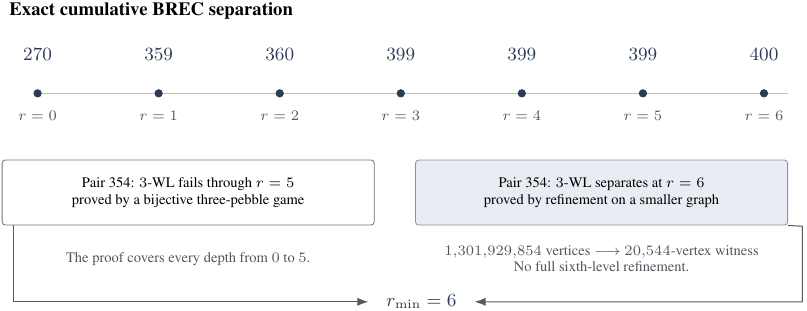}
\caption{The last BREC pair requires depth six. The lower argument certifies
equality through depth five. The upper argument interprets a smaller graph
inside the sixth line level and certifies a refinement mismatch there.
Together they establish six as the minimum separating depth.}
\label{fig:brec-depth-certificate}
\end{figure}

Figure~\ref{fig:brec-depth-certificate} summarizes the two certificates.
The construction avoids materializing the sixth line graphs. It
certifies $3$-WL separation for this pair; it does not evaluate a neural
model or give an efficient procedure for arbitrary deep line graphs.

The supplementary code regenerates both certificates and the maps from the
BREC inputs to the CFI construction.

\subsection{An exact depth-two example}
\label{app:witness}

We give a concrete pair whose first separating line depth is two.

\subsubsection{Construction}

For a base graph $X$, the Cai--F\"urer--Immerman graph $\mathrm{CFI}(X)$ has a
\emph{parity} vertex $(v,S)$ for every $v\in V(X)$ and every even-cardinality
$S\subseteq E(v)$, and two \emph{wire} vertices $e^0,e^1$ for every $e\in E(X)$;
the parity vertex $(v,S)$ is joined to $e^{[\,e\in S\,]}$ for each $e\in E(v)$.
The twisted graph $\widetilde{\mathrm{CFI}}(X)$ is obtained by exchanging $e^0$
and $e^1$ on one side of a single edge \citep{cai1992cfi}.  Put
\[
  G_\star=\mathrm{CFI}(K_4),\qquad H_\star=\widetilde{\mathrm{CFI}}(K_4).
\]
Both graphs are connected, bipartite, of girth six, and non-isomorphic, with
$28$ vertices and $48$ edges: $16$ parity vertices of degree three and $12$
wire vertices of degree four.  Because every edge joins a degree-three parity
vertex to a degree-four wire vertex, every line vertex has degree
$(3-1)+(4-1)=5$, so $L(G_\star)$ is $5$-regular on $48$ vertices and
$L^2(G_\star)$ is $8$-regular on $120$ vertices.

\subsubsection{Certificate}

\begin{table}[H]
\caption{Exact $3$-WL via joint $2$-FWL on the first three line depths of
$G_\star,H_\star$.  Both graphs use one color namespace; equality is checked to stability.}
\label{tab:witness}
\centering
\small
\begin{tabular}{clcl}
\toprule
depth $r$ & graph $L^r$ & first split round & verdict \\
\midrule
$0$ & $28$ vertices, $48$ edges              & --- & $\T_0$ equal \\
$1$ & $48$ vertices, $120$ edges, $5$-regular & --- & $\T_1$ equal \\
$2$ & $120$ vertices, $480$ edges, $8$-regular & $2$ & $\T_2$ separates \\
\bottomrule
\end{tabular}
\end{table}

Table~\ref{tab:witness} reports joint ordered-pair refinement with integer
replacement counts. The runner reaches stable equality at depths zero and one,
and separates the pair in round two at depth two. The supplementary
code constructs the graphs and regenerates this certificate.

Because the exact-depth signatures agree at depths zero and one, the pair also
witnesses $S_1\prec S_2$ (and hence $S_{\le1}\prec S_{\le2}$), one level above the Shrikhande/rook
witness of Section~\ref{sec:tower-theory}.

\subsubsection{Comparing line depth and WL dimension}

$3$-FWL---the classical folklore update on triples---separates $G_\star$
from $H_\star$ at the root, in its second round.  One additional tuple
coordinate therefore distinguishes at depth zero a pair whose first line
graphs remain $3$-WL equivalent. Increasing the line depth and increasing
the WL dimension can require different numbers of steps to distinguish
the same pair.

{\color{revcolor}
\subsection{Cost of the neural evaluations}
\label{app:neural-cost}

Table~\ref{tab:neural-cost} reports the cost of the evaluations in
Table~\ref{tab:brec} for seed $100$. One evaluation of a pair covers all
$128$ graph inputs of the BREC test. Depth three costs about $49$ GPU-hours
per seed for the three models together, excluding preprocessing.

\begin{table}[ht]
\centering\small\color{revcolor}
\caption{Cost of the untrained evaluations of Table~\ref{tab:brec}, seed
$100$. Time is per pair, as median and maximum. Memory is the peak
allocated on the GPU. Depths zero to two ran on a Tesla V100 (32 GB).
Depth three ran on an A800 (80 GB), except that $37$ of the $39$
native ILG pairs ran on the V100.}
\label{tab:neural-cost}
\setlength{\tabcolsep}{3pt}
\begin{tabular*}{\linewidth}{@{\extracolsep{\fill}}crllrrr@{}}
\toprule
Depth & Pairs & Vertices of $L^r(G)$ & Model & Median & Maximum & Peak memory\\
\midrule
0 & 400 & up to $198$ & PPGN++ & 1.1 s & 3.5 s & 0.06 GB\\
  &     &             & G$^2$N$^2$ & 0.9 s & 2.6 s & 0.07 GB\\
\addlinespace[2pt]
1 & 89 & $48$--$945$ & PPGN++ & 3.2 s & 46 s & 1.2 GB\\
  &    &             & G$^2$N$^2$ & 2.0 s & 27 s & 1.3 GB\\
  & 400 & up to $945$ & Native ILG & 0.5 s & 25 s & 2.7 GB\\
\addlinespace[2pt]
2 & 1 & $945$ & PPGN++ & 46 s & 46 s & 1.2 GB\\
  &   &       & G$^2$N$^2$ & 26 s & 26 s & 1.3 GB\\
  &   &       & Native ILG & 25 s & 25 s & 2.7 GB\\
\addlinespace[2pt]
3 & 39 & $364$--$109{,}156$ & PPGN++ & 7.2 min & 3.7 h & 66 GB\\
  &    &                    & G$^2$N$^2$ & 3.8 min & 2.2 h & 48 GB\\
  &    &                    & Native ILG & 9.0 min & 2.0 h & 50 GB\\
\bottomrule
\end{tabular*}
\end{table}

The depth-three totals are $20.6$, $11.4$ and $17.0$ GPU-hours for PPGN++,
G$^2$N$^2$ and native ILG. We have not evaluated larger CFI pairs. By
Proposition~\ref{prop:literal-completeness-cost}, the first separating
depth of some CFI families grows at least linearly with the number of
vertices, and the line graph at that depth has $2^{\Omega(n^2)}$ vertices.
}

\section{Complexity Analysis and Measured Costs}
\label{app:complexity-details}

\subsection{What is known about relative expressive power}
\label{app:relative-expressivity}

We compare exact tests on uncolored finite simple graphs. Under our
convention, $k$-FWL has the distinguishing power of $(k+1)$-WL for
$k\ge2$. For fixed $r$, Theorem~\ref{thm:history-counting-pullback}
implies
\begin{equation}
 S_{\le r}\preceq (3r+2)\text{-FWL}.
 \label{eq:line-fwl-upper-bound}
\end{equation}
Indeed, root equivalence in $3(r+1)$-variable counting logic implies
$3$-WL equivalence at every depth $j\le r$. This gives an upper bound;
it does not identify the smallest sufficient FWL dimension.
At fixed depth, the tests need not dominate one another. The
incomparability of one-step ILG-$3$-WL and root $4$-WL, equivalently root
$3$-FWL, on connected Whitney-general graphs was established by
\citet{yang2026implicit}.

\subsection{Total refinement time}

Direct round costs are not total stable-refinement costs.
For fixed $k$, optimized partition refinement gives
$O(n^{k+1}\log n)$ total time for $k$-FWL
\citep{immerman2019wl}; in particular, stable pair refinement has an
$O(n_r^3\log n_r)$ bound. These bounds do not describe the measured
running time of our reference implementations. With adjacency lists,
reading the input and explicitly generating successive line graphs
additionally costs $O(n+m+\sum_{j=1}^r(n_j+m_j))$,
where $m_j=|E(L^j(G))|$.
For sequential testing until separation, all earlier refinement runs
also count. For testing a prescribed final depth,
Theorem~\ref{thm:endpoint-sufficiency} allows their omission.

\subsection{How graph structure changes the cost}
\label{app:structural-cost-rules}

The following statements concern explicit pair states and direct refinement
work. They do not give lower bounds for compressed execution or include
the number of refinement rounds needed for a decision.

\paragraph{Degree averages, variation and adjacency.}
Let $n>0$, let $d(v)$ be the root degrees, and write $\bar d=2m/n$ and
$\sigma_d^2=n^{-1}\sum_v(d(v)-\bar d)^2$ for their mean and variance.
Counting incident edge pairs gives
\begin{align}
 n_1&=m,\qquad
 n_2=\sum_v\binom{d(v)}2
       =\frac n2(\bar d^2-\bar d+\sigma_d^2),
       \label{eq:degree-variance-growth}\\
 n_3&=\sum_{uv\in E(G)}\binom{d(u)+d(v)-2}{2}.
       \label{eq:degree-correlation-growth}
\end{align}
Each pair of edges incident to a root vertex gives one edge of $L(G)$;
since the graph is simple, it is counted once. Applying the same argument
to $L(G)$ and using $d_{L(G)}(uv)=d(u)+d(v)-2$ proves the next identity.
Thus, at fixed $n,m$, increasing degree variance increases $n_2$.
For $m>0$, the expansion from depth one to two is exactly
\[
 \frac{n_2}{n_1}=\bar d-1+\frac{\sigma_d^2}{\bar d}.
\]
Degree averages alone therefore miss the effect of vertices of high degree.
At fixed degree sequence, how these vertices are connected also matters, since expanding
\eqref{eq:degree-correlation-growth} gives
\[
 n_3=\frac12\sum_v d(v)^3+\sum_{uv\in E(G)}d(u)d(v)
       -\frac52\sum_v d(v)^2+3m.
\]
Only the edge-product sum varies with the wiring. A degree-preserving
switch from edges $ax,by$ to $ab,xy$, when valid, changes $n_3$ by
$(d(a)-d(y))(d(b)-d(x))$. In particular, $n_3$ increases when
$d(a)>d(y)$ and $d(b)>d(x)$, as when the degrees of $a$ and $b$ both
exceed those of $x$ and $y$.

\paragraph{What one more parameter step costs.}
If a nonempty $L^j(G)$ has mean degree $\bar d_j$, then
$n_{j+1}/n_j=\bar d_j/2$. Its explicit pair table grows by
$(\bar d_j/2)^2$, and its direct pair-refinement work per round by
$(\bar d_j/2)^3$. In contrast, raising FWL tuple arity from $k$ to $k+1$
multiplies storage by $n$ and literal color reads by $n(k+1)/k$.
These root enumeration volumes depend on order and tuple arity,
rather than edge density. Refinement rounds, color palettes and the
smallest sufficient parameter can still depend on the graph.

For a $d$-regular root with $d\ge2$, the final pair table after one line step uses
$d^2/(4n)$ times the states of root $3$-FWL, while its direct color reads
per round are $d^3/(12n)$ times as many. Thus fixed degree gives cubic
rather than quartic direct work in $n$; dense roots can reverse this
advantage. More generally, with $N=n_r$, the final line test uses fewer
direct color reads than root $k$-FWL precisely when
\[
 2N^3<k n^{k+1}.
\]
Its final pair table is smaller than the root $k$-FWL table precisely
when $N<n^{k/2}$.
These inequalities compare a single round and persistent entries; total
running time and peak memory also include construction, temporary keys,
earlier attempts and the actual number of rounds.

\paragraph{Examples of size growth.}
For a $d$-regular graph with $d\ge2$, the exact recurrence is
\begin{equation}
 d_r=2^r(d-2)+2,\qquad n_0=n,\qquad n_{r+1}=n_rd_r/2.
 \label{eq:regular-growth}
\end{equation}
This gives the following simple families. All asymptotics hold as the
root order $n$ grows, at fixed $r\ge1$.
\begin{center}\small
\begin{tabular*}{\linewidth}{@{\extracolsep{\fill}}llll@{}}
\toprule
Root graph & $n_1$ & $n_2$ & $n_r$ at fixed depth\\
\midrule
Path $P_n$ & $n-1$ & $\max\{n-2,0\}$ & $\max\{n-r,0\}$\\
Cycle $C_n$ & $n$ & $n$ & $n$\\
$3$-regular graph & $3n/2$ & $3n$ & $\Theta(n)$\\
Star $K_{1,n-1}$ & $n-1$ & $\binom{n-1}{2}$ & $\Theta(n^r)$\\
Complete graph $K_n$ & $\binom n2$ & $n(n-1)(n-2)/2$ & $\Theta(n^{r+1})$\\
\bottomrule
\end{tabular*}
\end{center}
The star becomes a clique after one step. Its pair storage is still
quadratic at depth one, but becomes quartic at depth two; for $K_n$ it
is already quartic at depth one. Paths shrink and cycles stay unchanged.
Stars and complete graphs are identified by root degree information, so
these are examples of representation growth, not of necessary costly
separation. An adaptive test should stop before those transformations.

High symmetry or repeated pair states can reduce actual execution cost
for any of the methods. The formulas above are not lower bounds on such
implementations; even a large line graph may admit a small exact quotient.
Conversely, regularity alone guarantees neither a small quotient nor
a small sufficient depth.

\paragraph{Growth at larger depths.}
The degree identity $d_{L(G)}(uv)=d_G(u)+d_G(v)-2$ implies
\[
 \Delta(L^r(G))\leq 2^r(\Delta(G)-2)+2\qquad(\Delta(G)\geq2).
\]
Since $n_{r+1}=m_r\leq n_r\Delta(L^r(G))/2$, induction gives the maximum-degree
bound
\[
 n_r\le n\prod_{j=0}^{r-1}\bigl(1+2^{j-1}(\Delta(G)-2)\bigr).
\]
For regular roots every inequality is an equality.
For fixed degree $d\geq3$,
\[
 \log_2\frac{n_r}{n}
 =\sum_{j=0}^{r-1}\log_2\bigl(1+2^{j-1}(d-2)\bigr)
 =\frac{r^2}{2}+O_d(r).
\]
In particular, fixed depth and bounded root degree give $n_r=O(n)$, with a
constant that grows rapidly with depth. Removing intermediate WL runs does
not change this representation size. On regular roots of degree at least
three, $n_{j+1}\geq\tfrac32n_j$, so
\[
 \sum_{j=0}^R n_j^3\leq\frac{27}{19}n_R^3.
\]
Thus omitting intermediate runs saves work but does not improve the leading
exponent of the direct cubic per-round count on this family. This comparison
holds for the same number of rounds at each level; it is not a bound on
ratios of total observed running times.

\begin{proposition}[Worst-case size at the first separating depth]
\label{prop:literal-completeness-cost}
There are connected $3$-regular graph pairs of order $n$ whose first separating
line depth is $\Omega(n)$. At that depth the literal line graph has
$2^{\Omega(n^2)}$ vertices.
\end{proposition}

\begin{proof}
Use $3$-regular CFI families with counting-variable lower bound linear in the
order of the resulting graphs \citep{cai1992cfi,chen2025uncolored}.
Thus, along an unbounded sequence of orders, some constant $c>0$ gives
non-isomorphic pairs equivalent in $\mathrm C^{\lfloor cn\rfloor}$.
Theorem~\ref{thm:history-counting-pullback} makes their $r$th line graphs
$3$-WL equivalent whenever $3(r+1)\leq\lfloor cn\rfloor$.
The first separating depth therefore grows at least linearly in $n$.
For $3$-regular roots, the exact regular recurrence gives
\[
 n_r=n\prod_{j=0}^{r-1}(1+2^{j-1})
 \geq n\,2^{(r-1)(r-2)/2}\qquad(r\geq2).
\]
Substitution proves the claim.
\end{proof}

Full-width root tuple enumeration is complete with $n^{O(n)}$ states.
This compares particular implementations and parameter choices, rather
than giving an inherent
lower bound for all implementations of iterated line refinement or
for graph isomorphism.

\subsection{Measured time and memory on controlled graph families}
\label{app:synthetic-cost}

Figure~\ref{fig:synthetic-cost} measures the exact WL implementations on
an Apple M2 CPU with $8$ GiB RAM. It uses $24$ graph settings and five
seeds per setting, each evaluated by root $3$-WL, root $4$-WL, and ILG
at depths one and two. Five independent repetitions per graph and method
give $2{,}400$ executions.
To vary graph order, we use $n\in\{16,24,32,48,64\}$ and mean degree four.
To vary density, we fix $n=24$ and use mean degrees $2,3,4,5,6$.
Both include random regular graphs and uniform $G(n,m)$ graphs at
the same vertex and edge counts. To vary the degree distribution, we fix
$n=32$ and mean degree four, with half the vertices of degree $4-a$
and half of degree $4+a$, for $a=0,\ldots,3$. We construct a simple
realization with the Havel--Hakimi algorithm, then apply $10m$ successful
random degree-preserving edge swaps, allowing at most $100m$ attempts.
These are randomized realizations of the specified degree sequence,
without a uniform-sampling claim.
Seeds are $0,\ldots,4$; disconnected graphs are retained. The grid was
fixed before the full measurement run, and every combination of setting,
seed and method is included.

\paragraph{Timed work.}
Each method receives the graph and a relabeled copy, so a run cannot stop
early by separating its inputs. We time root indexing, line-graph
construction where applicable, color initialization and one exact
refinement round; graph generation and output writing are excluded. Each
execution runs in a fresh process with one numerical-library thread, and
executions run sequentially, with graph and method order varied across
repetitions. Root $3$-WL and ILG use $2$-FWL and root $4$-WL uses $3$-FWL,
all with the same refinement implementation.

\paragraph{Memory and aggregation.}
Memory is whole-process peak resident memory, including the interpreter.
For each graph and method we take the median of the five repetitions;
curves show medians across the five graph seeds, with 10th--90th percentile
bands for solid curves. All $2{,}400$ executions completed. These
measurements concern the exact WL implementations, not the neural models.

The supplementary code contains the runner and instructions for reproducing
the measurements and figure.

The neural evaluations use symmetry compression for large line graphs
(Appendix~\ref{app:compressed-execution}). Their runners record the time and
memory of each evaluation.

{\color{revcolor}
\subsection{Refinement until stable}
\label{app:stable-cost}

Figure~\ref{fig:synthetic-cost} measures one refinement round. Here we repeat
the study with no round limit. We use the same $24$ settings, the same five
graphs per setting and the same four methods. Each method refines a graph
and a relabeled copy jointly until the coloring is stable, so no run can
stop early. Timing covers root indexing, line-graph construction, color
initialization and all rounds. Each run is a fresh process with one thread.
Memory is the peak resident memory of the process. Three repetitions give
$1{,}440$ runs, and all completed. These runs used one core of a
$2.1$ GHz Intel Xeon with $8$ GB RAM, which is not the machine of
Figure~\ref{fig:synthetic-cost}. Times can be compared within
Table~\ref{tab:stable-cost} and should not be compared with the figure.

Every test becomes stable within three to five rounds, and no test
separates a graph from its relabeled copy. One line step is faster than
root $4$-WL in all $24$ settings, by a factor between $1.7$ and $15.5$. At
$64$ vertices and mean degree four it is $13$ times faster on uniform graphs
and uses a quarter of the memory. Two line steps are faster than root
$4$-WL only at mean degree two and, for regular graphs, at mean degree
three. At mean degree six they are more than $50$ times slower. The
orderings of Figure~\ref{fig:synthetic-cost} therefore do not change when
refinement runs to stability.

\begin{table}[ht]
\centering\footnotesize\color{revcolor}
\caption{Cost of refining until stable on the grid of
Figure~\ref{fig:synthetic-cost}. Entries are medians over the five graphs
of a setting. For each graph we take the median time of three repetitions
and the largest recorded peak memory. $n_1,n_2$ are the numbers of vertices of $L(G)$ and $L^2(G)$.
The speedup is the time of root $4$-WL divided by the time of the line
test. Values above one favor the line test. The variance sweep gives the
degree variance in parentheses.}
\label{tab:stable-cost}
\setlength{\tabcolsep}{2.5pt}
\begin{tabular*}{\linewidth}{@{\extracolsep{\fill}}lrlcrrrrrrrr@{}}
\toprule
 & & & & Root $4$-WL & \multicolumn{2}{c}{Depth one} & \multicolumn{2}{c}{Depth two}
 & \multicolumn{2}{c}{Speedup over $4$-WL} & Peak MiB\\
\cmidrule(lr){6-7}\cmidrule(lr){8-9}\cmidrule(lr){10-11}
Graphs & $n$ & $\bar d$ & Rounds & time & time & $n_1$ & time & $n_2$ & depth 1 & depth 2 & $4$-WL / 1 / 2\\
\midrule
Uniform & $16$ & $4$ & 3 & 28 ms & 10 ms & $32$ & 0.18 s & $110$ & $2.7\times$ & $0.15\times$ & $35$ / $34$ / $46$\\
Uniform & $24$ & $4$ & 3 & 0.11 s & 25 ms & $48$ & 0.85 s & $182$ & $4.5\times$ & $0.13\times$ & $39$ / $35$ / $86$\\
Uniform & $32$ & $4$ & 3 & 0.33 s & 42 ms & $64$ & 1.67 s & $238$ & $7.9\times$ & $0.20\times$ & $48$ / $37$ / $147$\\
Uniform & $48$ & $4$ & 3 & 1.39 s & 0.14 s & $96$ & 5.96 s & $364$ & $10.1\times$ & $0.23\times$ & $97$ / $43$ / $428$\\
Uniform & $64$ & $4$ & 3 & 3.88 s & 0.30 s & $128$ & 15.4 s & $503$ & $13.1\times$ & $0.25\times$ & $209$ / $53$ / $1058$\\
\addlinespace[2pt]
Regular & $16$ & $4$ & 4 & 36 ms & 13 ms & $32$ & 0.18 s & $96$ & $2.8\times$ & $0.20\times$ & $35$ / $34$ / $43$\\
Regular & $24$ & $4$ & 4 & 0.14 s & 30 ms & $48$ & 0.56 s & $144$ & $4.5\times$ & $0.24\times$ & $39$ / $35$ / $60$\\
Regular & $32$ & $4$ & 4 & 0.41 s & 55 ms & $64$ & 1.17 s & $192$ & $7.4\times$ & $0.34\times$ & $48$ / $37$ / $94$\\
Regular & $48$ & $4$ & 4 & 1.87 s & 0.17 s & $96$ & 3.78 s & $288$ & $11.2\times$ & $0.50\times$ & $99$ / $43$ / $232$\\
Regular & $64$ & $4$ & 4 & 5.32 s & 0.38 s & $128$ & 8.54 s & $384$ & $14.1\times$ & $0.62\times$ & $209$ / $53$ / $496$\\
\addlinespace[2pt]
Uniform & $24$ & $2$ & 3 & 97 ms & 6 ms & $24$ & 22 ms & $47$ & $15.5\times$ & $4.4\times$ & $38$ / $33$ / $35$\\
Uniform & $24$ & $3$ & 3 & 0.11 s & 14 ms & $36$ & 0.15 s & $102$ & $7.5\times$ & $0.70\times$ & $39$ / $34$ / $44$\\
Uniform & $24$ & $4$ & 3 & 0.11 s & 26 ms & $48$ & 0.87 s & $182$ & $4.2\times$ & $0.13\times$ & $39$ / $35$ / $86$\\
Uniform & $24$ & $5$ & 3 & 0.11 s & 38 ms & $60$ & 2.95 s & $286$ & $2.9\times$ & $0.04\times$ & $39$ / $36$ / $228$\\
Uniform & $24$ & $6$ & 3 & 0.12 s & 64 ms & $72$ & 8.85 s & $409$ & $1.8\times$ & $0.01\times$ & $39$ / $38$ / $585$\\
\addlinespace[2pt]
Regular & $24$ & $2$ & 4--5 & 0.11 s & 8 ms & $24$ & 8 ms & $24$ & $13.8\times$ & $12.9\times$ & $35$ / $33$ / $33$\\
Regular & $24$ & $3$ & 4 & 0.14 s & 17 ms & $36$ & 81 ms & $72$ & $8.2\times$ & $1.7\times$ & $39$ / $34$ / $38$\\
Regular & $24$ & $4$ & 4 & 0.14 s & 30 ms & $48$ & 0.55 s & $144$ & $4.6\times$ & $0.25\times$ & $39$ / $35$ / $60$\\
Regular & $24$ & $5$ & 4 & 0.14 s & 50 ms & $60$ & 2.19 s & $240$ & $2.8\times$ & $0.06\times$ & $40$ / $36$ / $151$\\
Regular & $24$ & $6$ & 4 & 0.14 s & 82 ms & $72$ & 7.10 s & $360$ & $1.7\times$ & $0.02\times$ & $39$ / $38$ / $415$\\
\addlinespace[2pt]
Two degrees & $32$ & $4$ ($0$) & 4 & 0.40 s & 54 ms & $64$ & 1.20 s & $192$ & $7.4\times$ & $0.33\times$ & $48$ / $37$ / $94$\\
Two degrees & $32$ & $4$ ($1$) & 3--4 & 0.41 s & 56 ms & $64$ & 1.54 s & $208$ & $7.2\times$ & $0.26\times$ & $48$ / $37$ / $110$\\
Two degrees & $32$ & $4$ ($4$) & 3--4 & 0.41 s & 59 ms & $64$ & 2.82 s & $256$ & $6.9\times$ & $0.14\times$ & $47$ / $37$ / $175$\\
Two degrees & $32$ & $4$ ($9$) & 3--4 & 0.35 s & 43 ms & $64$ & 5.88 s & $336$ & $8.1\times$ & $0.06\times$ & $42$ / $36$ / $294$\\
\bottomrule
\end{tabular*}
\end{table}

\subsection{Line depth versus WL dimension on hard pairs}
\label{app:depth-vs-dimension}

Depth $r$ is never stronger than $(3r+2)$-FWL on the original graphs
\eqref{eq:line-fwl-upper-bound}. We have not proved that this is the least
such dimension. Every pair that $k$-WL separates is also separated at some
depth (Theorem~\ref{thm:tower-rigidity}), but we have no bound on that
depth in terms of $k$. We therefore do not claim that line depth is the
more efficient choice on general graphs.

Table~\ref{tab:depth-vs-dimension} compares the two routes on hard pairs.
Known depths and graph sizes determined which tests to run. A \emph{dimension search} runs $3$-WL, then
$4$-WL, then $5$-WL on the original graphs. A \emph{depth search} runs
$3$-WL at depths $0,1,2,3$. Each search stops at the first test that
separates the pair, and the time of the failed tests is included. A test
stops at the first round in which the two color histograms differ, or when
the coloring is stable. The implementation, threading and machine are those
of Appendix~\ref{app:stable-cost}, with no compression. The pairs are the
Shrikhande/rook pair, the $105$ pairs of the $15$ strongly regular graphs
with parameters $(25,12,5,6)$, $122$ of the $130$ BREC pairs that $3$-WL does not separate
on the original graphs, the pair of Appendix~\ref{app:witness}, and the two
pairs with which \citet{yang2026implicit} shows that one line step and root
$4$-WL are incomparable.

\begin{table}[ht]
\centering\small\color{revcolor}
\caption{Minimum WL dimension, minimum line depth, and time to separation
by each route. Groups of pairs report medians.}
\label{tab:depth-vs-dimension}
\setlength{\tabcolsep}{3pt}
\begin{tabular*}{\linewidth}{@{\extracolsep{\fill}}lrlcrr@{}}
\toprule
 & & Minimum & Minimum depth & Dimension & Depth\\
Pair & $n$ & dimension & ($|V(L^r)|$) & search & search\\
\midrule
Shrikhande / rook & $16$ & $4$-WL & $1$ ($48$) & 10 ms & 10 ms\\
$(25,12,5,6)$ strongly regular, $105$ pairs & $25$ & $4$-WL & $1$ ($150$) & 36 ms & 0.13 s\\
BREC strongly regular, $50$ pairs & $16$--$35$ & $4$-WL & $1$ ($48$--$315$) & 57 ms & 0.77 s\\
BREC four-vertex condition, $20$ pairs & $63$ & $4$-WL & $1$ ($945$) & 0.93 s & 70 s\\
BREC distance-regular, $19$ pairs & $30$--$50$ & $4$-WL & $1$ ($96$--$253$) & 0.29 s & 0.91 s\\
BREC $380$ (distance-regular) & $63$ & $4$-WL & $2$ ($945$) & 1.5 s & 63 s\\
CFI over $K_4$ (Appendix~\ref{app:witness}) & $28$ & $4$-WL & $2$ ($120$) & 99 ms & 0.14 s\\
STS$(13)$ incidence pair & $39$ & $4$-WL & $2$ ($273$) & 0.29 s & 1.3 s\\
$K_5$ parity pair & $40$ & $5$-WL & $1$ ($320$) & 8.4 s & 2.1 s\\
BREC $333$ (CFI) & $46$ & $4$-WL & $3$ ($364$) & 0.80 s & 6.8 s\\
BREC $343$ (CFI) & $80$ & $5$-WL & $3$ ($3{,}920$) & 12 min & not completed$^\ast$\\
BREC $354$ (CFI) & $136$ & $\ge5$-WL$^\dagger$ & $6^\dagger$ & --- & ---\\
\bottomrule
\end{tabular*}
\par\vspace{3pt}
\begin{minipage}{\linewidth}\footnotesize
$^\ast$Depths one and two fail after $33$ seconds. One round at depth three
alone takes $23$ minutes on the machine of Figure~\ref{fig:synthetic-cost}.
$^\dagger$Not measured. $4$-WL fails in our run after $73$ seconds and
$5$-WL was not run. Appendix~\ref{app:brec-depth-certificate} certifies the
depth.
\end{minipage}
\end{table}

Line depth and WL dimension target different hard pairs. One more WL dimension
separates all $90$ strongly regular, four-vertex-condition and
distance-regular pairs of BREC. It is also the cheaper route on $89$ of them.
The median factor is $8.6$ on the strongly regular
pairs (from $1.2$ to $19.8$) and $77$ on the four-vertex-condition pairs
(from $63$ to $87$), whose line graphs have $945$ vertices. Among the
distance-regular pairs the depth search is faster on one pair. On the $20$
CFI pairs that BREC marks as $3$-WL-hard, root $4$-WL separates every pair
(median $13$ seconds), and line depth needs three steps. The depth search
completed on two of them (pairs $333$ and $336$), where it was $8.5$ and $5.4$
times slower, respectively. Root $4$-WL fails on all $12$ tested CFI pairs marked
$4$-WL-hard, and on pair $343$ the dimension search through $5$-WL takes
$12$ minutes and $1.9$ GiB. On the $K_5$ parity pair, where the alternative is $5$-WL, the depth search
is $4$ times cheaper.

The read counts of Appendix~\ref{app:structural-cost-rules} predict the cheaper route from the graph sizes. We compare $2N^3$ for the
first separating line graph with $N$ vertices and $(k-1)n^k$ for the first
separating $k$-WL on $n$ vertices. This comparison agrees with the measured ordering for
$198$ of the $201$ pairs for which both searches completed. These are
costs of one reference implementation and are not optimized runtimes.

\subsection{Comparison with simplicial WL}
\label{app:swl}

Simplicial WL (SWL) refines colors on the simplices of a complex
\citep{bodnar2021topological}. We compare with SWL on the clique complex of
a graph, whose simplices are the cliques of the graph. The initial color of a simplex
is its dimension. In each round, a simplex receives its previous color
together with the colors of its boundary and coboundary simplices and of
its lower- and upper-adjacent simplices, each paired with the color of the
shared face or coface. Two graphs are separated when their color
histograms differ in some round.

\begin{proposition}[SWL on triangle-free graphs]
\label{prop:swl-triangle-free}
Let $G,H$ be triangle-free graphs. Then SWL separates the clique complexes
of $G$ and $H$ if and only if $1$-WL separates $G$ and $H$.
\end{proposition}

\begin{proof}
The clique complex of a triangle-free graph consists of its vertices and
edges. Let $c_t$ denote the $1$-WL color after $t$ rounds and $s_t$ the SWL
color. A vertex has its incident edges as coboundary and its neighbors as
upper-adjacent simplices. An edge has its two endpoints as boundary and the
edges sharing an endpoint as lower-adjacent simplices. There are no other
adjacencies.

By induction on $t$, $s_t(v)$ is determined by $c_t(v)$, and
$s_t(\{u,v\})$ is determined by the multiset $\{c_t(u),c_t(v)\}$. This
holds at $t=0$. For a vertex $v$, the new color depends on $s_t(v)$ and on
the pairs $(s_t(u),s_t(\{u,v\}))$ over the neighbors $u$. By induction these
are determined by $c_t(v)$ and the multiset of $c_t(u)$ over the neighbors,
that is, by $c_{t+1}(v)$. For an edge $\{u,v\}$, the new color depends on
$s_t(\{u,v\})$, on $s_t(u),s_t(v)$, and on the colors of the other edges at
$u$ and at $v$. These are determined by $c_{t+1}(u)$ and $c_{t+1}(v)$.

In the other direction, $s_t(v)$ determines $c_t(v)$, because the upper
adjacencies of
$v$ are its neighbors. So the vertex part of the SWL histogram refines the
$1$-WL histogram, and SWL separates whenever $1$-WL does. If $1$-WL does
not separate $G$ and $H$, the histograms of $c_{t+1}$ agree for every $t$.
They determine the multiset of pairs $\{c_t(u),c_t(v)\}$ over the edges,
since each vertex color records the colors of its neighbors. By the
induction, the SWL histograms agree in every round.
\end{proof}

\paragraph{Incomparable at every fixed depth.}
Fix $r\ge0$. We first give pairs that line depth separates and SWL does
not. The cycle $C_8$ and two disjoint copies of $C_4$ are triangle-free and
$2$-regular, so $1$-WL does not separate them, and by
Proposition~\ref{prop:swl-triangle-free} SWL does not either. $3$-WL
separates them, since it identifies every graph of treewidth at most two
\citep{kiefer2022decompose}. By the same proposition, SWL does not separate the CFI pairs of BREC, the
bipartite pair of Appendix~\ref{app:witness} or the $3$-regular
triangle-free pairs of Theorem~\ref{thm:hard-prefix}, since $1$-WL does not
separate them. Each of these pairs is separated at a finite depth. We next
give pairs that SWL separates and depth $r$ does not. The initial colors of
SWL count the cliques of every size. For every $k$
there are graphs that $k$-FWL does not distinguish and that have different
numbers of $(k+2)$-cliques \citep{neuen2024homomorphism}. With $k=3r+2$,
the bound \eqref{eq:line-fwl-upper-bound} shows that $S_{\le r}$ does not
separate them, while SWL does. By Theorem~\ref{thm:tower-rigidity}, every pair that SWL separates is
separated at some line depth.

\paragraph{BREC.}
We ran exact SWL on all $400$ pairs, refining the two clique complexes of a
pair jointly until the histograms differ or the coloring is stable (Table~\ref{tab:swl-brec}). SWL
separates $238$ pairs. Every one of them is among the $359$ pairs that
$3$-WL separates with at most one line step. SWL separates none of the
$100$ CFI pairs, all of which are triangle-free. Line depth separates $99$
of them by depth three. $1$-WL separates none of the $400$ pairs.

\begin{table}[ht]
\centering\small\color{revcolor}
\caption{Separated BREC pairs by category. SWL is exact simplicial WL on
clique complexes. The other rows are exact $3$-WL on the original graphs
and with line depth at most one and at most three.}
\label{tab:swl-brec}
\setlength{\tabcolsep}{3pt}
\begin{tabular*}{\linewidth}{@{\extracolsep{\fill}}lrrrrrrrr@{}}
\toprule
 & Basic & Regular & Str.\ reg. & Extension & CFI & 4-vertex & Dist.-reg. & Total\\
 & ($60$) & ($50$) & ($50$) & ($100$) & ($100$) & ($20$) & ($20$) & ($400$)\\
\midrule
SWL & 59 & 49 & 50 & 60 & 0 & 20 & 0 & 238\\
$3$-WL & 60 & 50 & 0 & 100 & 60 & 0 & 0 & 270\\
$3$-WL, depth $\le1$ & 60 & 50 & 50 & 100 & 60 & 20 & 19 & 359\\
$3$-WL, depth $\le3$ & 60 & 50 & 50 & 100 & 99 & 20 & 20 & 399\\
\bottomrule
\end{tabular*}
\end{table}
}

\end{document}